%% file: main.tex
\documentclass[10pt]{article}

\usepackage{imago}
\usepackage{fontawesome5}
\usepackage[skins,breakable]{tcolorbox}

\definecolor{boxframe}{HTML}{1C4E42}
\definecolor{boxbg}{HTML}{F3F4F3}

\newtcolorbox{insightbox}{
    enhanced,
    colback=boxbg,
    colframe=boxframe,
    boxrule=0pt,
    leftrule=3.5pt,
    sharp corners=northwest,
    sharp corners=southwest,
    arc=2pt,
    boxsep=2pt,
    left=8pt,
    right=6pt,
    top=4pt,
    bottom=4pt,
    fontupper=\itshape\normalsize,
}

\newenvironment{proposition}[1][]{%
    \refstepcounter{theorem}%
    \begin{tcolorbox}[
        enhanced,
        colback=white,
        colframe=LabBlue,
        boxrule=0.6pt,
        arc=3pt,
        boxsep=2pt,
        left=8pt,
        right=8pt,
        top=7.5pt,
        bottom=4pt,
        before skip=5pt,
        after skip=7pt,
        title={Proposition~\thetheorem\if\relax\detokenize{#1}\relax\else\ {\normalfont\itshape\color{black}(#1)}\fi},
        fonttitle=\LabelHeadFont\bfseries\small,
        coltitle=LabBlue,
        attach boxed title to top left={xshift=9pt, yshift=-\tcboxedtitleheight/2},
        boxed title style={enhanced, colback=white, colframe=white, boxrule=0pt, arc=0pt, left=3pt, right=3pt, top=0pt, bottom=0pt},
        before upper={\itshape\setlength{\abovedisplayskip}{4pt}\setlength{\belowdisplayskip}{2pt}\setlength{\abovedisplayshortskip}{4pt}\setlength{\belowdisplayshortskip}{2pt}},
    ]}
    {\end{tcolorbox}}

\DeclareRobustCommand{\pghl}[2]{{\setlength{\fboxsep}{1pt}\colorbox[HTML]{#1}{\vphantom{Ap}#2}}}

\graphicspath{{figures/}}

\title{Unlocking Compositional Visual Generation via Reinforcement Learning}
\author{
  Jialuo Li$^{1}$ \quad Chieh-Yun Chen$^{1}$ \quad Jiannan Huang$^{1}$ \quad Min Shi$^{1}$ \quad Fengzhe Zhou$^{1}$ \quad Humphrey Shi$^{1}$ \\[0.3cm]
  $^{1}$Georgia Tech
}
\date{}

\begin{document}

\shorttitle{Unlocking Compositional Visual Generation via RL}
\shortauthor{Li \etal}
\headerright{\textit{Preprint}}

\maketitle

\input{sections/abstract}

\vspace{-0.22cm}
{\centering
  \begin{tabular*}{0.88\textwidth}{@{}c@{\hskip 1.2em}l@{\hskip 1.8em}@{\extracolsep{\fill}}l@{}}
    \worldwideweb & \textbf{Project Page} & \href{https://jialuo-li.github.io/Imago-Web/}{{\color{LabBlue}\LinkFont https://jialuo-li.github.io/Imago-Web/}}\\[0.22em]
    \github & \textbf{Training Code} & \href{https://github.com/SHI-Labs/Imago}{{\color{LabBlue}\LinkFont https://github.com/SHI-Labs/Imago}}\\[0.22em]
    \github & \textbf{Eval Infra} & \href{https://github.com/SHI-Labs/ImgEval}{{\color{LabBlue}\LinkFont https://github.com/SHI-Labs/ImgEval}}\\[0.22em]
    \huggingface & \textbf{Data \& Model} & \href{https://huggingface.co/collections/shi-labs/imago}{{\color{LabBlue}\LinkFont https://huggingface.co/collections/shi-labs/imago}}
  \end{tabular*}\par}

\vspace{0.26cm}
\noindent\begin{minipage}{\linewidth}
  \centering
  \includegraphics[width=0.96\linewidth]{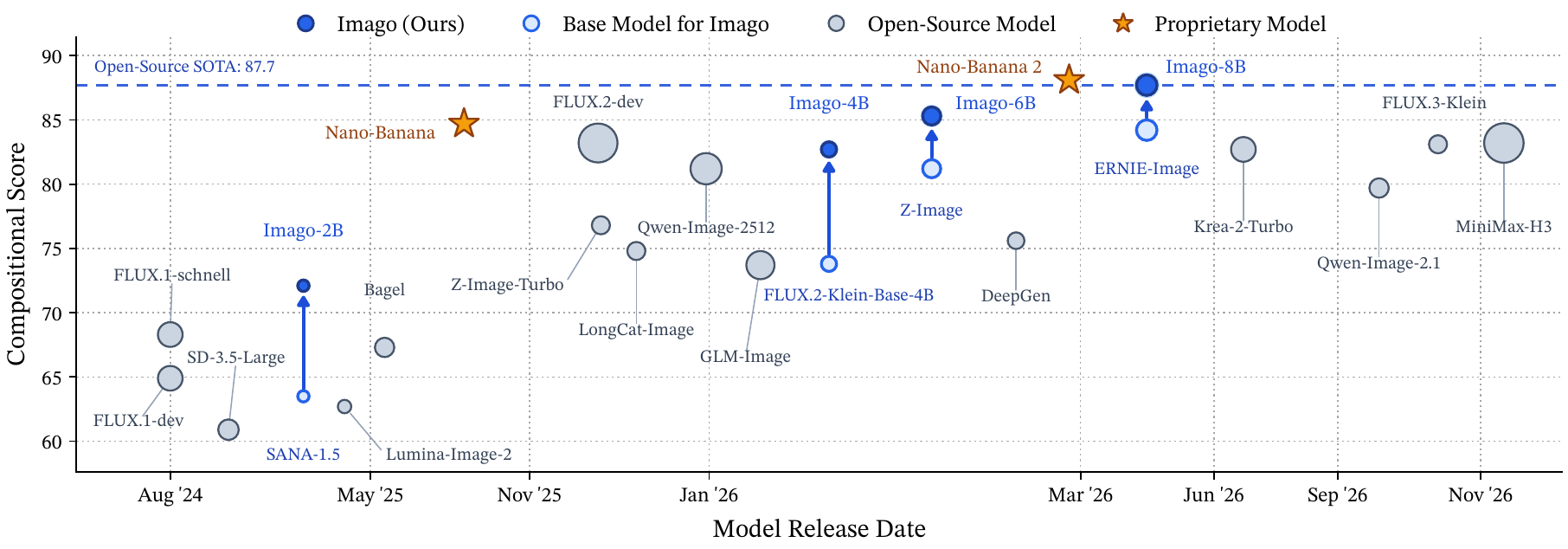}
  \vspace{-5pt}
  \captionof{figure}{Compositional score versus release date across open-source and proprietary T2I models. Circle area reflects parameter count, stars mark proprietary models, and blue arrows show \emph{Imago} RL gains over each base model.}
  \label{fig:teaser}
\end{minipage}

\newpage

\input{sections/introduction}
\input{sections/related_work}
\input{sections/evaluation}
\input{sections/reward}
\input{sections/dataset}
\input{sections/alg}
\input{sections/method}
\input{sections/conclusion}

\bibliographystyle{unsrtnat}
\bibliography{references}

\newpage
\appendix
\onecolumn
\makeappendixtitle

\input{appendix/overview}
\input{appendix/full_related_work}
\input{appendix/eval_details}
\input{appendix/dataset_construction}
\input{appendix/alg_theory}
\input{appendix/training_details}
\input{appendix/tree_analysis}
\input{appendix/dave_analysis}
\input{appendix/unified_imago}
\input{appendix/qualitative}

\end{document}

%% file: sections/abstract.tex
\begin{abstract}

We introduce \emph{Imago}, an online reinforcement learning (RL) post-training recipe for compositional text-to-image (T2I) generation. While online RL can unlock latent compositional capability in pretrained T2I models, prior work centers on policy objectives and leaves evaluation, rewards, prompt corpora, and rollout sampling insufficiently explored. We first audit existing benchmarks and aesthetic metrics to build a length-stratified evaluation suite with an independent visual-appeal metric. Under this controlled protocol, preference-trained rewards may induce reward hacking; what works instead is zero-shot probability-weighted scoring (ProbScore) from a compact multimodal LLM (MLLM), which outperforms preference-trained and prompt-likelihood rewards without requiring larger backbones. Treating the prompt corpus as the RL environment, we construct scene-graph-controlled corpora and show that a two-stage short-to-long curriculum outperforms single-stage training and naive mixing. To improve rollout efficiency and diversity, we combine prefix-sharing tree sampling with training-free feature modulation and velocity norm regularization, cutting compute and gradient variance while raising accuracy. Collectively, applying this recipe yields \emph{Imago}-2B, -4B, -6B, and -8B without sacrificing visual appeal, establishing open-source state-of-the-art results at 6B and 8B while closely approaching Nano-Banana~2. We release our code, prompt corpora, evaluation infrastructure, and model weights as an open recipe for T2I RL post-training.

\end{abstract}

%% file: sections/introduction.tex
\begin{figure*}[t]
  \centering
  \includegraphics[width=0.98\linewidth]{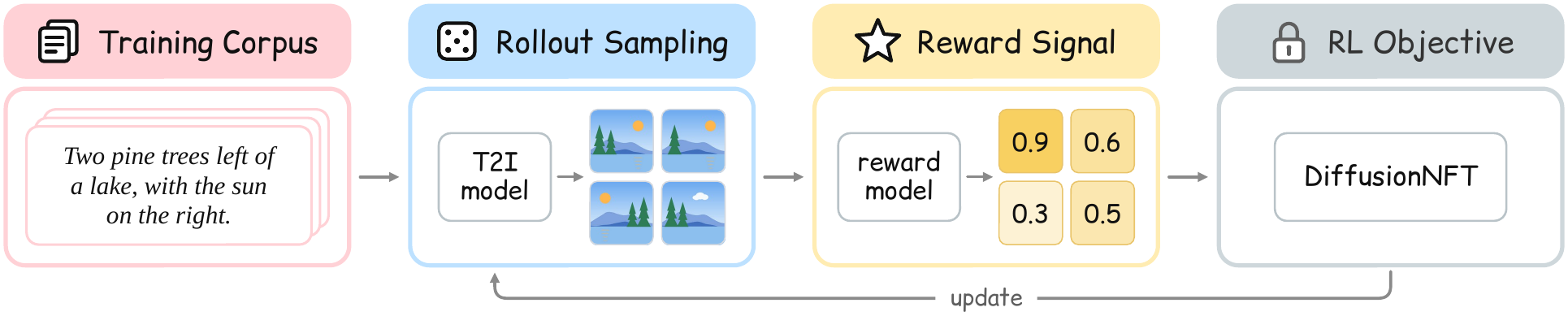}
  \vspace{-4pt}
  \caption{\textbf{Anatomy of online RL for T2I generation.} An online RL loop comprises four core components: the training corpus (Sec.~\ref{sec:dataset}), rollout sampling (Sec.~\ref{sec:alg}), the reward signal (Sec.~\ref{sec:reward}), and the RL objective. While prior work centers on the RL objective, we fix it to DiffusionNFT~\citep{zheng2026diffusionnftonlinediffusionreinforcement} and systematically study the remaining three axes to build the \emph{Imago} recipe.}
  \label{fig:imago_overview}
  \vspace{-6pt}
\end{figure*}

\section{Introduction}
\label{sec:introduction}

Images are not merely surfaces of appearance, but acts of structural formation~\citep{8308ae17-8060-3d76-9070-0fe43657ef9a,sep-depiction}. A portrait preserves likeness; a diagram preserves relation; a scene preserves an underlying order through geometry and light. An image generation system is therefore judged not by aesthetic beauty alone, but by whether that order holds under increasingly complex constraints. Modern text-to-image (T2I) models already render light, texture, and style with fluency~\citep{rombach2022highresolutionimagesynthesislatent,sdxl,drawbench,flux1}. Yet under dense compositional demands, the structure begins to fray: entities slip away, attributes drift onto the wrong objects, and spatial relations unravel~\citep{li2024genaibenchevaluatingimprovingcompositional,longbench-t2i,t2icorebench}. Online reinforcement learning (RL) offers a natural path to close this gap~\citep{black2024trainingdiffusionmodelsreinforcement,prabhudesai2024videodiffusionalignmentreward,liu2025flowgrpotrainingflowmatching,zheng2026diffusionnftonlinediffusionreinforcement}: rather than teaching a pretrained model how to see from scratch, it unlocks what the model already knows, guiding latent visual fluency into faithful structure under complex language.

However, online RL for T2I generation is studied mainly through the policy-update objective~\citep{liu2025flowgrpotrainingflowmatching,xue2025dancegrpounleashinggrpovisual,zheng2026diffusionnftonlinediffusionreinforcement}, leaving the rest of the loop comparatively ad hoc. As illustrated in Fig.~\ref{fig:imago_overview}, once the objective is fixed to a decoupled formulation such as DiffusionNFT~\citep{zheng2026diffusionnftonlinediffusionreinforcement}, three core axes still govern policy improvement. First, the \emph{reward signal} sets the optimization target, but common rewards such as HPSv3~\citep{hpsv3} and UnifiedReward~\citep{unifiedreward} are trained as offline preference evaluators and can induce reward hacking rather than compositional gains. Second, the \emph{training corpus} defines the exploration environment, yet existing pipelines draw from uncontrolled prompt pools, leaving prompt structure, length, and curriculum scheduling unstudied. Third, \emph{rollout sampling} generates the candidate trajectories for each update, where multi-step group sampling dominates compute and suffers from diversity collapse during training~\citep{li2026mixgrpounlockingflowbasedgrpo,li2025branchgrpostableefficientgrpo}.

Before studying these three axes, however, we must first establish a reliable benchmark suite. Widely used benchmarks such as GenEval~\citep{geneval} and DPG-Bench~\citep{dpgbench} rely on short prompts and have largely saturated on modern models, hiding failures under dense compositional constraints. Meanwhile, standard visual-appeal evaluators correlate strongly with one another, so optimizing one preference model while evaluating with another can mask reward hacking. Without reliable metrics along both compositional accuracy and visual appeal, claims about an RL recipe rest on shaky ground.

\begin{figure*}[t]
  \centering
  \includegraphics[width=0.98\linewidth]{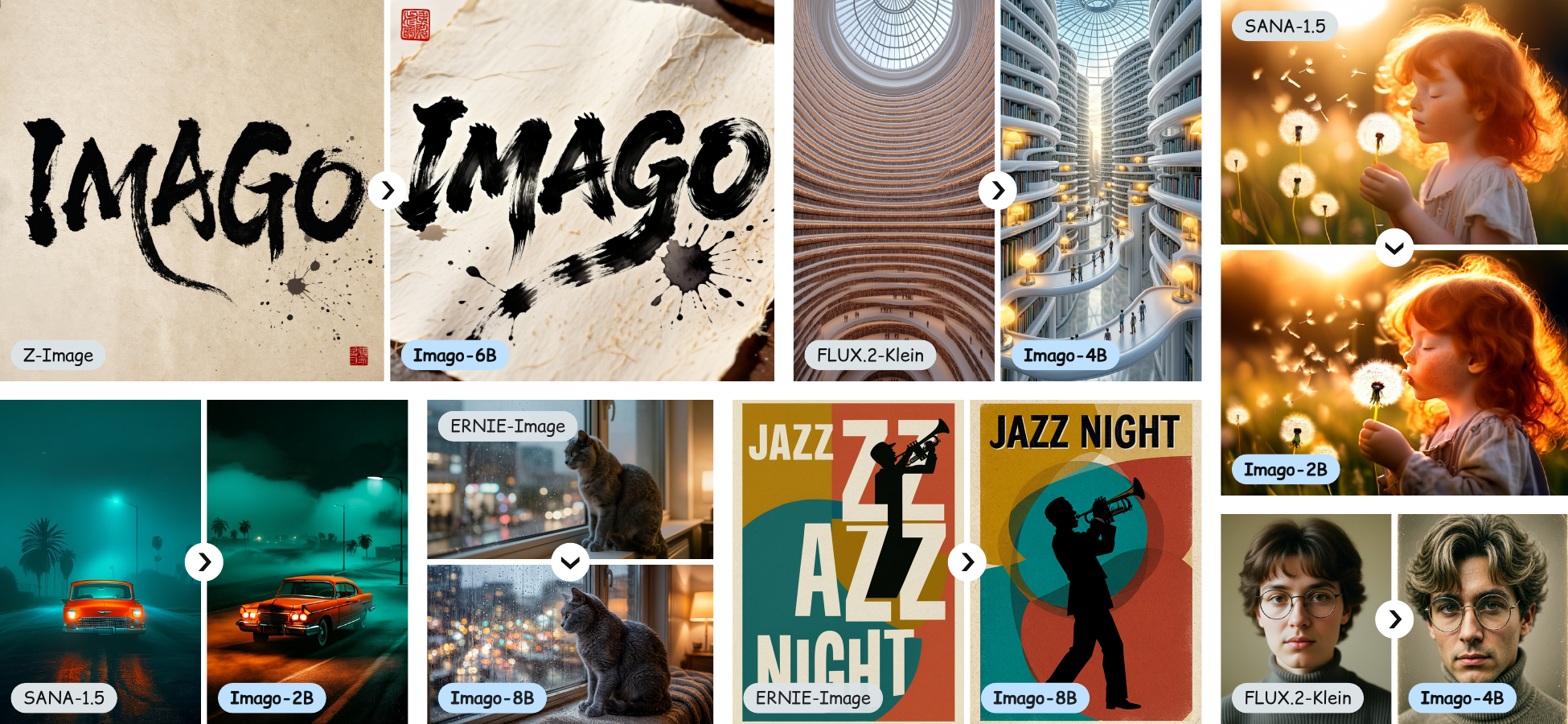}
  \caption{\textbf{Qualitative comparisons between base models and \emph{Imago}.} Each pair compares a base model against its \emph{Imago} counterpart under identical prompts and initial noise (panel badges abbreviate FLUX.2-Klein-Base-4B and SANA-1.5-1.6B); see Appendix~\ref{app:qualitative} for more examples.}
  \label{fig:imago_gallery}
  \vspace{-6pt}
\end{figure*}

In this work, we first build this evaluation suite and then systematically investigate the reward signal, training corpus, and rollout sampling of online RL post-training for T2I generation:

\begin{itemize}[leftmargin=*,itemsep=2pt,topsep=2pt]

\item \textbf{Evaluation suite (Sec.~\ref{sec:preliminaries}).} For compositional capability, we stratify seven benchmarks across short-, medium-, and long-prompt regimes; for visual appeal, we audit preference evaluators to select an independent metric.

\item \textbf{Reward selection (Sec.~\ref{sec:reward}).} We show that zero-shot probability-weighted scoring on a compact pretrained multimodal large language model (MLLM) outperforms preference-trained and prompt-likelihood rewards, improving both compositional accuracy and visual appeal without reward hacking.

\item \textbf{Corpus design (Sec.~\ref{sec:dataset}).} We construct controlled corpora varying in compositional structure and prompt length, and find that a two-stage short-to-long curriculum outperforms single-stage training and naive prompt mixing.

\item \textbf{Rollout sampling (Sec.~\ref{sec:alg}).} We improve rollout efficiency and diversity by combining prefix-sharing tree sampling with training-free feature modulation and velocity norm regularization, accelerating training while strengthening compositional performance.

\item \textbf{The \emph{Imago} recipe (Sec.~\ref{sec:method}).} Synthesizing these findings, we apply this recipe across four model scales to produce \emph{Imago}-2B through \emph{Imago}-8B, achieving new open-source state-of-the-art compositional performance while preserving or improving visual appeal (Figs.~\ref{fig:teaser} and~\ref{fig:imago_gallery}).

\end{itemize}

%% file: sections/related_work.tex
\section{Related Work: Online RL for Text-to-Image Generation}
\label{sec:related_work}

Online RL for T2I generation comprises four core components: the reward signal, the training corpus, the policy-update objective, and rollout sampling. We organize prior work below around rewards, corpora, and algorithmic components, and provide an extended survey in Appendix~\ref{app:related_work_full}.

\noindent \textbf{Reward modeling.}
Reward signals for T2I RL rely primarily on learned human-preference models~\citep{imagereward,pickscore,hpsv3,unifiedreward}, alongside structured, reasoning, or scaled variants~\citep{liang2024richhumanfeedbacktexttoimage,feng2025rubricrl,wu2025rewarddance,rationalrewards}, intrinsic signals~\citep{bahng2025cycleconsistencyasreward,solace2026}, and zero-shot MLLM rewards based on visual question answering (VQA), likelihoods, or probability-weighted scoring~\citep{vqascore,wu2024qalign,promptecho,spectrareward,huang2026alphagrpo}. In online RL, however, optimizing learned preference models frequently induces reward hacking and aesthetic overoptimization~\citep{amodei2016concreteproblemsaisafety,gao2022scalinglawsrewardmodel,skalse2022rewardhacking,wang2025prefgrpopairwisepreferencereward,gar_do,hong2026understandingrewardhacking}. Rather than training a new evaluator, we systematically audit established reward paradigms to identify which signal reliably improves compositional capability without preference overoptimization.

\noindent \textbf{Training corpus and curriculum.}
T2I models are pretrained on large image--text collections and often fine-tuned on preference datasets~\citep{schuhmann2022laion5b,sun2023journeydb,pickscore,wu2023humanpreferencescorev2}. During online RL, the prompt corpus defines the distribution over which the T2I model explores and receives feedback. Most studies sample from uncontrolled, heterogeneous prompt pools~\citep{black2024trainingdiffusionmodelsreinforcement,fan2023dpokreinforcementlearningfinetuning,liu2025flowgrpotrainingflowmatching,xue2025dancegrpounleashinggrpovisual,li2026mixgrpounlockingflowbasedgrpo}, whereas recent work shows that prompt design, synthetic curricula, and staged training shape generalization~\citep{wang2026promptrl,wang2025syntheticcurriculum,croitoru2025curriculumdpo}. Treating the corpus as a primary design variable, we construct controlled short- and long-prompt corpora from scene graphs and pair them with a two-stage short-to-long curriculum.

\noindent \textbf{Algorithm: objective and sampling.}
Early T2I alignment spanned online policy gradients~\citep{black2024trainingdiffusionmodelsreinforcement,fan2023dpokreinforcementlearningfinetuning}, direct reward backpropagation~\citep{imagereward,clark2023directlyfinetuningdiffusion}, and offline preference optimization~\citep{wallace2023diffusionmodelalignmentusing,yang2023usinghumanfeedbackdiffusion,liang2024aestheticposttrainingdiffusion}. Modern online RL for flow-matching T2I models divides into coupled likelihood-ratio methods~\citep{liu2025flowgrpotrainingflowmatching,xue2025dancegrpounleashinggrpovisual,li2026mixgrpounlockingflowbasedgrpo,he2025tempflowgrpo}, which tie policy updates to discretized reverse stochastic differential equation (SDE) transition probabilities, and decoupled forward-process methods such as DiffusionNFT~\citep{zheng2026diffusionnftonlinediffusionreinforcement,xue2025awm,mcallister2025fpo}, which optimize directly over generated images without reverse transition likelihoods. We fix the objective to DiffusionNFT because decoupling the objective from the sampler lets us study rollout sampling freely while achieving stronger performance than coupled baselines such as Flow-GRPO. For rollout sampling, prior work improves efficiency via shorter stochastic windows or Group Relative Policy Optimization (GRPO) tree branching~\citep{li2026mixgrpounlockingflowbasedgrpo,li2025branchgrpostableefficientgrpo,ding2025treegrpo}, and promotes diversity through diversity-aware RL~\citep{gar_do,liu2025diversegrpo} and inference-time diversification~\citep{corso2024particle,sadat2024cads,li2026divin,kwon2026dave}. Building on DiffusionNFT, we combine prefix-sharing tree sampling, per-sample feature modulation via DAVE, and velocity norm regularization to improve rollout efficiency and diversity while keeping training stable.

%% file: sections/evaluation.tex
\begin{figure*}[t]
  \centering
  \resizebox{\linewidth}{!}{%
    \includegraphics[height=100bp, trim=8.1 10.7 6.2 5.7, clip]{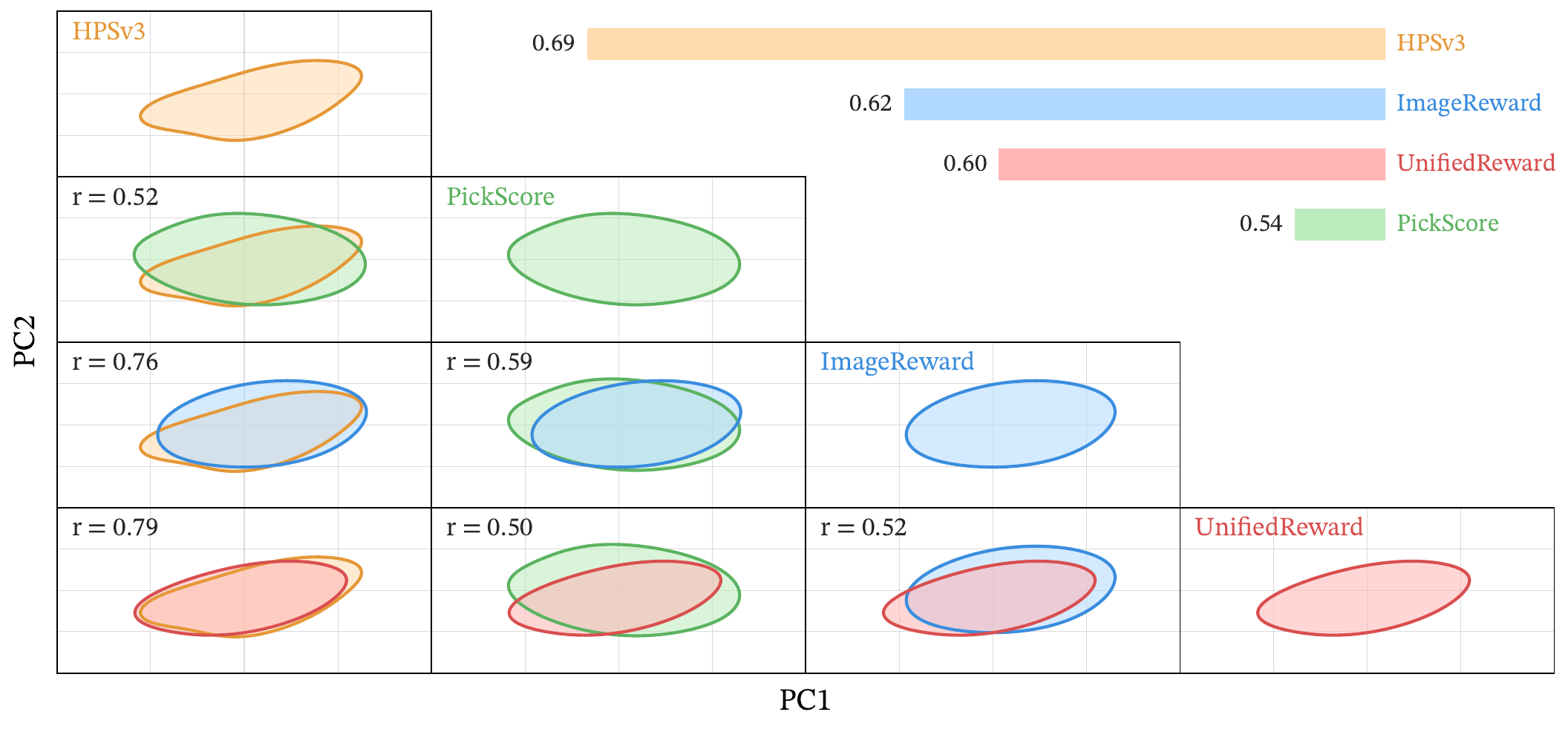}%
    \hspace{13bp}%
    \includegraphics[height=100bp, trim=11.0 12.7 9.3 12.7, clip]{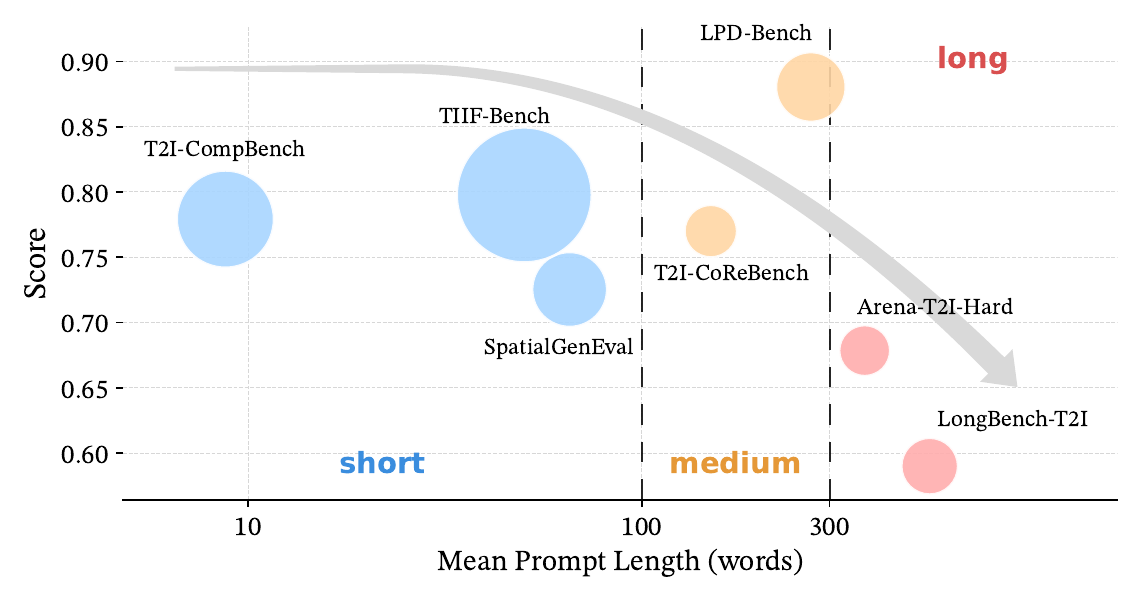}}%
  \vspace{-3.5pt}
  \caption{\textbf{Left:} Principal component analysis (PCA) projection of four preference evaluators onto two principal components (protocol in Appendix~\ref{app:eval_pca}). Pairwise panels report Pearson correlations ($r$), and the bar chart summarizes each evaluator's mean correlation ($\bar{r}$) with the others. \textbf{Right:} Seven compositional benchmarks plotted by mean prompt length (x-axis, log scale) and mean score across 26 T2I models (y-axis). Bubble sizes indicate sample counts, and vertical dashed lines delineate the short-, medium-, and long-prompt regimes.}
  \label{fig:eval_overview}
\end{figure*}

\section{Evaluating Text-to-Image Generation}
\label{sec:preliminaries}

Developing effective RL recipes for T2I generation requires a reliable evaluation protocol. We evaluate T2I models along two complementary dimensions: \textit{compositional capability}, which measures how faithfully a model follows text prompts, and \textit{visual appeal}, which captures overall perceptual quality~\citep{lee2023holisticevaluationtexttoimagemodels,liang2024richhumanfeedbacktexttoimage}. For compositional capability, we compile a benchmark suite spanning short, medium, and long prompts (Sec.~\ref{sec:eval_composition}). For visual appeal, we audit common preference evaluators to identify the most independent metric for studying RL recipes (Sec.~\ref{sec:eval_appeal}).

\subsection{Compositional Benchmarks}
\label{sec:eval_composition}

Widely used compositional benchmarks such as GenEval~\citep{geneval} and DPG-Bench~\citep{dpgbench} have two limitations: they rely on short prompts such as ``\textit{a red dog},'' giving limited insight under longer constraints, and their scores have largely saturated on modern models~\citep{geneval2,tang2025exploringdeepfusion}.

To address these limitations, we select seven benchmarks spanning three regimes based on mean prompt length: short (under 100 words), medium (100 to 300 words), and long (over 300 words). The short-prompt regime comprises T2I-CompBench~\citep{huang2025t2icompbenchenhancedcomprehensivebenchmark}, TIIF-Bench~\citep{tiifbench}, and SpatialGenEval~\citep{spatialgeneval}. T2I-CoReBench~\citep{t2icorebench} and LPD-Bench~\citep{lpdbench} form the medium-prompt regime, and Arena-T2I-Hard~\citep{arenat2ihard} and LongBench-T2I~\citep{longbench-t2i} the long-prompt regime. Across all seven benchmarks, we use Kimi-K2.6~\citep{kimik25} as the default MLLM judge. Appendix~\ref{app:eval_details} provides the detailed evaluation settings.

To verify that this suite avoids saturation, we evaluate 26 T2I models~\citep{z-image,flux2,flux1,sd3,sdxl,bagel,qwenimage,deepgen,glm_image,xie2025sana15,lumina-image,longcatimage,nanobanana,ernieimage,krea2,qwenimage21,flux3klein,minimaxh3image} across all seven benchmarks and normalize each metric to $[0,1]$. Tab.~\ref{tab:eval_generation_settings} lists the evaluated models and their inference settings. Across models, average scores range from 0.73 to 0.80 on short-prompt benchmarks and from 0.59 to 0.68 on long-prompt benchmarks (Fig.~\ref{fig:eval_overview}, right), verifying that the suite avoids saturation and preserves substantial evaluation headroom.

\subsection{Visual Appeal Evaluator}
\label{sec:eval_appeal}

Learned human-preference models are commonly used to measure visual appeal. However, adopting correlated preference models as both RL training rewards and evaluation metrics introduces evaluation bias, favoring models tuned on aligned objectives~\citep{gao2022scalinglawsrewardmodel,amodei2016concreteproblemsaisafety,liu2025flowgrpotrainingflowmatching}. To assess this mutual dependency, we evaluate four common preference models: PickScore~\citep{pickscore}, ImageReward~\citep{imagereward}, HPSv3~\citep{hpsv3}, and UnifiedReward~\citep{unifiedreward}. Each evaluator scores the 26 models' outputs across all seven benchmarks; we standardize model means within each benchmark and compute pairwise Pearson correlations over the pooled model--benchmark entries (standardization and PCA details in Appendix~\ref{app:eval_pca}).

As shown in Fig.~\ref{fig:eval_overview} (left), PickScore displays the lowest average correlation with the other candidates ($\bar{r}=0.54$), whereas the remaining models exhibit higher average correlations ($\bar{r}=0.60$ to $0.69$, with pairwise correlations reaching $r=0.79$). Because it provides the most independent assessment, we select PickScore to evaluate visual appeal throughout this paper. Furthermore, because preference evaluators remain sensitive to text alignment, we evaluate over the 200 DrawBench~\citep{drawbench} prompts, whose concise descriptions are reliably satisfied by modern models to isolate visual appeal from compositional failures.

%% file: sections/reward.tex
\begin{figure*}[t]
  \centering
  \includegraphics[width=0.98\linewidth]{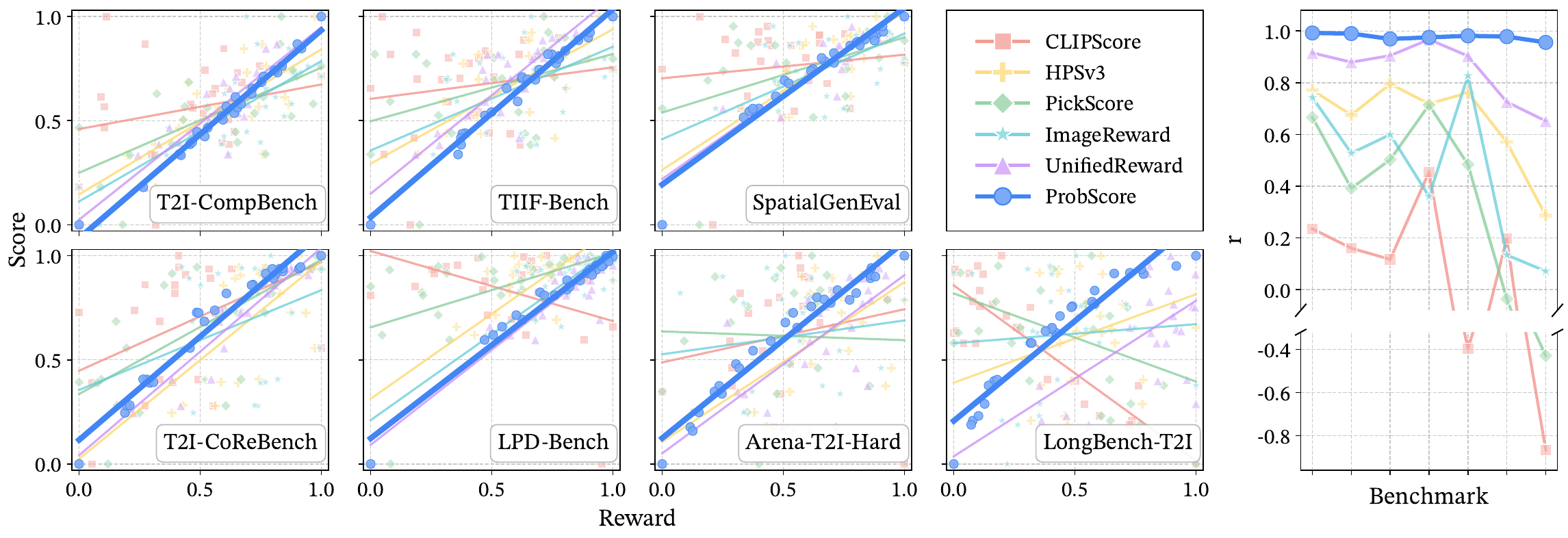}
  \vspace{-6pt}
  \caption{\textbf{Cross-model comparison of six candidate rewards.} The seven benchmark panels plot 26 T2I models by their min-max normalized mean reward scores (x-axis) against normalized benchmark scores (y-axis), with linear regression fits. The right panel reports the corresponding Pearson correlations ($r$), with benchmarks ordered from left to right by increasing prompt length.}
  \label{fig:alignment_reward}
  \vspace{-6pt}
\end{figure*}

\section{The Choice of the Reward Signal}
\label{sec:reward}

Optimizing T2I models via RL requires establishing a target evaluation objective, and then formulating a reliable reward signal to guide optimization toward it. Having established the evaluation suites in Sec.~\ref{sec:preliminaries}, this section focuses on the reward signal. We analyze different rewards from two perspectives: first as evaluators, measuring how reliably they track compositional capability (Sec.~\ref{sec:reward_evaluation}); and second as training signals, assessing how effectively they guide the models (Sec.~\ref{sec:reward_training}). Finally, we investigate whether scaling the reward backbone yields further improvements (Sec.~\ref{sec:reward_scaling}).

\subsection{Reward as an Offline Evaluator}
\label{sec:reward_evaluation}

Before deploying a reward model within the RL loop, we evaluate whether its scores correlate with the compositional benchmarks we aim to optimize. Specifically, we assess candidate rewards on the prompt--image pairs generated by the 26 T2I models across all benchmarks from Sec.~\ref{sec:eval_composition}. For each benchmark, we compute the Pearson correlation between reward scores and benchmark scores, measuring how reliably each reward tracks compositional capability.

\noindent \textbf{Candidate rewards.} We evaluate six reward models across two paradigms: preference-trained models (HPSv3~\citep{hpsv3}, PickScore~\citep{pickscore}, ImageReward~\citep{imagereward}, and UnifiedReward~\citep{unifiedreward}) and pretrained models evaluated zero-shot (CLIPScore~\citep{clipscore} alongside our proposed formulation, which we designate ProbScore). For ProbScore, given an image $x$, a prompt $c$, and the evaluation template $q$ below, we prompt Qwen3.5-9B~\citep{qwen35} to rate semantic alignment and compute the probability-weighted score under the model's next-token distribution over $\{1,\ldots,10\}$ in a single forward pass:
\begin{equation}
  r_{\mathrm{prob}}(x,c) = \frac{1}{10}\sum\nolimits_{s=1}^{10} s\, \tilde{p}_\phi(s\mid x,c,q),
  \qquad
  \tilde{p}_\phi(s\mid x,c,q) = \frac{p_\phi(s\mid x,c,q)}{\sum_{s'=1}^{10} p_\phi(s'\mid x,c,q)},
  \label{eq:probscore}
\end{equation}
where $p_\phi$ denotes the frozen MLLM's next-token probability over the rubric support. Since UnifiedReward and ProbScore share the same Qwen3.5-9B backbone and differ only in preference tuning, this comparison directly isolates how preference tuning affects a reward model's ability to assess compositional quality.

\begin{tcolorbox}[
    colback=gray!8,
    colframe=gray!50,
    arc=1pt,
    boxrule=0.4pt,
    left=6pt, right=6pt, top=5pt, bottom=5pt,
    before skip=8pt, after skip=8pt,
    title={\bfseries ProbScore prompt template},
    fonttitle=\small,
    fontupper=\small,
  ]
  \textbf{System:} You are an expert image evaluator. Please assess how accurately the provided image matches the text prompt. Apply maximum strictness. Score the alignment on a scale from 1 to 10, where 1 means completely mismatched and 10 means perfectly matched. Output your response strictly in the following JSON format: \texttt{\{"score": <integer\_between\_1\_and\_10>\}}\quad \textbf{User:} \texttt{<image>} \texttt{Text Prompt: "<prompt>"}
\end{tcolorbox}

\noindent \textbf{Zero-shot ProbScore tracks composition most reliably.}
As shown in Fig.~\ref{fig:alignment_reward}, ProbScore achieves the highest Pearson correlation across all seven benchmarks and maintains high correlation as prompt length increases, whereas other rewards degrade. In the matched-backbone comparison, UnifiedReward consistently underperforms ProbScore despite sharing the same base MLLM. This discrepancy indicates that preference fine-tuning can bias the model toward broad perceptual preferences, weakening its ability to verify compositional constraints.

\begin{figure*}[t]
  \centering
  \includegraphics[width=0.98\linewidth]{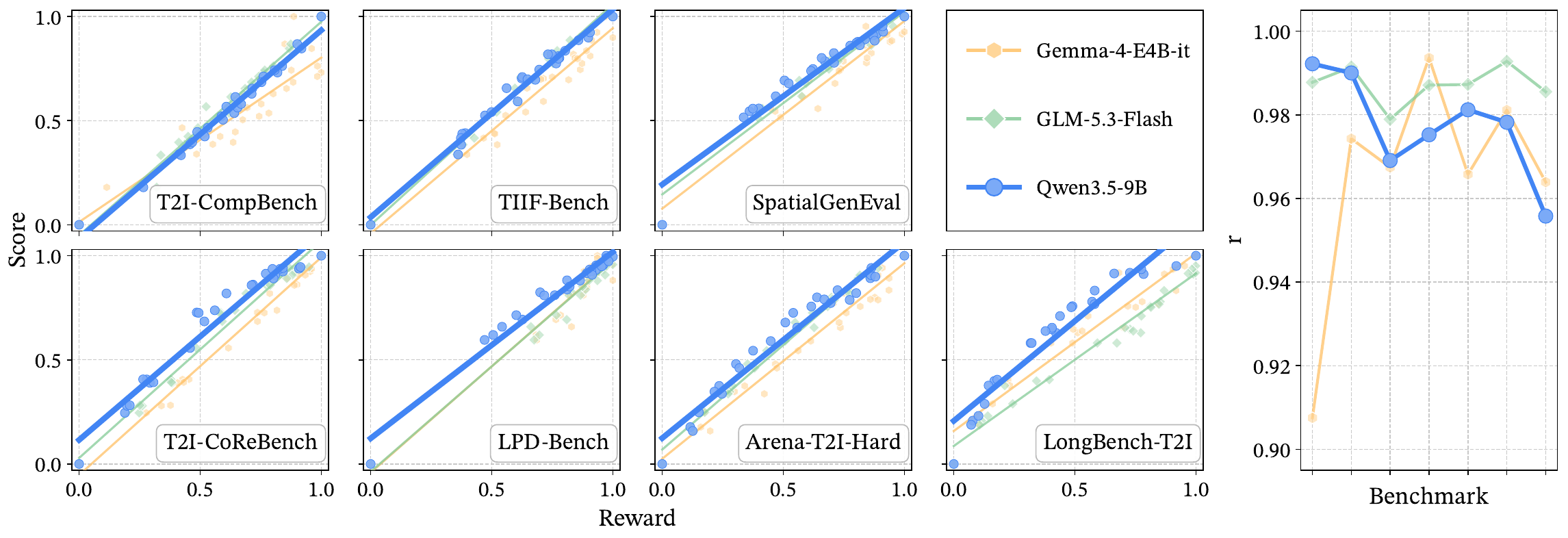}
  \vspace{-6pt}
  \caption{\textbf{Cross-family comparison of ProbScore.} We compare ProbScore instantiated with different MLLMs under identical evaluation settings. The seven benchmark panels plot 26 T2I models by their min-max normalized mean reward scores (x-axis) against normalized benchmark scores (y-axis), with linear regression fits per backbone. The right panel reports the corresponding Pearson correlations ($r$), with benchmarks ordered from left to right by increasing prompt length.}
  \label{fig:probscore_backbones}
  \vspace{10pt}
  \captionof{table}{\textbf{Compositional performance across four candidate reward models.} Scores are reported on each benchmark's native scale for the original base models and fine-tuned variants. \textbf{Bold} marks the best score for each benchmark.}
  \label{tab:reward_composition}
  \resizebox{0.95\linewidth}{!}{%
    \begin{tabular}{l | *{7}{>{\centering\arraybackslash}p{1.9cm}}}
      \toprule
      Reward
                                                           & \makecell{T2I\\CompBench}
                                                           & \makecell{TIIF\\Bench}
                                                           & \makecell{Spatial\\GenEval}
                                                           & \makecell{T2I\\CoReBench}
                                                           & \makecell{LPD\\Bench}
                                                           & \makecell{Arena-T2I\\Hard}
                                                           & \makecell{LongBench\\T2I}                                                                                       \\
      \specialrule{\lightrulewidth}{\aboverulesep}{0pt}
      \rowcolor{gray!10} \multicolumn{8}{l}{\rule[-0.8ex]{0pt}{3.2ex}\textit{FLUX.2-Klein-Base-4B}}                                                                          \\
      Base (w/o RL)                                        & 3.836          & 77.07          & 71.63          & 77.21          & 88.80         & 67.67         & 2.880          \\
      CLIPScore                                            & 3.896          & 79.88          & 72.58          & 77.55          & 89.01         & 67.51         & 2.685          \\
      HPSv3                                                & 3.790          & 75.60          & 68.82          & 74.99          & 87.48         & 60.12         & 2.551          \\
      UnifiedReward                                        & 3.924          & 80.37          & 74.33          & 81.74          & 90.15         & 71.33         & 2.946          \\
      \rowcolor{cyan!10} \rule[-0.8ex]{0pt}{3.2ex}ProbScore & \textbf{3.980} & \textbf{82.11} & \textbf{77.68} & \textbf{85.42} & \textbf{91.62} & \textbf{75.11} & \textbf{3.324} \\
      \specialrule{\lightrulewidth}{\aboverulesep}{0pt}
      \rowcolor{gray!10} \multicolumn{8}{l}{\rule[-0.8ex]{0pt}{3.2ex}\textit{Z-Image}}                                                                                       \\
      Base (w/o RL)                                        & 3.978          & 85.68          & 77.91          & 90.79          & 91.10         & 77.97         & 3.256          \\
      CLIPScore                                            & 4.005          & 86.05          & 77.51          & 91.16          & 91.26         & 77.58         & 3.296          \\
      HPSv3                                                & 3.938          & 81.41          & 74.15          & 89.42          & 89.39         & 70.21         & 2.989          \\
      UnifiedReward                                        & 4.046          & 85.49          & 78.58          & 93.18          & 91.46         & 79.24         & 3.430          \\
      \rowcolor{cyan!10} \rule[-0.8ex]{0pt}{3.2ex}ProbScore & \textbf{4.127} & \textbf{87.97} & \textbf{81.93} & \textbf{94.62} & \textbf{92.36} & \textbf{80.95} & \textbf{3.557} \\
      \bottomrule
    \end{tabular}%
  }
  \vspace{-6pt}
\end{figure*}

\noindent \textbf{ProbScore generalizes across MLLM families.}
To verify that the high correlations of ProbScore are not specific to the Qwen3.5 family, we substitute Qwen3.5-9B with Gemma-4-E4B-it~\citep{gemma4} and GLM-5.3-Flash~\citep{glm5} under identical settings. As shown in Fig.~\ref{fig:probscore_backbones}, all three MLLM families achieve consistently high mean correlations across the seven benchmarks and maintain strong alignment as prompt length increases. This confirms that the effectiveness of ProbScore stems from its probability-weighted rubric formulation rather than a specific MLLM family.

\begin{figure*}[t]
  \centering
  \includegraphics[width=0.98\linewidth]{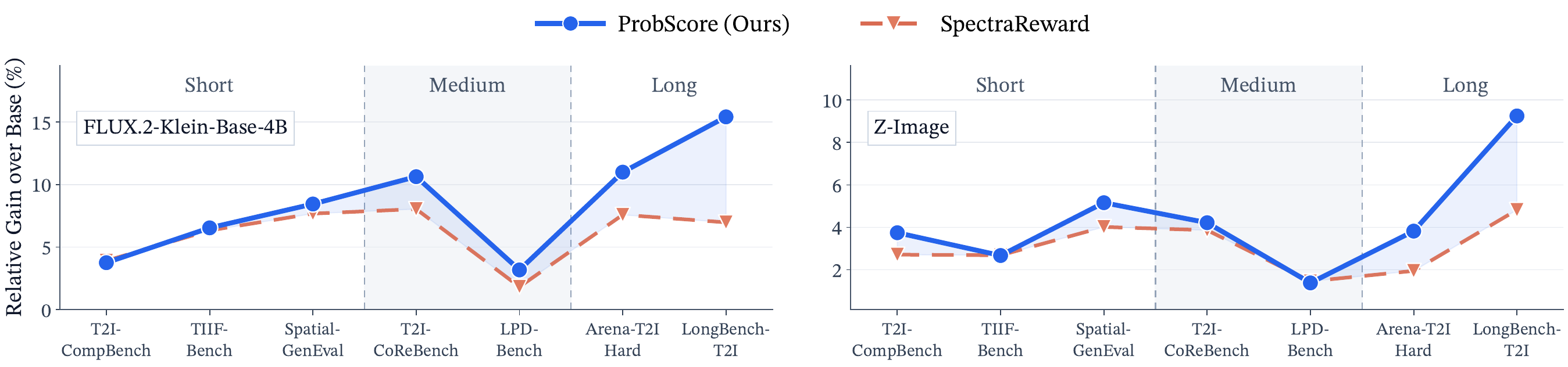}
  \vspace{-3pt}
  \caption{\textbf{Per-benchmark comparison between ProbScore and SpectraReward across prompt-length regimes.} Relative gains over the base models are reported across all seven compositional benchmarks, grouped into short-, medium-, and long-prompt regimes, for FLUX.2-Klein-Base-4B (left) and Z-Image (right) using the same Qwen3.5-9B backbone.}
  \label{fig:reward_spectra}
  \vspace{10pt}

  \begin{minipage}[t]{0.695\linewidth}
    \vspace{0pt}
    \centering
    \includegraphics[width=\linewidth]{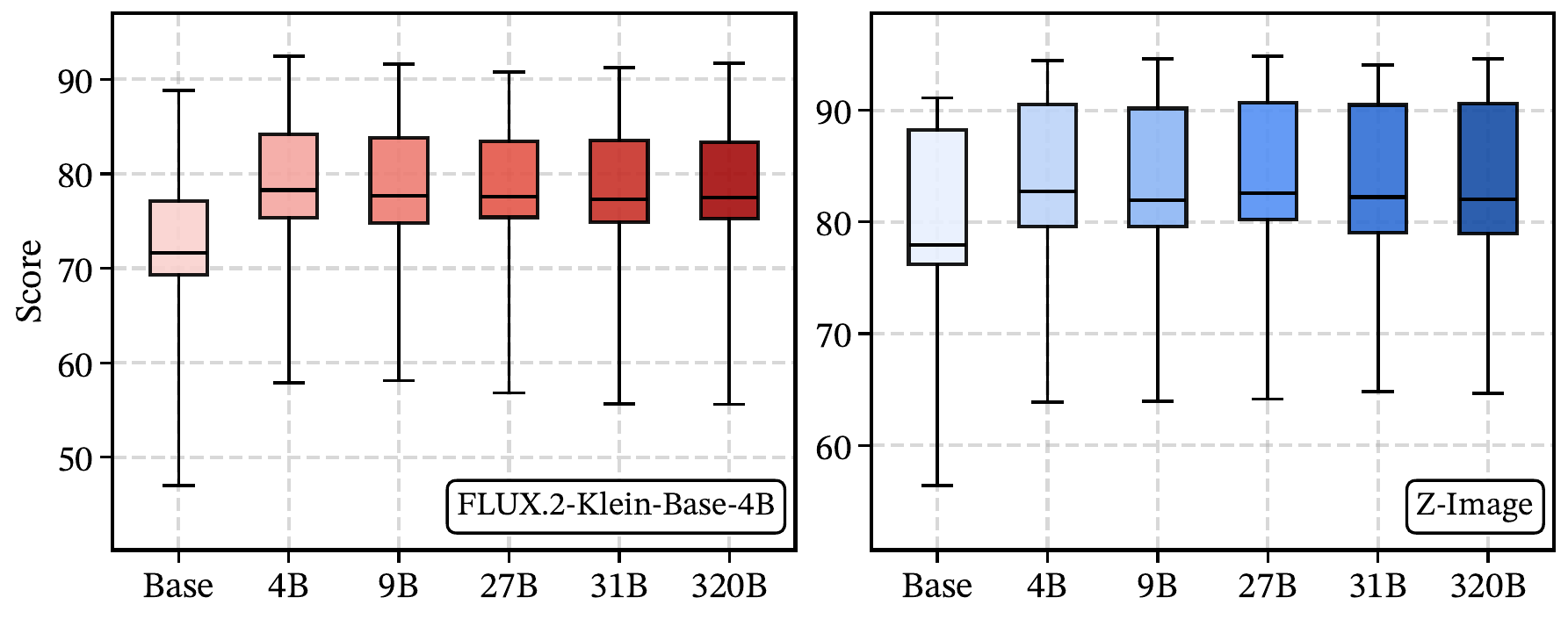}
    \captionof{figure}{\textbf{Compositional performance across ProbScore backbone sizes.} Box plots show normalized scores across seven benchmarks (mapping $1\text{--}5$ via \mbox{$(s - 1)/4 \times 100$}) before (Base) and after RL across Qwen3.5 (4B, 9B, 27B), Gemma-4-31B, and GLM-5.3-Flash (320B). Lines mark medians and whiskers mark ranges.}
    \label{fig:reward_scaling}
  \end{minipage}\hfill
  \begin{minipage}[t]{0.285\linewidth}
    \vspace{0pt}
    \centering
    \captionof{table}{\textbf{Visual appeal.} Mean PickScore ($\times 100$) on 200 DrawBench prompts. \textbf{Bold}: best.}
    \label{tab:reward_wrap}
    \vspace{-6.5pt}
    \renewcommand{\arraystretch}{0.95}
    \setlength{\tabcolsep}{5pt}
    \resizebox{\linewidth}{!}{%
      \begin{tabular}{l|cc}
        Reward                        & \rotatebox{85}{FLUX.2-Klein-Base-4B} & \rotatebox{85}{Z-Image} \\
        \midrule
        Base (w/o RL)                 & 22.35                          & 22.37                   \\
        + CLIPScore                   & 22.46                          & 22.41                   \\
        + HPSv3                       & 22.80                          & 23.09                   \\
        + UnifiedReward               & 22.91                          & \textbf{23.17}          \\
        \rowcolor{cyan!10} + ProbScore & \textbf{22.92}                 & 23.01                   \\
        \bottomrule
      \end{tabular}%
    }
  \end{minipage}
  \vspace{-6pt}
\end{figure*}

\begin{table*}[t]
  \centering
  \caption{\textbf{Benchmark correlation across ProbScore backbone sizes.} Values report Pearson correlations across the 26 T2I models between ProbScore and compositional benchmark scores. \textbf{Bold} marks the highest value per column.}
  \label{tab:reward_backbone_correlation}
  \resizebox{0.9\linewidth}{!}{%
    \begin{tabular}{l|c|*{7}{c}}
      \toprule
      Backbone      & Mean                              & \makecell{T2I\\CompBench} & \makecell{TIIF\\Bench} & \makecell{Spatial\\GenEval} & \makecell{T2I\\CoReBench} & \makecell{LPD\\Bench} & \makecell{Arena-T2I\\Hard} & \makecell{LongBench\\T2I} \\
      \midrule
      Qwen3.5-4B    & \cellcolor{cyan!10}\textbf{0.987} & 0.991                     & \textbf{0.993}         & 0.978                       & 0.986                     & 0.988                 & 0.990                      & 0.981 \\
      Qwen3.5-9B    & \cellcolor{cyan!10}0.977          & 0.992                     & 0.990                  & 0.969                       & 0.975                     & 0.981                 & 0.978                      & 0.956 \\
      Qwen3.5-27B   & \cellcolor{cyan!10}0.965          & 0.987                     & 0.985                  & 0.930                       & 0.956                     & 0.985                 & 0.974                      & 0.939 \\
      \midrule
      Gemma-4-31B   & \cellcolor{cyan!10}0.984          & \textbf{0.993}            & 0.988                  & 0.963                       & 0.973                     & \textbf{0.995}        & 0.984                      & \textbf{0.991} \\
      GLM-5.3-Flash & \cellcolor{cyan!10}\textbf{0.987} & 0.988                     & 0.991                  & \textbf{0.979}              & \textbf{0.987}            & 0.987                 & \textbf{0.993}             & 0.986 \\
      \specialrule{\heavyrulewidth}{\belowrulesep}{0pt}
    \end{tabular}%
  }
  \vspace{-6pt}
\end{table*}

\subsection{Reward as an Online Training Signal}
\label{sec:reward_training}

High benchmark correlation does not guarantee optimization efficacy; to test this connection, we evaluate Qwen3.5-9B ProbScore, CLIPScore, HPSv3, and UnifiedReward as RL rewards while holding all other training configurations constant. Specifically, we fine-tune FLUX.2-Klein-Base-4B for 500 steps and Z-Image for 300 steps using DiffusionNFT~\citep{zheng2026diffusionnftonlinediffusionreinforcement}. During training, we apply neither classifier-free guidance (CFG)~\citep{ho2022classifierfreediffusionguidance} nor KL regularization~\citep{kullback1951information}; at evaluation, each model uses its standard configuration. The complete experimental setup is detailed in Appendix~\ref{app:training_details}.

\noindent \textbf{Benchmark correlation translates to training performance.}
As reported in Tab.~\ref{tab:reward_composition}, training with ProbScore yields the highest compositional scores across both base models on all seven benchmarks. Crucially, the comparison between ProbScore and UnifiedReward directly mirrors our findings in Sec.~\ref{sec:reward_evaluation}: the reward model that tracks benchmark scores better also trains a better T2I model. This consistency confirms that benchmark correlation reliably predicts how well a reward guides model training.

\noindent \textbf{ProbScore preserves visual appeal without reward hacking.}
As reported in Tab.~\ref{tab:reward_wrap}, ProbScore achieves visual appeal scores comparable to preference-trained rewards across both base models. Qualitative comparisons in Fig.~\ref{fig:reward_visual} (Appendix~\ref{app:qualitative}) support this finding. Preference-trained rewards such as HPSv3 frequently suffer from reward hacking, generating unprompted subjects to artificially increase aesthetic scores. In contrast, ProbScore preserves prompt fidelity while improving overall visual quality. We attribute this quality gain partly to training without CFG. Because ProbScore evaluates unguided samples during optimization, the T2I model must produce clear images for the MLLM to recognize and reward semantic alignment, which in turn encourages higher visual quality.

\noindent \textbf{ProbScore avoids the token dilution of prompt likelihood.}
We compare ProbScore against SpectraReward~\citep{spectrareward}, a single-pass training-free reward on the same frozen MLLM $p_\phi$ that scores an image $x$ by its mean log-likelihood of reconstructing the $L$-token prompt $c=(c_1,\ldots,c_L)$:
\begin{equation}
  r_{\mathrm{prob}}(x,c)=\frac{1}{10}\sum\nolimits_{s=1}^{10} s\, \tilde{p}_\phi(s\mid x,c,q),
  \qquad\quad
  r_{\mathrm{SR}}(x,c)=\frac{1}{L}\sum\nolimits_{l=1}^{L}\log p_\phi(c_l\mid x,c_{<l}).
  \label{eq:ps_sr}
\end{equation}
Both produce continuous single-pass rewards, but aggregate alignment differently. In Fig.~\ref{fig:reward_spectra}, ProbScore outperforms SpectraReward across all three prompt-length regimes on both base models, and the margin widens as prompts grow longer. We attribute this gap to token dilution: on prompts spanning hundreds of tokens, averaging over all positions in Eq.~\eqref{eq:ps_sr} can dilute compositional errors, such as an omitted entity or broken spatial relation, across syntactic and function words. In contrast, ProbScore rates holistic semantic alignment directly, allowing it to penalize missing constraints regardless of prompt length.

\subsection{Scaling the Reward Backbone}
\label{sec:reward_scaling}

Having shown that ProbScore provides an effective reward, we next investigate whether scaling the underlying MLLM backbone further improves compositional performance. Keeping all training settings identical to Sec.~\ref{sec:reward_training}, we evaluate Qwen3.5 across three parameter scales (4B, 9B, and 27B) alongside two larger backbones from other families: Gemma-4-31B~\citep{gemma4} and GLM-5.3-Flash-320B-A18B~\citep{glm5}.

\noindent \textbf{Scaling the reward backbone brings no further gain.}
In Fig.~\ref{fig:reward_scaling}, all five backbones from 4B to 320B parameters yield similar compositional gains on both T2I models, clustering in a narrow band without an upward trend. Within the Qwen3.5 family, the 4B and 9B backbones match or slightly surpass the 27B variant. Extending to Gemma-4-31B and GLM-5.3-Flash likewise adds no gain over Qwen3.5-9B despite much higher inference cost.

\noindent \textbf{Benchmark correlation already saturates at small scales.}
We attribute this plateau to early saturation in offline benchmark alignment. In Tab.~\ref{tab:reward_backbone_correlation}, all five backbones already achieve near-ceiling correlation across the seven benchmarks, with Qwen3.5-4B matching or exceeding larger models. Consistent with Sec.~\ref{sec:reward_training}, because larger backbones do not track compositional accuracy more faithfully, scaling the reward model does not translate into stronger training guidance.

\vspace{5pt}
\begin{insightbox}
  \hspace{2pt}\textcolor{black}{\faBookmark}\hspace{3pt}
  \textbf{Offline correlation predicts RL effectiveness.} A reward's correlation with compositional benchmarks reliably forecasts how well it guides training. Screening candidates offline identifies strong rewards without costly RL trials and explains why larger reward backbones plateau once correlation saturates.
  \vspace{5pt}

  \hspace{2pt}\textcolor{black}{\faBookmark}\hspace{3pt}
  \textbf{Compact frozen MLLMs make effective zero-shot rewards.} Applying ProbScore to a small pretrained MLLM improves compositional accuracy across prompt lengths while preserving visual appeal. It avoids both the reward hacking of preference-trained models and the token dilution of prompt likelihood.
\end{insightbox}

%% file: sections/dataset.tex
\vspace{-10pt}
\section{The Design of the Training Corpus}
\label{sec:dataset}

In RL for T2I generation, the prompt corpus defines the learning environment, governing the model's exploration space and optimization trajectory~\citep{casper2023openproblemsfundamentallimitations,kirk2024understandingeffectsrlhfllm}. Yet existing methods rely on heuristically assembled prompts~\citep{liu2025flowgrpotrainingflowmatching,xue2025dancegrpounleashinggrpovisual,li2026mixgrpounlockingflowbasedgrpo,li2025branchgrpostableefficientgrpo}, leaving corpus design largely unexplored. To address this gap, we construct and analyze controlled prompt environments: we first decompose prompts into verifiable scene-graph primitives to build corpora varying in design and length (Sec.~\ref{sec:dataset_construction}), then isolate how each axis affects fine-tuned models (Sec.~\ref{sec:dataset_analysis}), and finally study how to combine short and long corpora during training (Sec.~\ref{sec:curriculum}).

\begin{figure*}[t]
  \centering
  \includegraphics[width=0.98\linewidth]{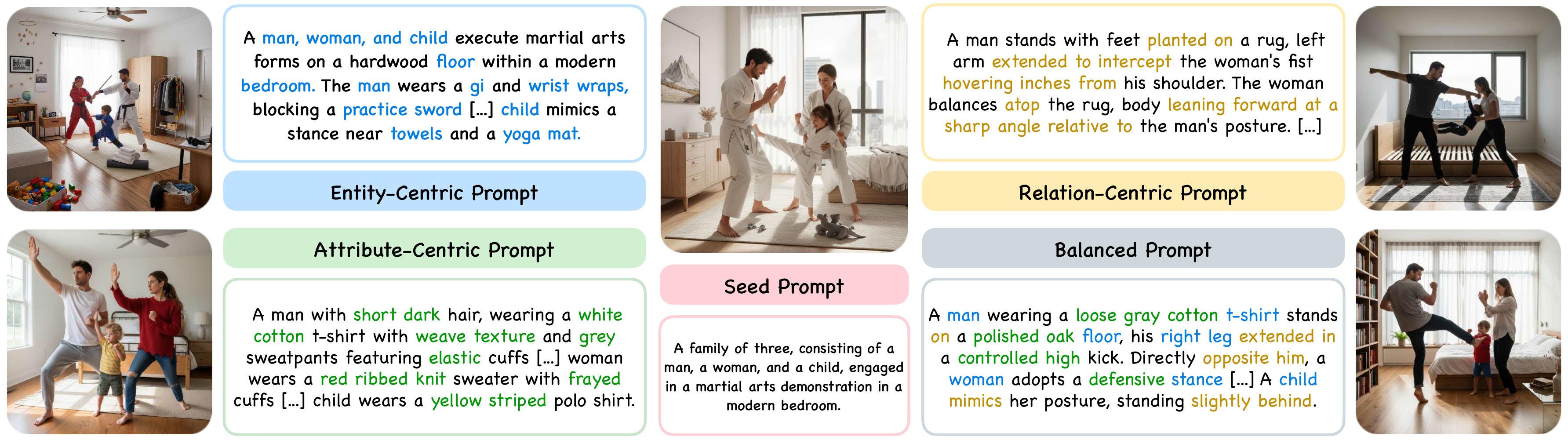}
  \caption{\textbf{Controlled expansion of a seed prompt into four descriptive designs.} Starting from a shared seed prompt (center), four long-prompt designs isolate distinct descriptive axes. Highlighted text denotes scene-graph primitives: \pghl{E3F2FD}{entities}, \pghl{E8F5E9}{attributes}, and \pghl{FFF3E0}{relations}. The \pghl{ECEFF1}{balanced} design distributes focus across all three primitives, while the remaining three concentrate on individual primitives. Accompanying images are synthesized by Nano-Banana for visualization.}
  \label{fig:prompt_type_example}
  \vspace{10pt}
  \captionof{table}{\textbf{Comparison of short- and long-prompt training corpora across benchmark lengths.} Benchmarks are ordered from left to right by increasing mean prompt length. The best score per base model is highlighted in \textbf{bold} with darker green shading toward longer benchmarks.}
  \label{tab:prompt_length}
  \vspace{-3pt}
  \small
  \resizebox{0.92\linewidth}{!}{%
    \begin{tabular}{l | *{7}{>{\centering\arraybackslash}p{1.65cm}}}
      \toprule
      Training Corpus
                         & \makecell{T2I\\CompBench}
                         & \makecell{TIIF\\Bench}
                         & \makecell{Spatial\\GenEval}
                         & \makecell{T2I\\CoReBench}
                         & \makecell{LPD\\Bench}
                         & \makecell{Arena-T2I\\Hard}
                         & \makecell{LongBench\\T2I}                                                                                                                                                                                                                      \\
      \specialrule{\lightrulewidth}{\aboverulesep}{0pt}
      \rowcolor{gray!10} \multicolumn{8}{l}{\rule[-0.8ex]{0pt}{3.2ex}\textit{FLUX.2-Klein-Base-4B}}    \\
      Base (w/o RL)      & 3.836                              & 77.07                              & 71.63                              & 77.21                              & 88.80                              & 67.67                              & 2.880 \\
      \emph{Imago}-Short & \cellcolor{green!10}\textbf{4.065} & \cellcolor{green!15}\textbf{83.76} & \cellcolor{green!20}\textbf{78.59} & \cellcolor{green!25}\textbf{85.43} & \cellcolor{green!30}\textbf{92.13} & \cellcolor{green!35}\textbf{76.02} & 3.277 \\
      \emph{Imago}-Long  & 3.980                              & 82.11                              & 77.68                              & 85.42                              & 91.62                              & 75.11                              & \cellcolor{green!40}\textbf{3.324} \\
      \specialrule{\lightrulewidth}{\aboverulesep}{0pt}
      \rowcolor{gray!10} \multicolumn{8}{l}{\rule[-0.8ex]{0pt}{3.2ex}\textit{Z-Image}}    \\
      Base (w/o RL)      & 3.978                              & 85.68                              & 77.91                              & 90.79                              & 91.10                              & 77.97                              & 3.256 \\
      \emph{Imago}-Short & \cellcolor{green!10}\textbf{4.138} & \cellcolor{green!15}\textbf{88.52} & \cellcolor{green!20}\textbf{82.43} & 94.47                              & \cellcolor{green!30}\textbf{92.54} & \cellcolor{green!35}\textbf{81.46} & \cellcolor{green!40}\textbf{3.572} \\
      \emph{Imago}-Long  & 4.127                              & 87.97                              & 81.93                              & \cellcolor{green!25}\textbf{94.62} & 92.36                              & 80.95                              & 3.557 \\
      \bottomrule
    \end{tabular}%
  }
\end{figure*}

\subsection{Building Controlled Prompt Environments}
\label{sec:dataset_construction}

\noindent \textbf{Decomposition via scene graphs.} Grounded in established scene-graph representations~\citep{johnson2015image,Krishna2016VisualGC,ashual2019specifyingobjectattributesrelations,johnson2018imagegenerationscenegraphs}, we decompose text prompts into four elements: \textit{entities} for present objects, \textit{attributes} for verifiable visual properties, \textit{relations} for spatial, physical, or structural interactions, and \textit{holistic modifiers} for style, mood, and global context. We restrict our corpus to the first three objective primitives and omit holistic modifiers because they lack grounded visual referents. This filtering helps isolate compositional failures from stylistic ambiguities~\citep{prabhudesai2025diffusionbeatsautoregressivedataconstrained}. We then construct our training corpora in two sequential phases that scale prompt length and structural complexity.

\noindent \textbf{Phase 1: Short-prompt curation.}
We first curate a concise base corpus from Fine-T2I~\citep{finet2i}, which contains roughly $3$M prompts averaging $30$ words. We embed each prompt with Qwen3-Embedding~\citep{zhang2025qwen3embeddingadvancingtext} and apply similarity-aware deduplication to retain $200$K unique candidates. Prompting Qwen3.5-27B to filter fragmented or ambiguous descriptions yields roughly $150$K clean prompts designated \textbf{\emph{Imago}-Short}.

\noindent \textbf{Phase 2: Long-prompt expansion.}
Because concise prompts lack the descriptive density needed to train models on complex multi-object scenes, we next expand each prompt in \emph{Imago}-Short into four parallel descriptions averaging roughly $200$ words via Qwen3.5-27B, each emphasizing a distinct prompt design:
\begin{itemize}[leftmargin=*,itemsep=2pt,topsep=2pt]
  \item \pghl{ECEFF1}{\textbf{Balanced}}: Distributes descriptions evenly across entities, attributes, and relations.
  \item \pghl{E3F2FD}{\textbf{Entity-centric}}: Focuses on introducing and specifying distinct objects.
  \item \pghl{E8F5E9}{\textbf{Attribute-centric}}: Focuses on visual properties such as colors, materials, and textures.
  \item \pghl{FFF3E0}{\textbf{Relation-centric}}: Focuses on spatial arrangements and interactions between objects.
\end{itemize}
Fig.~\ref{fig:prompt_type_example} illustrates the four designs expanded from a shared seed prompt in \emph{Imago}-Short. Complete details on corpus curation, filtering, and expansion templates are provided in Appendix~\ref{app:dataset_construction}.

\subsection{Effects of Prompt Design and Prompt Length}
\label{sec:dataset_analysis}

\noindent \textbf{Experiment settings.} Using the corpora from Sec.~\ref{sec:dataset_construction}, we fine-tune FLUX.2-Klein-Base-4B and Z-Image with Qwen3.5-9B ProbScore under the RL setup of Sec.~\ref{sec:reward_training} to evaluate prompt design and length; full training configurations are listed in Tabs.~\ref{tab:training_shared} and~\ref{tab:training_general} of Appendix~\ref{app:training_configs}.

\begin{figure*}[t]
  \centering
  \includegraphics[width=0.97\linewidth]{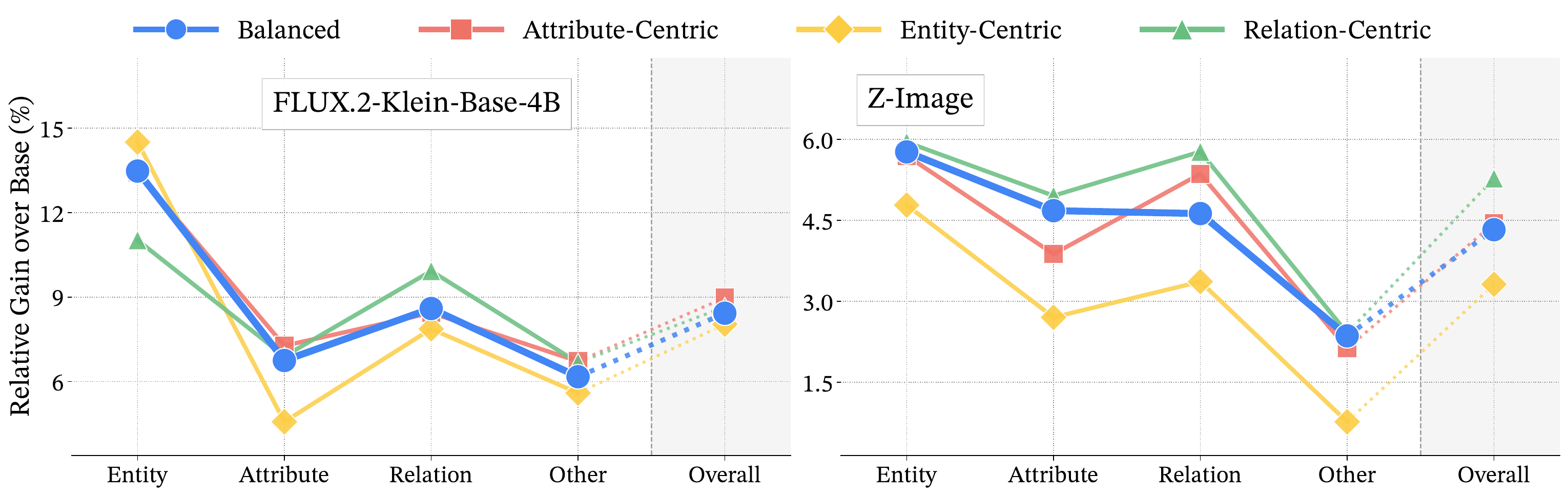}
  \caption{\textbf{Compositional gains across four prompt designs.} Relative gains over the base models under four long-prompt designs. Category points average per-subcategory relative gains equally using the subcategory mapping in Tab.~\ref{tab:benchmark_taxonomy}, while the overall point averages across the seven benchmark totals.}
  \label{fig:prompt_type}
  \vspace{10pt}
  \includegraphics[width=0.97\linewidth]{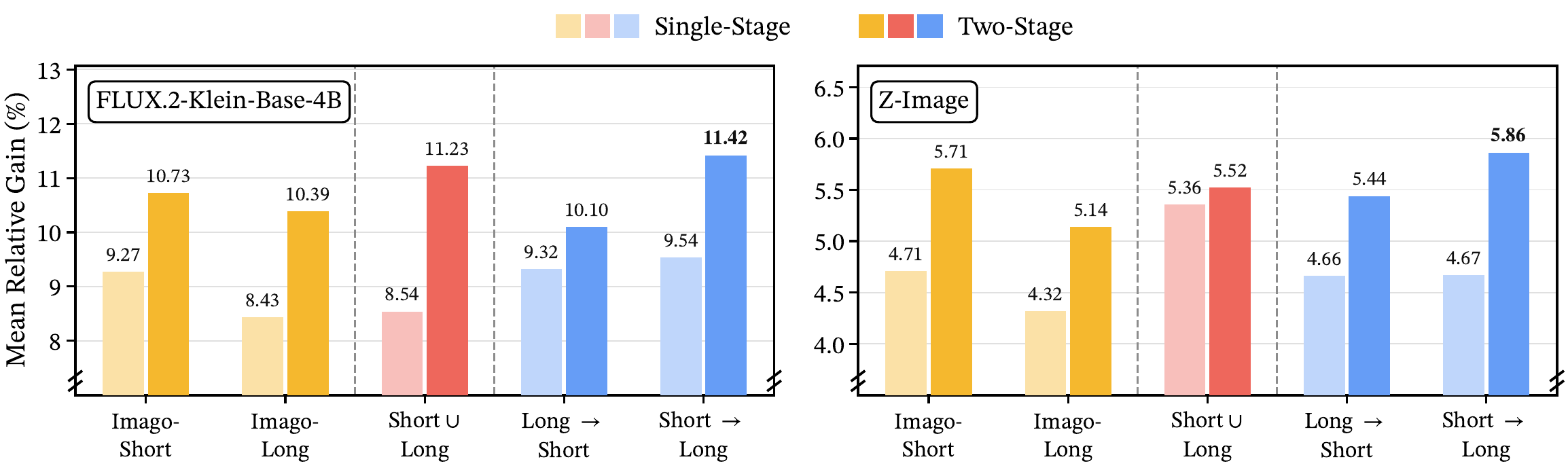}
  \caption{\textbf{Single-stage versus two-stage RL across corpus schedules.} Mean relative gains over the base models across the seven compositional benchmarks under single-stage and two-stage training across five corpus schedules with the same total step budget.}
  \label{fig:curriculum_reset}
\end{figure*}

\noindent \textbf{Prompt design matters.}
To analyze how each corpus transfers to its corresponding evaluation skills, we group the subcategories of all seven benchmarks into four categories: entity, attribute, relation, and other (complete mapping in Appendix~\ref{app:benchmark_taxonomy}). In Fig.~\ref{fig:prompt_type}, corpus design directly shapes downstream performance, and the strongest single-axis corpus varies with the base model. On FLUX.2-Klein-Base-4B, each single-axis corpus leads on its target category but incurs trade-offs elsewhere: entity-centric prompts drop sharply on attributes and relations, while relation-centric prompts lag on entities. On Z-Image, whose base entity accuracy is already high, the relation-centric corpus leads across all categories, albeit narrowly on other, whereas the entity-centric corpus trails across all four. Because no single-axis corpus transfers uniformly across base models without category trade-offs, we designate the balanced corpus as \textbf{\emph{Imago}-Long} for subsequent experiments.

\noindent \textbf{Short prompts outperform direct long-prompt training.}
Beyond prompt design, we examine how prompt length affects RL post-training. In Tab.~\ref{tab:prompt_length}, both corpora improve over the base models, yet \emph{Imago}-Short outperforms \emph{Imago}-Long on almost every benchmark across both models. This pattern highlights two findings. First, even though \emph{Imago}-Short averages roughly 30 words, its compositional gains transfer well to benchmarks spanning hundreds of words. Second, training directly on \emph{Imago}-Long from the start is suboptimal: we hypothesize that exposing a base model to dense multi-hundred-word descriptions before it reliably satisfies simpler constraints makes early RL exploration harder.

\begin{figure*}[t]
  \centering
  \includegraphics[width=0.99\linewidth]{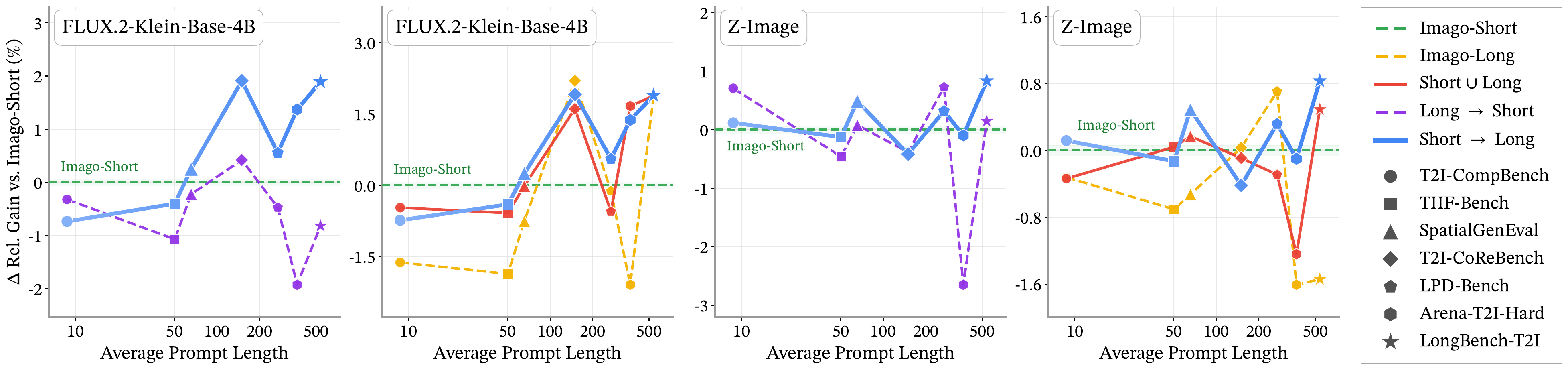}
  \caption{\textbf{Performance across two-stage training schedules.} Each panel plots the relative gain difference from the two-stage \emph{Imago}-Short baseline against mean benchmark prompt length on a log scale. For each model, the left panel compares switching order, and the right compares Short $\to$ Long against uniform mixing (Short $\cup$ Long) and \emph{Imago}-Long.}
  \label{fig:relative_gain}
\end{figure*}

\subsection{Prompt Curricula and Two-Stage Training}
\label{sec:curriculum}

To test whether combining \emph{Imago}-Short and \emph{Imago}-Long improves over single-corpus training, we evaluate five schedules on FLUX.2-Klein-Base-4B and Z-Image under the configurations in Tab.~\ref{tab:training_general}: single-corpus \emph{Imago}-Short and \emph{Imago}-Long, uniform mixing (Short $\cup$ Long), and half-budget switches (Long $\to$ Short and Short $\to$ Long). Across all five schedules, we compare \textbf{single-stage training}, which carries optimizer and exponential moving average (EMA) states continuously across the full budget, against \textbf{two-stage training}, which splits the budget equally and starts Stage~2 from Stage~1 weights with fresh optimizer and EMA states.

\noindent \textbf{Two-stage training outperforms single-stage RL.}
In Fig.~\ref{fig:curriculum_reset}, two-stage training improves mean relative gain across all five schedules on both models, even when both stages use the same corpus. We attribute this gain to optimization inertia: during prolonged single-stage RL, accumulated optimizer moments and a slow-moving EMA reflect earlier policies and restrict later updates, which can also hinder mid-training switches such as single-stage Short $\to$ Long on Z-Image. Reinitializing these states at Stage~2 clears stale statistics and lets the policy adapt more effectively in the second half of training.

\noindent \textbf{Short-to-long scheduling is most effective.}
Under two-stage training, Short $\to$ Long achieves the highest seven-benchmark mean gain on both models (Fig.~\ref{fig:curriculum_reset}). In Fig.~\ref{fig:relative_gain}, this advantage comes primarily from longer prompts, where Short $\to$ Long outperforms two-stage \emph{Imago}-Short while maintaining comparable accuracy on shorter benchmarks. Reversing the order to Long $\to$ Short consistently trails Short $\to$ Long on both models. Uniform mixing likewise underperforms Short $\to$ Long overall and falls below two-stage \emph{Imago}-Short on Z-Image. Consistent with Sec.~\ref{sec:dataset_analysis}, building compositional accuracy on concise prompts in Stage~1 likely provides a stronger initialization for learning from dense descriptions in Stage~2.

\vspace{10pt}
\begin{insightbox}
  \hspace{2pt}\textcolor{black}{\faBookmark}\hspace{3pt}
  \textbf{Both prompt design and length matter.} A balanced corpus avoids severe category trade-offs across models even when single-axis corpora peak on individual skills. Meanwhile, concise prompts transfer well to long-prompt benchmarks, whereas direct long-prompt training is harder to optimize.
  \vspace{5pt}

  \hspace{2pt}\textcolor{black}{\faBookmark}\hspace{3pt}
  \textbf{Two-stage training outperforms single-stage RL.} Splitting training into two stages clears stale optimizer and EMA states and consistently lifts performance. Pairing this reset with a short-to-long curriculum further unlocks long-prompt composition while preserving short-prompt accuracy.
\end{insightbox}

%% file: sections/alg.tex
\section{The Role of Rollout Sampling}
\label{sec:alg}

\begin{figure*}[t]
  \centering
  \includegraphics[width=0.98\linewidth]{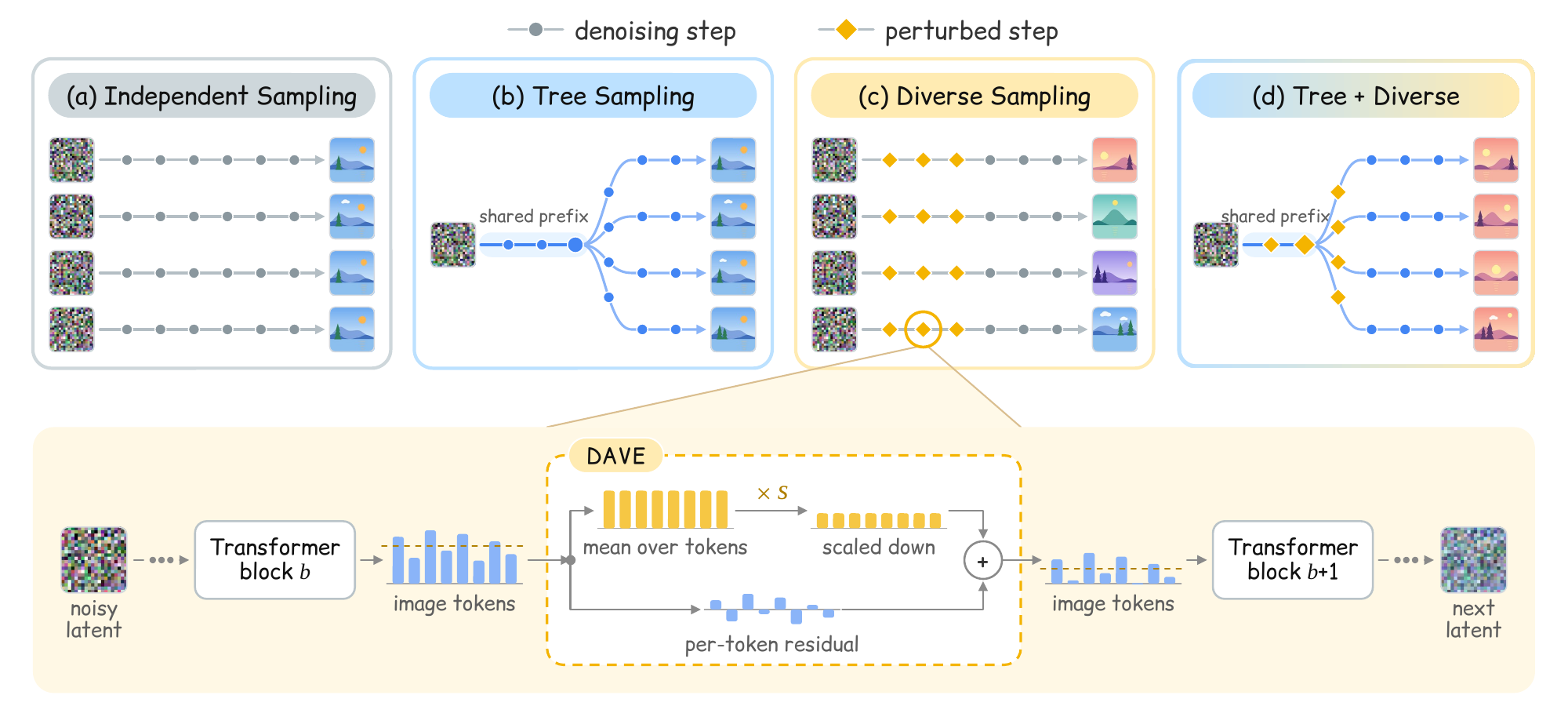}
  \caption{\textbf{Overview of rollout sampling strategies.} \textbf{Top:} four rollout schemes: (a)~independent trajectories from noise; (b)~tree sampling (Sec.~\ref{sec:alg_efficient}) shares a prefix before branching into $G$ suffixes; (c)~diverse sampling (Sec.~\ref{sec:alg_diverse}) perturbs early steps for layout diversity; and (d)~tree + diverse (Sec.~\ref{sec:alg_combined}) combines both. \textbf{Bottom:} DAVE (Eq.~\eqref{eq:alg_dave}) attenuates the spatial mean of image tokens after a transformer block while preserving per-token residuals.}
  \label{fig:sec6_sampling}
\end{figure*}

With the reward signal (Sec.~\ref{sec:reward}) and training corpus (Sec.~\ref{sec:dataset}) established, the remaining driver of online RL is rollout sampling, which governs how candidate trajectories are generated at each update. After reviewing flow-matching sampling and DiffusionNFT (Sec.~\ref{sec:alg_prelim}), we first study how to accelerate multi-step rollouts without degrading policy updates (Sec.~\ref{sec:alg_efficient}). Beyond compute efficiency, online RL exhibits a trade-off between reward and sample diversity; we therefore test whether broadening rollout diversity improves compositional performance (Sec.~\ref{sec:alg_diverse}). Finally, we combine both methods into a unified rollout procedure and evaluate its generality across three T2I models (Sec.~\ref{sec:alg_combined}).

\subsection{Preliminaries}
\label{sec:alg_prelim}

\noindent \textbf{ODE and SDE sampling for flow matching.}
Rectified-flow models~\citep{lipman2022flow,liu2022flow} predict a conditional velocity field $v_\theta(x_t, c, t)$ along the linear interpolation $x_t = (1 - t)x_0 + t\epsilon$ with target $v = \epsilon - x_0$, where $x_0$ is a clean latent, $\epsilon \sim \mathcal{N}(0, I)$, and $t \in [0, 1]$. Standard inference integrates the deterministic probability-flow ordinary differential equation (ODE) from $t = 1$ to $t = 0$. Equivalently, we convert this ODE into a marginal-preserving reverse-time SDE~\citep{anderson1982reverse,song2021scorebased,liu2025flowgrpotrainingflowmatching} with noise scale $\kappa \ge 0$ to allow stochastic transitions from intermediate states:
\begin{equation}
    \text{ODE:}\;\; \mathrm{d}x_t = v_\theta(x_t, c, t)\,\mathrm{d}t,
    \qquad
    \text{SDE:}\;\; \mathrm{d}x_t = \left[v_\theta(x_t, c, t) - \frac{\kappa^2}{2}\,g^2(t)\,\nabla_x \log p_t(x_t \mid c)\right]\mathrm{d}t + \kappa\,g(t)\,\mathrm{d}\bar{w}_t,
    \label{eq:alg_ode_sde}
\end{equation}
where $g^2(t) = 2t/(1 - t)$, $\nabla_x \log p_t(x_t \mid c) = -(x_t + (1 - t)v_\theta(x_t, c, t))/t$, and $\bar{w}_t$ is a reverse-time Wiener process. During RL rollouts, we discretize this SDE with second-order SDE-DPM-Solver++(2M)~\citep{lu2022dpm} at $\kappa = 1.0$. We summarize the SDE relations in Appendix~\ref{app:alg_prelim} and detail the discrete update in Appendix~\ref{app:training_objective}.

\noindent \textbf{Decoupled sampling and optimization in DiffusionNFT.}
DiffusionNFT~\citep{zheng2026diffusionnftonlinediffusionreinforcement} decouples rollout sampling from policy optimization. For each prompt $c$, an EMA rollout policy $\theta^{\text{old}}$ predicting $v^{\text{old}}$ generates $G$ candidates $\{x_0^k\}_{k=1}^G$ via reverse-time SDE sampling. Their rewards are standardized within the group into zero-mean advantages $A_k$ bounded by $|A_k| \le Z$ (for scale $Z > 0$) and optimality weights $r_k = 1/2 + A_k/(2Z) \in [0, 1]$. Rather than evaluating transition log-probabilities along the rollout chain, optimization acts directly in forward flow-matching space on training states $(x_t, t)$ and velocity targets $v$. Using extrapolated predictions $v_\theta^\pm(x_t, c, t) = v^{\text{old}}(x_t, c, t) \pm \beta\bigl(v_\theta(x_t, c, t) - v^{\text{old}}(x_t, c, t)\bigr)$ with weight $\beta > 0$, DiffusionNFT minimizes
\begin{equation}
    \mathcal{L}_{\text{NFT}}(\theta) = \mathbb{E}\!\left[r_k\,\|v_\theta^+(x_t, c, t) - v\|_2^2 + (1 - r_k)\,\|v_\theta^-(x_t, c, t) - v\|_2^2\right].
    \label{eq:alg_dnft_loss}
\end{equation}
Because rollout and optimization interact only through $\{x_0^k\}_{k=1}^G$ and $(x_t, t)$, we can modify both the rollout sampler and training-state construction without changing Eq.~\eqref{eq:alg_dnft_loss} (implementation details in Appendix~\ref{app:training_objective}).

\subsection{Improving Rollout Efficiency}
\label{sec:alg_efficient}

\noindent \textbf{Limitations of independent sampling.}
Under independent sampling, the rollout policy $v^{\text{old}}$ runs $G$ separate denoising trajectories from $t = 1$ to $t = 0$ per prompt, requiring $G \times T_{\text{sample}}$ neural function evaluations (NFEs) (Fig.~\ref{fig:sec6_sampling}(a)). Because preserving each candidate's marginal distribution $p_{\theta^{\text{old}}}(x_0 \mid c)$ does not require $G$ separate prefixes from $t = 1$, this incurs redundant computation. During optimization, each candidate $x_0^k$ is perturbed at an independent timestep $t_k$ with fresh noise $\epsilon_k \sim \mathcal{N}(0, I)$, so both $v_\theta$ and $v^{\text{old}}$ are evaluated at $G$ distinct states $(x_{t_k}^k, t_k)$ across the group. This state variation adds extra variance to the group gradient and can hinder policy updates. To address both issues, we propose \textbf{tree sampling}, which shares a denoising prefix to cut rollout cost and reuses the shared branch state during optimization to reduce gradient variance.

\noindent \textbf{Tree sampling.}
\begin{figure*}[t]
  \centering
  \includegraphics[width=0.96\linewidth]{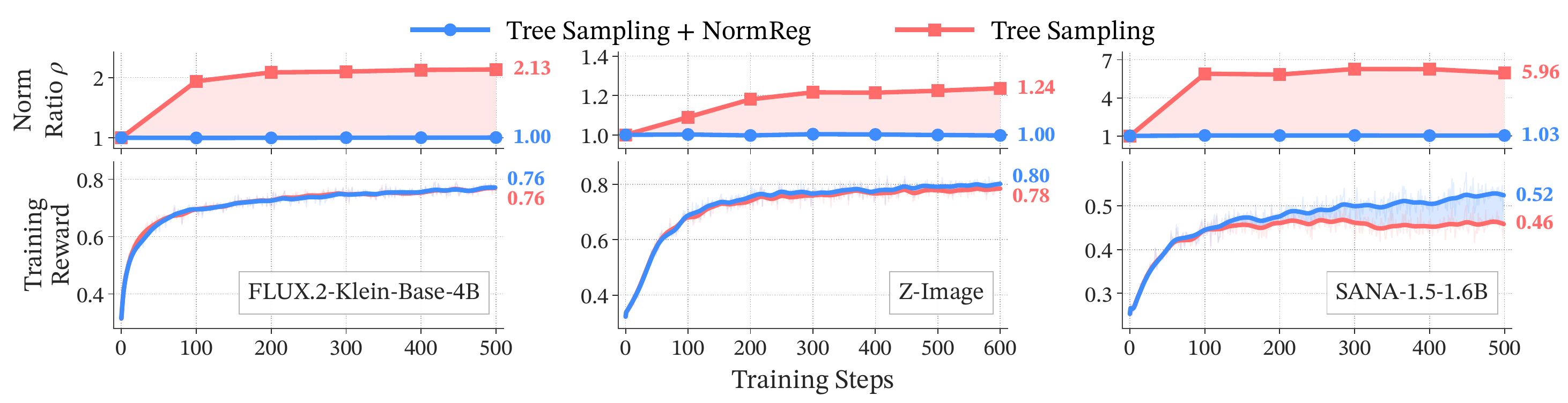}
  \vspace{-6pt}
  \caption{\textbf{Velocity norm under tree sampling across three models.} \textbf{Top:} squared velocity norm ratio $\rho$ (Eq.~\eqref{eq:alg_norm_reg}) over training steps, using $\beta_{\text{norm}} = 0.10$ for the regularized curves. \textbf{Bottom:} corresponding ProbScore training reward.}
  \label{fig:tree_norm_instability}
\end{figure*}
During rollout, tree sampling runs a single shared trajectory from $t = 1$ down to a randomly sampled branch timestep $t_b \in [t_{\text{lo}}, t_{\text{hi}}]$ (Fig.~\ref{fig:sec6_sampling}(b)). At $t_b$, it caches the shared latent $x_{t_b}$ and rollout velocity $v^{\text{old}}(x_{t_b}, c, t_b)$, replicates the solver state across $G$ branches, and fans out the stochastic SDE transition into $G$ independent suffixes to produce $\{x_0^k\}_{k=1}^G$. During optimization, all $G$ candidates are evaluated at this single cached branch state $(x_{t_b}, t_b)$ instead of $G$ separate perturbed states. The update directly reuses the cached $v^{\text{old}}(x_{t_b}, c, t_b)$ and reconstructs each candidate's flow velocity target from the shared latent:
\begin{equation}
    v_k = \frac{x_{t_b} - x_0^k}{t_b}.
    \label{eq:alg_tree_target}
\end{equation}

\noindent \textbf{Rollout and optimization efficiency.}
Let $m \in \{1, \ldots, T_{\text{sample}}\}$ denote the number of shared velocity evaluations executed along the prefix up to and including $t_b = t_{m-1}$. Independent sampling requires $G\,T_{\text{sample}}$ rollout NFEs per prompt group, whereas tree sampling performs $m$ shared evaluations followed by $G(T_{\text{sample}} - m)$ suffix evaluations. Taking expectation over the sampled branch step $m$ gives
\begin{equation}
    \mathbb{E}\bigl[\mathrm{NFE}_{\text{rollout}}\bigr] = G\,T_{\text{sample}} - (G - 1)\,\mathbb{E}[m],
    \label{eq:alg_tree_nfe}
\end{equation}
reducing expected rollout NFEs by a fraction $(G - 1)\,\mathbb{E}[m] / (G\,T_{\text{sample}})$. Caching $v^{\text{old}}(x_{t_b}, c, t_b)$ during rollout also eliminates all $G$ separate $v^{\text{old}}$ forward passes during optimization, cutting both rollout and update time. Crucially, this NFE reduction preserves the marginal distribution of every generated candidate:

\begin{proposition}[Marginal distribution invariance]
\label{prop:tree_marginal}
If the branch step $m$ is chosen independently of the rollout noise and all $G$ branches inherit the solver state at $t_b$, then every candidate $x_0^k$ generated by tree sampling has the same marginal distribution as under independent sampling:
\begin{equation}
    p_{\text{tree}}(x_0^k \mid c) = p_{\theta^{\text{old}}}(x_0^k \mid c), \qquad \forall k \in \{1, \ldots, G\}.
    \label{eq:alg_tree_marginal}
\end{equation}
\end{proposition}

Proposition~\ref{prop:tree_marginal} holds for any noise scale $\kappa \ge 0$; the proof is provided in Appendix~\ref{app:alg_proof_marginal}.

\noindent \textbf{Gradient variance reduction.}
Evaluating all $G$ candidates at the shared branch state $s = (x_{t_b}, t_b)$ also simplifies the group gradient and lowers its variance. Differentiating the unweighted DiffusionNFT loss (Eq.~\eqref{eq:alg_dnft_loss}) with respect to $\theta$ splits the group update into a trust-region pull toward $v^{\text{old}}$ and the \emph{reward gradient} (derivation in Appendix~\ref{app:alg_grad}):
\begin{equation}
    g_{\text{reward}}(\theta)
    = -\frac{2\beta}{GZ}\sum\nolimits_{k=1}^G A_k\,\nabla_\theta v_{\theta,k}^\top\bigl(v_k - v_k^{\text{old}}\bigr)
    = -\frac{2\beta}{GZ}\sum\nolimits_{k=1}^G A_k\,\nabla_\theta v_{\theta,k}^\top v_k
      \;+\; \underbrace{\frac{2\beta}{GZ}\sum\nolimits_{k=1}^G A_k\,\nabla_\theta v_{\theta,k}^\top v_k^{\text{old}}}_{g_{\text{old}}(\theta)},
    \label{eq:alg_tree_grad}
\end{equation}
where $v_{\theta,k}$ and $v_k^{\text{old}}$ denote $v_\theta$ and $v^{\text{old}}$ at candidate $k$'s training state. Under tree sampling, all $G$ candidates share $s = (x_{t_b}, t_b)$, so $\nabla_\theta v_{\theta,k}$ and $v_k^{\text{old}}$ no longer vary with $k$. Because $\sum_{k=1}^G A_k = 0$, the rollout-policy term $g_{\text{old}}(\theta)$ vanishes identically along with the shared offset $x_{t_b}/t_b$ in Eq.~\eqref{eq:alg_tree_target}, leaving $g_{\text{reward}}(\theta) = (2\beta / (GZ\,t_b))\allowbreak\,\nabla_\theta v_\theta(x_{t_b}, c, t_b)^\top\allowbreak \sum_{k=1}^G A_k\,x_0^k$. Moreover, branching all $G$ candidates from $s$ centers each candidate's reward $R$ around the state mean $\mu(s) = \mathbb{E}[R \mid s]$ rather than the prompt-level mean $\mu = \mathbb{E}[R]$. Letting $g_{\text{tree}}$ and $g_{\text{ind}}$ denote $g_{\text{reward}}$ under tree sampling and independent sampling, respectively:

\begin{proposition}[Reward-gradient variance reduction under tree sampling]
\label{prop:tree_cancel}
In the continuous-time limit at $\kappa = 1.0$ with an exact velocity field and matched timestep distribution, centering rewards around $\mu$ under independent sampling and around $\mu(s)$ under tree sampling on a common scale yields the same expected reward gradient, $\mathbb{E}[g_{\text{tree}}] = \mathbb{E}[g_{\text{ind}}]$. Under the regularity conditions in Appendix~\ref{app:alg_proof} with effective gradient dimension $d_{\text{eff}}$, tree sampling reduces total trace reward-gradient variance:
\begin{equation}
    \operatorname{Var}(g_{\text{tree}}) \le \operatorname{Var}(g_{\text{ind}})
    \quad \text{whenever} \quad
    \gamma \ge \frac{G - 1}{d_{\text{eff}} + G - 1},
    \label{eq:alg_tree_var}
\end{equation}
where $\gamma = \operatorname{Var}(\mu(s)) / \operatorname{Var}(R)$ is the fraction of reward variance explained by the branch state $s$.
\end{proposition}

The full assumptions, exact variance gap, and proofs are provided in Appendix~\ref{app:alg_proof}.

\noindent \textbf{Experiment settings.}
We compare independent sampling and tree sampling on FLUX.2-Klein-Base-4B, Z-Image, and SANA-1.5-1.6B using DiffusionNFT and Qwen3.5-9B ProbScore under the RL protocol of Sec.~\ref{sec:reward_training}. For each model, we hold rollout schedules, timestep windows, step budgets, and optimizer settings identical across both samplers; full configurations are listed in Tabs.~\ref{tab:training_shared} and~\ref{tab:tree_configs}.

\begin{figure*}[t]
  \centering
  \includegraphics[width=0.95\linewidth]{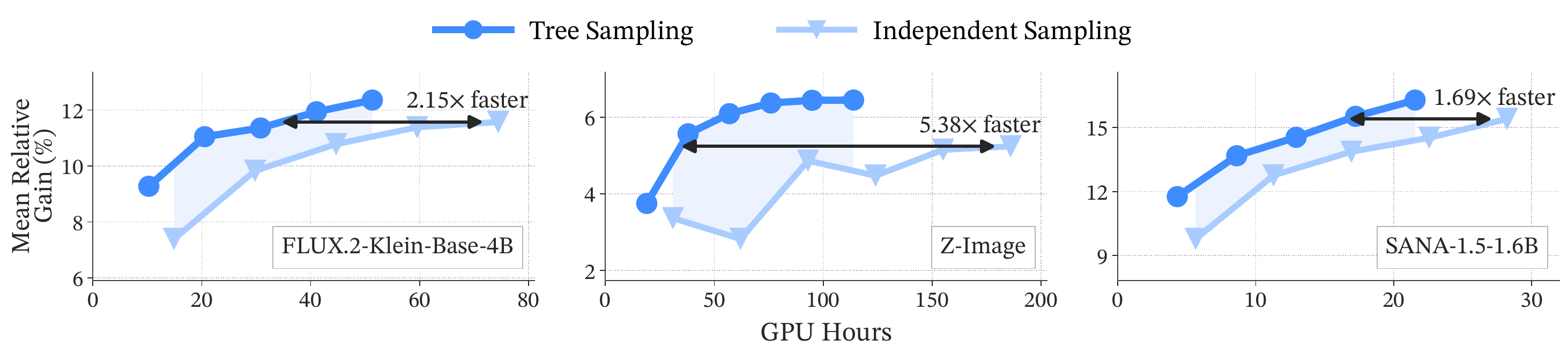}
  \vspace{-6pt}
  \caption{\textbf{Compositional gain versus GPU hours for independent sampling and tree sampling.} Mean relative gain over the base model across the seven compositional benchmarks is plotted against rollout and update GPU hours. Horizontal arrows mark the speedup at which tree sampling first reaches the final score of independent sampling.}
  \label{fig:tree_speedup}
  \vspace{10pt}
  \includegraphics[width=0.98\linewidth]{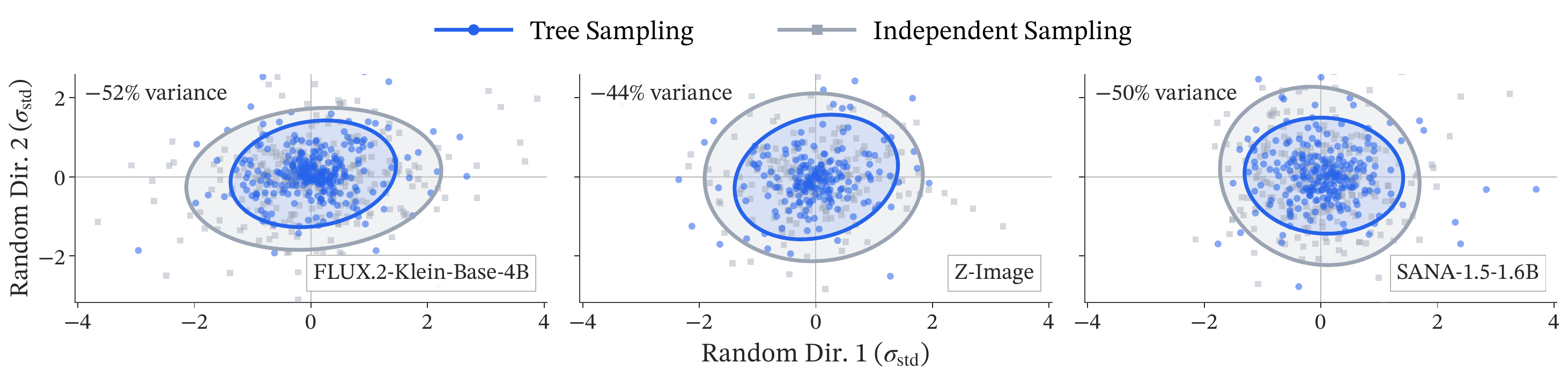}
  \vspace{-6pt}
  \caption{\textbf{Per-group gradient variance under independent sampling and tree sampling.} Fixing the model weights at step~300, we compute the reward gradient $g_{\text{reward}}$ for each prompt group under both samplers and project it onto two fixed random unit directions in parameter space, scaled by the independent-sampling standard deviation $\sigma_{\text{std}}$ (projection protocol in Appendix~\ref{app:tree_grad_var}). Each point represents one prompt group, and the $2\sigma$ ellipses show their spread.}
  \label{fig:tree_grad_var}
\end{figure*}

\begin{figure*}[!t]
  \centering
  \includegraphics[width=0.96\linewidth]{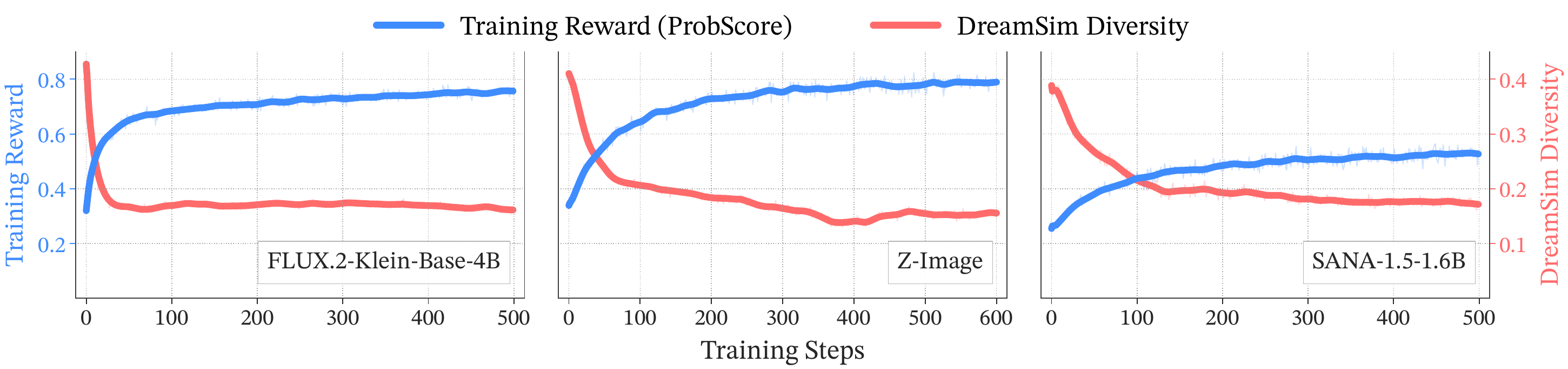}
  \vspace{-6pt}
  \caption{\textbf{Reward--diversity trade-off during training.} Training ProbScore and within-group mean pairwise DreamSim diversity over training steps under independent sampling.}
  \label{fig:rl_diversity_collapse}
  \vspace{10pt}
  \captionof{table}{\textbf{Independent sampling versus tree sampling.} Scores are reported on each benchmark's native scale alongside the mean relative gain over the base model. Tree sampling includes NormReg where needed for stability. \textbf{Bold} marks the best score per benchmark within each model block.}
  \label{tab:tree_sampling}
  \vspace{-3pt}
  \small
  \resizebox{0.96\linewidth}{!}{%
    \begin{tabular}{l | *{7}{>{\centering\arraybackslash}p{1.65cm}} | c}
      \toprule
      Sampling Method
                                    & \makecell{T2I\\CompBench}
                                    & \makecell{TIIF\\Bench}
                                    & \makecell{Spatial\\GenEval}
                                    & \makecell{T2I\\CoReBench}
                                    & \makecell{LPD\\Bench}
                                    & \makecell{Arena-T2I\\Hard}
                                    & \makecell{LongBench\\T2I}
                                    & \makecell{Mean\\Gain (\%)} \\
      \specialrule{\lightrulewidth}{\aboverulesep}{0pt}
      \rowcolor{gray!10} \multicolumn{9}{l}{\rule[-0.8ex]{0pt}{3.2ex}\textit{FLUX.2-Klein-Base-4B}} \\
      Base (w/o RL)                 & 3.836          & 77.07          & 71.63          & 77.21          & 88.80          & 67.67          & 2.880          & --     \\
      Independent Sampling          & 3.990          & 83.23          & 80.70          & 88.61          & 92.87          & 77.95          & 3.508          & +11.57 \\
      \rowcolor{cyan!10} Tree Sampling & \textbf{4.036} & \textbf{83.86} & \textbf{80.98} & \textbf{89.03} & \textbf{92.97} & \textbf{79.09} & \textbf{3.529} & \textbf{+12.36} \\
      \specialrule{\lightrulewidth}{\aboverulesep}{0pt}
      \rowcolor{gray!10} \multicolumn{9}{l}{\rule[-0.8ex]{0pt}{3.2ex}\textit{Z-Image}} \\
      Base (w/o RL)                 & 3.978          & 85.68          & 77.91          & 90.79          & 91.10          & 77.97          & 3.256          & --     \\
      Independent Sampling          & 4.107          & 88.32          & 83.02          & \textbf{94.03} & 93.24          & 82.72          & 3.640          & +5.24  \\
      \rowcolor{cyan!10} Tree Sampling & \textbf{4.157} & \textbf{88.96} & \textbf{84.14} & 93.99 & \textbf{94.45} & \textbf{83.18} & \textbf{3.743} & \textbf{+6.45} \\
      \specialrule{\lightrulewidth}{\aboverulesep}{0pt}
      \rowcolor{gray!10} \multicolumn{9}{l}{\rule[-0.8ex]{0pt}{3.2ex}\textit{SANA-1.5-1.6B}} \\
      Base (w/o RL)                 & 3.712          & 69.17          & 63.22          & 53.35          & 83.13          & 51.51          & 2.494          & --     \\
      Independent Sampling          & 3.833          & 74.06          & 73.91          & 64.18          & \textbf{91.60} & 63.17          & 3.178          & +15.40 \\
      \rowcolor{cyan!10} Tree Sampling & \textbf{3.840} & \textbf{74.35} & \textbf{74.29} & \textbf{64.84} & 91.59 & \textbf{63.45} & \textbf{3.257} & \textbf{+16.28} \\
      \bottomrule
    \end{tabular}%
  }
\end{figure*}

\noindent \textbf{Stabilizing tree sampling with NormReg.}
When applying tree sampling across T2I models, we observe varying degrees of upward velocity magnitude drift relative to the base model $v_{\text{ref}}$; this drift is most severe on SANA-1.5-1.6B, where it destabilizes training and causes the reward to plateau (Fig.~\ref{fig:tree_norm_instability}). To control magnitude drift without constraining velocity direction, we add a scalar \textbf{norm regularization} (NormReg) term to the DiffusionNFT objective:
\begin{equation}
    \rho(x_t, c, t) = \frac{\|v_\theta(x_t, c, t)\|_2^2}{\|v_{\text{ref}}(x_t, c, t)\|_2^2},
    \qquad\quad
    \mathcal{L}_{\text{total}}(\theta) = \mathcal{L}_{\text{NFT}}(\theta) + \beta_{\text{norm}}\, \mathbb{E}_{c, x_t, t}\!\left[\bigl(\sqrt{\rho(x_t, c, t)} - 1\bigr)^2\right].
    \label{eq:alg_norm_reg}
\end{equation}
Unlike full KL regularization $\|v_\theta - v_{\text{ref}}\|_2^2$, Eq.~\eqref{eq:alg_norm_reg} anchors only the scalar norm ratio near $1.0$ while leaving velocity direction free to follow the reward. Compared with the one-sided hinge penalty of NormGuard~\citep{pan2026normguard}, which we empirically found allows the norm ratio to fluctuate rather than stay anchored near $1.0$, this two-sided penalty keeps $\rho$ close to $1.0$ across all three models and restores stable training on SANA-1.5-1.6B (Fig.~\ref{fig:tree_norm_instability}).

\noindent \textbf{Tree sampling accelerates overall training.}
By reducing NFEs, tree sampling achieves a $1.45\times$ to $1.64\times$ unregularized per-step speedup across the three models (timing breakdown in Appendix~\ref{app:alg_timing}). In Fig.~\ref{fig:tree_speedup}, we further evaluate end-to-end training efficiency against GPU hours: tree sampling reaches the final performance of independent sampling $1.69\times$ to $5.38\times$ faster across the three models and continues to improve over the remaining budget. Per-benchmark curves of performance versus GPU hours are provided in Fig.~\ref{fig:app_tree_speedup_per_bench} of Appendix~\ref{app:tree_curves}.

\noindent \textbf{Tree sampling lowers gradient variance and improves accuracy.}
Consistent with Proposition~\ref{prop:tree_cancel}, Fig.~\ref{fig:tree_grad_var} shows that tree sampling reduces projected per-group reward-gradient variance by roughly half across all three models. Alongside this variance reduction, tree sampling outperforms independent sampling under the same step budget (Fig.~\ref{fig:tree_speedup}). In Tab.~\ref{tab:tree_sampling}, we report final per-benchmark scores, where tree sampling improves over independent sampling on all seven benchmarks for FLUX.2-Klein-Base-4B and on six of seven benchmarks for both Z-Image and SANA-1.5-1.6B. To verify whether NormReg affects these conclusions, Appendix~\ref{app:tree_norm_reg} provides additional ablations separating the effects of tree sampling and NormReg.

\subsection{Improving Rollout Diversity}
\label{sec:alg_diverse}

\noindent \textbf{Diversity collapse during online RL.}
Group-based online RL updates the policy by contrasting $G$ candidate images per prompt, which relies on visual variation within each group. To measure rollout diversity, we compute the mean pairwise DreamSim distance~\citep{fu2023dreamsim} across all $\binom{G}{2}$ candidate pairs generated for the same prompt. Under independent sampling, training exhibits a reward--diversity trade-off across all three T2I models (Fig.~\ref{fig:rl_diversity_collapse}): as training ProbScore rises, within-group diversity drops early in training and stays low thereafter, narrowing candidate contrast during policy updates. We therefore test whether broadening rollout diversity improves compositional performance.

\begin{figure*}[!t]
  \centering
  \includegraphics[width=0.96\linewidth]{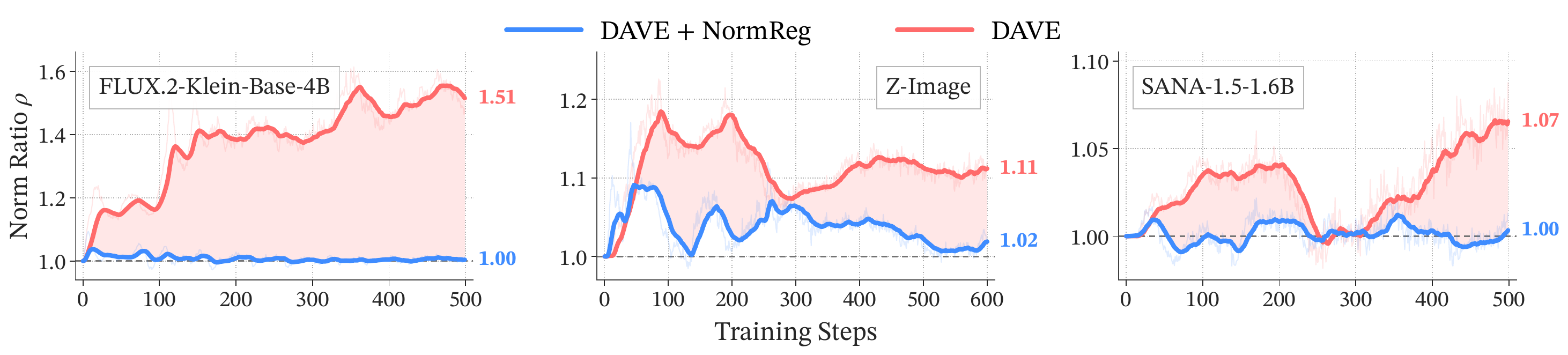}
  \vspace{-6pt}
  \caption{\textbf{Velocity norm drift and stabilization under DAVE.} Smoothed squared velocity norm ratios $\rho$ (Eq.~\eqref{eq:alg_norm_reg}) over raw per-step values, with shading marking the drift removed by NormReg.}
  \label{fig:norm_ratio}
  \vspace{10pt}
  \captionof{table}{\textbf{Effect of DAVE at initialization.} Matched initial rollout batches prior to RL using the fixed schedules in Tab.~\ref{tab:dave_schedules}; subscripts report relative changes over independent sampling, and \textbf{bold} marks higher diversity.}
  \label{tab:dave_init}
  \vspace{-3pt}
  \small
  \begin{tabular}{l | c c | c c}
    \toprule
    & \multicolumn{2}{c|}{DreamSim Diversity ($\uparrow$)} & \multicolumn{2}{c}{ProbScore} \\
    Model & Independent & + DAVE & Independent & + DAVE \\
    \midrule
    FLUX.2-Klein-Base-4B & 0.426 & \textbf{0.467}\textsubscript{\textcolor{teal!80!black}{+9.5\%}}  & 0.318 & 0.304\textsubscript{\textcolor{red!65!black}{$-$4.3\%}} \\
    Z-Image              & 0.409 & \textbf{0.429}\textsubscript{\textcolor{teal!80!black}{+4.9\%}}  & 0.337 & 0.321\textsubscript{\textcolor{red!65!black}{$-$4.8\%}} \\
    SANA-1.5-1.6B        & 0.387 & \textbf{0.440}\textsubscript{\textcolor{teal!80!black}{+13.5\%}} & 0.253 & 0.245\textsubscript{\textcolor{red!65!black}{$-$3.5\%}} \\
    \bottomrule
  \end{tabular}
\end{figure*}

\noindent \textbf{Diversity-augmented rollout.}
Existing inference-time diversification methods either rely on iterative initial-noise optimization~\citep{harrington2026noise,li2026divin}, couple trajectories via cross-sample repulsive guidance~\citep{corso2024particle,morshed2025diverseflow}, or perturb text embeddings~\citep{sadat2024cads}, adding heavy rollout overhead, breaking candidate independence, or risking prompt drift (detailed comparisons in Appendix~\ref{app:alg_diversity}). We therefore adopt \textbf{DAVE}~\citep{kwon2026dave}, a training-free feature intervention that adds zero extra NFEs and leaves text conditioning untouched. At a selected transformer block during early rollout steps (Fig.~\ref{fig:sec6_sampling}(c)), DAVE decomposes image-token features $h \in \mathbb{R}^{N \times d}$ into their spatial mean $\bar{h} = (1/N)\sum_{j=1}^N h_j$ and residual $h - \bar{h}$, scaling $\bar{h}$ by $s \in [0, 1]$:
\begin{equation}
    h' = (h - \bar{h}) + s\,\bar{h}.
    \label{eq:alg_dave}
\end{equation}
Attenuating $\bar{h}$ weakens the shared coarse layout bias that forms across random seeds early in denoising, broadening layout variation across the $G$ candidates while preserving fine token residuals. We apply DAVE only during rollout sampling and disable it during policy updates and evaluation (architecture-specific details in Appendix~\ref{app:dave_pipeline}).

\noindent \textbf{Experiment settings.}
We compare independent sampling and DAVE on FLUX.2-Klein-Base-4B, Z-Image, and SANA-1.5-1.6B under the RL protocol of Sec.~\ref{sec:alg_efficient}. For each model, we select a fixed DAVE schedule on the pretrained base model prior to RL (sweep protocol in Appendix~\ref{app:alg_dave_calib}) and hold rollout step counts, timestep windows, step budgets, and optimizer settings identical across both samplers; full configurations are detailed in Tabs.~\ref{tab:training_shared}, \ref{tab:dave_schedules}, and~\ref{tab:dave_configs}.

\noindent \textbf{DAVE increases rollout diversity.}
Evaluated on matched initial rollout batches prior to RL, DAVE raises within-group DreamSim diversity across all three models at zero extra NFEs with only a slight drop in ProbScore (Tab.~\ref{tab:dave_init}).

\noindent \textbf{Stabilizing DAVE with NormReg.}
As with tree sampling, applying DAVE without regularization induces upward velocity norm drift (Fig.~\ref{fig:norm_ratio}). This drift likely arises because the policy updates on unperturbed states drawn from DAVE-perturbed rollouts, which can limit downstream gains when left unchecked. Pairing DAVE with NormReg constrains velocity magnitude and keeps $\rho$ close to $1.0$ throughout training across all three models.

\noindent \textbf{DAVE with NormReg improves compositional performance.}
In Tab.~\ref{tab:dave_norm_reg_ablation}, DAVE + NormReg outperforms independent sampling on all seven benchmarks for both FLUX.2-Klein-Base-4B and SANA-1.5-1.6B. On Z-Image, which starts from a stronger base model, DAVE + NormReg matches the overall mean gain while leading on four of seven benchmarks. As in Sec.~\ref{sec:alg_efficient}, we further isolate DAVE and NormReg individually and jointly in Appendix~\ref{app:dave_norm_reg}, showing that combining both consistently outperforms either component alone across all three models.

\begin{table*}[t]
  \centering
  \small
  \caption{\textbf{Independent sampling versus DAVE.} Scores are reported on each benchmark's native scale alongside mean relative gain over the base model, using paired settings from Tab.~\ref{tab:dave_configs} with NormReg for DAVE. \textbf{Bold} marks the best score per benchmark within each model block.}
  \label{tab:dave_norm_reg_ablation}
  \resizebox{0.96\linewidth}{!}{%
    \begin{tabular}{l | *{7}{>{\centering\arraybackslash}p{1.65cm}} | c}
      \toprule
      Sampling Method
                                    & \makecell{T2I\\CompBench}
                                    & \makecell{TIIF\\Bench}
                                    & \makecell{Spatial\\GenEval}
                                    & \makecell{T2I\\CoReBench}
                                    & \makecell{LPD\\Bench}
                                    & \makecell{Arena-T2I\\Hard}
                                    & \makecell{LongBench\\T2I}
                                    & \makecell{Mean\\Gain (\%)} \\
      \specialrule{\lightrulewidth}{\aboverulesep}{0pt}
      \rowcolor{gray!10} \multicolumn{9}{l}{\rule[-0.8ex]{0pt}{3.2ex}\textit{FLUX.2-Klein-Base-4B}} \\
      Base (w/o RL)                 & 3.836          & 77.07          & 71.63          & 77.21          & 88.80          & 67.67          & 2.880          & --     \\
      Independent Sampling          & 3.990          & 83.23          & 80.70          & 88.61          & 92.87          & 77.95          & 3.508          & +11.57 \\
      \rowcolor{cyan!10} + DAVE     & \textbf{4.067} & \textbf{84.75} & \textbf{81.80} & \textbf{90.07} & \textbf{93.28} & \textbf{80.34} & \textbf{3.596} & \textbf{+13.64} \\
      \specialrule{\lightrulewidth}{\aboverulesep}{0pt}
      \rowcolor{gray!10} \multicolumn{9}{l}{\rule[-0.8ex]{0pt}{3.2ex}\textit{Z-Image}} \\
      Base (w/o RL)                 & 3.978          & 85.68          & 77.91          & 90.79          & 91.10          & 77.97          & 3.256          & --     \\
      Independent Sampling          & 4.177          & 89.74          & 84.92          & 93.65          & \textbf{94.21} & \textbf{84.36} & \textbf{3.707} & \textbf{+6.76} \\
      \rowcolor{cyan!10} + DAVE     & \textbf{4.199} & \textbf{90.06} & \textbf{85.05} & \textbf{95.20} & 94.06          & 82.47          & 3.698          & \textbf{+6.76} \\
      \specialrule{\lightrulewidth}{\aboverulesep}{0pt}
      \rowcolor{gray!10} \multicolumn{9}{l}{\rule[-0.8ex]{0pt}{3.2ex}\textit{SANA-1.5-1.6B}} \\
      Base (w/o RL)                 & 3.712          & 69.17          & 63.22          & 53.35          & 83.13          & 51.51          & 2.494          & --     \\
      Independent Sampling          & 3.812          & 73.06          & 73.77          & 64.39          & 91.75          & 62.06          & 3.195          & +14.95 \\
      \rowcolor{cyan!10} + DAVE     & \textbf{3.842} & \textbf{73.25} & \textbf{74.15} & \textbf{64.83} & \textbf{91.81} & \textbf{62.39} & \textbf{3.201} & \textbf{+15.45} \\
      \bottomrule
    \end{tabular}%
  }
  \vspace{10pt}
  \caption{\textbf{Combining tree sampling and DAVE.} \textbf{Speedup} measures per-step rollout and update throughput excluding reward scoring, relative to unregularized independent sampling; scores are reported on each benchmark's native scale alongside mean relative gain over independent sampling. \textbf{Tree} and \textbf{Tree + DAVE} use their paired NormReg settings from Tabs.~\ref{tab:tree_configs} and~\ref{tab:combined_imago_configs}. \textbf{Bold} marks the best score per column within each model block.}
  \label{tab:alg_combined}
  \resizebox{0.96\linewidth}{!}{%
    \begin{tabular}{l | c | *{7}{>{\centering\arraybackslash}p{1.65cm}} | c}
      \toprule
      Sampling Method
                                    & Speedup
                                    & \makecell{T2I\\CompBench}
                                    & \makecell{TIIF\\Bench}
                                    & \makecell{Spatial\\GenEval}
                                    & \makecell{T2I\\CoReBench}
                                    & \makecell{LPD\\Bench}
                                    & \makecell{Arena-T2I\\Hard}
                                    & \makecell{LongBench\\T2I}
                                    & \makecell{Mean\\Gain (\%)} \\
      \specialrule{\lightrulewidth}{\aboverulesep}{0pt}
      \rowcolor{gray!10} \multicolumn{10}{l}{\rule[-0.8ex]{0pt}{3.2ex}\textit{FLUX.2-Klein-Base-4B}} \\
      Independent                   & 1.00$\times$          & 3.990          & 83.23          & 80.70          & 88.61          & 92.87          & 77.95          & 3.508          & --     \\
      Tree                          & \textbf{1.45$\times$} & \textbf{4.036} & 83.86          & \textbf{80.98} & 89.03          & 92.97          & 79.09          & 3.529          & +0.70  \\
      \rowcolor{cyan!10} Tree + DAVE & 1.39$\times$         & 4.020          & \textbf{84.02} & \textbf{80.98} & \textbf{89.74} & \textbf{93.19} & \textbf{79.34} & \textbf{3.602} & \textbf{+1.16} \\
      \specialrule{\lightrulewidth}{\aboverulesep}{0pt}
      \rowcolor{gray!10} \multicolumn{10}{l}{\rule[-0.8ex]{0pt}{3.2ex}\textit{Z-Image}} \\
      Independent                   & 1.00$\times$          & 4.107          & 88.32          & 83.02          & \textbf{94.03} & 93.24          & 82.72          & 3.640          & --     \\
      Tree                          & \textbf{1.63$\times$} & 4.157          & 88.96          & 84.14          & 93.99          & \textbf{94.45} & 83.18          & \textbf{3.743} & +1.13  \\
      \rowcolor{cyan!10} Tree + DAVE & \textbf{1.63$\times$} & \textbf{4.172} & \textbf{89.32} & \textbf{84.89} & 93.91 & 94.24 & \textbf{83.74} & 3.737 & \textbf{+1.40} \\
      \specialrule{\lightrulewidth}{\aboverulesep}{0pt}
      \rowcolor{gray!10} \multicolumn{10}{l}{\rule[-0.8ex]{0pt}{3.2ex}\textit{SANA-1.5-1.6B}} \\
      Independent                   & 1.00$\times$          & 3.833          & 74.06          & 73.91          & 64.18          & 91.60          & 63.17          & 3.178          & --     \\
      Tree                          & \textbf{1.31$\times$} & 3.840          & \textbf{74.35} & 74.29          & 64.84          & 91.59          & \textbf{63.45} & 3.257          & +0.72  \\
      \rowcolor{cyan!10} Tree + DAVE & 1.29$\times$         & \textbf{3.841} & 74.30          & \textbf{74.41} & \textbf{65.22} & \textbf{91.90} & 63.39          & \textbf{3.272} & \textbf{+0.92} \\
      \bottomrule
    \end{tabular}%
  }
\end{table*}

\subsection{Combining Tree Sampling and DAVE}
\label{sec:alg_combined}

Tree sampling (Sec.~\ref{sec:alg_efficient}) and DAVE (Sec.~\ref{sec:alg_diverse}) address complementary bottlenecks of online RL rollouts, targeting compute efficiency and within-group diversity while both remaining stable under NormReg. Yet prefix sharing couples candidate trajectories during early denoising, whereas DAVE perturbs early steps to widen variation across candidates. We therefore combine both mechanisms into a single rollout sampler and test whether their combination retains tree sampling's speedup while adding DAVE's compositional gains.

\noindent \textbf{Unified rollout procedure.}
As illustrated in Fig.~\ref{fig:sec6_sampling}(d), we run a shared prefix up to a randomly sampled branch timestep $t_b$ before fanning out into $G$ independent suffixes, applying DAVE on designated early steps along both the prefix and suffixes. When the branch step coincides with a DAVE step, suffix branching uses the perturbed transition, while a separate unperturbed forward pass caches the reference velocity $v^{\text{old}}$ to keep the DiffusionNFT anchor unperturbed. We then update the policy at the shared branch state with DiffusionNFT and NormReg. Algorithm~\ref{alg:unified_rl} of Appendix~\ref{app:unified_step} details the complete update step.

\noindent \textbf{Tree + DAVE preserves speedup while improving performance.}
We evaluate the combined sampler across all three T2I models under the protocol of Sec.~\ref{sec:alg_efficient} and the configurations in Tabs.~\ref{tab:training_shared} and~\ref{tab:combined_imago_configs}. In Tab.~\ref{tab:alg_combined}, Tree + DAVE retains nearly the full per-step speedup of tree sampling across all three models while achieving the highest overall compositional gain on every model. Compared with tree sampling alone, it reaches the best or tied score on the majority of benchmarks for every model, raising the mean gain over independent sampling across all three families. Together, these results show that prefix-sharing efficiency and DAVE diversity combine effectively when stabilized by NormReg, forming the rollout sampler we adopt for \emph{Imago} in Sec.~\ref{sec:method}.

%% file: sections/method.tex
\section{\emph{Imago}: An Online RL Recipe for Compositional T2I Generation}
\label{sec:method}

Integrating the findings from Secs.~\ref{sec:reward}--\ref{sec:alg}, we introduce \textbf{\emph{Imago}}, an online RL post-training recipe for compositional T2I generation. The recipe combines zero-shot Qwen3.5-9B ProbScore as the reward signal, the two-stage \emph{Imago}-Short $\to$ \emph{Imago}-Long curriculum, and DiffusionNFT with tree sampling, DAVE, and NormReg, without CFG or KL regularization. Applying this recipe to SANA-1.5-1.6B, FLUX.2-Klein-Base-4B, Z-Image, and ERNIE-Image~\citep{ernieimage} with full-parameter updates yields four models spanning 2B to 8B parameters: \textbf{\emph{Imago}-2B}, \textbf{\emph{Imago}-4B}, \textbf{\emph{Imago}-6B}, and \textbf{\emph{Imago}-8B}. Full training configurations are detailed in Tabs.~\ref{tab:training_shared} and~\ref{tab:combined_imago_configs}.

\begin{table*}[!t]
  \centering
  \small
  \renewcommand{\arraystretch}{1.05}
  \setlength{\tabcolsep}{2.5pt}
  \setlength{\aboverulesep}{2pt}
  \setlength{\belowrulesep}{2pt}
  \caption{\textbf{Performance comparison with competitive T2I models.} Seven compositional benchmarks are grouped by prompt length: \textbf{TCB} for T2I-CompBench, \textbf{TIIF} for TIIF-Bench, and \textbf{SGE} for SpatialGenEval in the short regime; \textbf{CoRe} for T2I-CoReBench and \textbf{LPD} for LPD-Bench in the medium regime; and \textbf{AT2I} for Arena-T2I-Hard and \textbf{LBT} for LongBench-T2I in the long regime. Visual appeal is measured by mean PickScore ($\times 100$) on 200 DrawBench prompts, denoted \textbf{DB}. \textbf{Mean} and each \textbf{Avg.}\ report unweighted means normalized to $0\text{--}100$. \textbf{Bold} marks the best score per block.}
  \label{tab:main_results}
  \begin{tabular}{l | >{\centering\arraybackslash}p{21pt} | >{\centering\arraybackslash}p{25.5pt} | *{4}{>{\centering\arraybackslash}p{24.5pt}} | *{3}{>{\centering\arraybackslash}p{24.5pt}} | *{3}{>{\centering\arraybackslash}p{24.5pt}} | >{\centering\arraybackslash}p{27.5pt}}
    \toprule
    \multirow{2}{*}{Model} & \multirow{2}{*}{Size} & \multirow{2}{*}{Mean} & \multicolumn{4}{c|}{Short} & \multicolumn{3}{c|}{Medium} & \multicolumn{3}{c|}{Long} & Visual \\
     & & & TCB & TIIF & SGE & Avg. & CoRe & LPD & Avg. & AT2I & LBT & Avg. & DB \\
    \specialrule{\lightrulewidth}{\aboverulesep}{0pt}
    \rowcolor{gray!10} \multicolumn{14}{l}{\rule[-0.55ex]{0pt}{2.6ex}\textit{Proprietary Model}} \\
    Nano-Banana & -- & 84.7 & 4.25 & 89.7 & 78.7 & 84.4 & 90.4 & 90.8 & 90.6 & 87.1 & 3.55 & 79.0 & 22.9 \\
    Nano-Banana~2 & -- & \textbf{88.1} & \textbf{4.40} & \textbf{92.5} & \textbf{83.8} & \textbf{88.1} & \textbf{95.9} & \textbf{92.6} & \textbf{94.3} & \textbf{90.5} & \textbf{3.67} & \textbf{81.9} & \textbf{23.1} \\
    \specialrule{\lightrulewidth}{\aboverulesep}{0pt}
    \rowcolor{gray!10} \multicolumn{14}{l}{\rule[-0.55ex]{0pt}{2.6ex}\textit{Unified Multimodal Model}} \\
    Bagel & 7B & 67.3 & 3.85 & 75.1 & 68.8 & 73.7 & 59.7 & 87.5 & 73.6 & 52.1 & 2.55 & 51.5 & 22.7 \\
    GLM-Image & 16B & 73.7 & 3.96 & 79.5 & 72.1 & 76.9 & \textbf{79.7} & 87.5 & \textbf{83.6} & 58.8 & 2.97 & 59.1 & \textbf{23.0} \\
    DeepGen & 5B & \textbf{75.6} & \textbf{4.07} & \textbf{82.9} & \textbf{73.4} & \textbf{79.3} & 69.7 & \textbf{89.5} & 79.6 & \textbf{71.6} & \textbf{3.02} & \textbf{66.0} & \textbf{23.0} \\
    \specialrule{\lightrulewidth}{\aboverulesep}{0pt}
    \rowcolor{gray!10} \multicolumn{14}{l}{\rule[-0.55ex]{0pt}{2.6ex}\textit{Diffusion / Flow Matching}} \\
    SDXL & 3B & 46.5 & 3.26 & 54.5 & 37.3 & 52.4 & 36.7 & 64.2 & 50.4 & 31.7 & 1.78 & 33.7 & 22.2 \\
    SD-3.5-Large & 8B & 60.9 & 3.77 & 71.2 & 61.3 & 69.3 & 53.2 & 81.3 & 67.3 & 41.0 & 2.14 & 41.9 & 22.8 \\
    SD-3.5-Medium & 3B & 61.0 & 3.70 & 71.3 & 62.6 & 69.3 & 51.2 & 82.0 & 66.6 & 42.1 & 2.18 & 42.8 & 22.5 \\
    Lumina-Image-2 & 3B & 62.7 & 3.64 & 67.4 & 63.3 & 67.8 & 59.9 & 84.7 & 72.3 & 46.3 & 2.22 & 45.3 & 22.3 \\
    FLUX.1-dev & 12B & 64.9 & 3.65 & 70.4 & 66.0 & 69.8 & 60.7 & 84.1 & 72.4 & 53.7 & 2.33 & 50.2 & 22.8 \\
    FLUX.1-schnell & 12B & 68.3 & 3.74 & 74.5 & 69.5 & 73.0 & 60.7 & 87.9 & 74.3 & 59.9 & 2.54 & 55.3 & 22.6 \\
    LongCat-Image & 6B & 74.8 & 3.91 & 81.5 & 74.5 & 78.1 & 79.7 & 88.3 & 84.0 & 63.7 & 2.88 & 60.6 & 22.7 \\
    FLUX.2-Klein-Base & 9B & 79.4 & 4.04 & 84.0 & 77.3 & 80.7 & 87.5 & 90.5 & 89.0 & 76.2 & 2.99 & 68.0 & 22.6 \\
    Qwen-Image-2.1 & 7B & 79.7 & 3.47 & 81.1 & 77.4 & 75.9 & 89.4 & 90.3 & 89.9 & 80.0 & 3.51 & 75.1 & 22.4 \\
    FLUX.2-Klein & 9B & 81.1 & 4.09 & 85.4 & 78.1 & 81.8 & 87.7 & 91.6 & 89.6 & 78.8 & 3.21 & 71.5 & 23.1 \\
    Qwen-Image-2512 & 20B & 81.2 & 3.92 & 84.9 & 78.4 & 80.6 & 92.1 & 92.2 & 92.2 & 78.0 & 3.23 & 71.4 & \textbf{23.2} \\
    Krea-2-Turbo & 12B & 82.7 & \textbf{4.23} & 88.3 & 79.6 & \textbf{84.1} & 92.4 & \textbf{92.9} & \textbf{92.7} & 77.1 & 3.21 & 70.6 & 23.1 \\
    FLUX.3-Image-Klein & 6B & 83.1 & 3.90 & 85.0 & 79.7 & 80.9 & 92.2 & 91.7 & 91.9 & \textbf{85.0} & 3.51 & \textbf{77.6} & 22.7 \\
    MiniMax-H3-Image & 33B & \textbf{83.2} & 3.79 & 85.7 & \textbf{81.6} & 81.0 & \textbf{92.7} & 91.5 & 92.1 & 84.6 & \textbf{3.52} & 77.5 & 22.3 \\
    FLUX.2-dev & 32B & \textbf{83.2} & 4.13 & \textbf{88.7} & 79.9 & 83.7 & 91.4 & 91.7 & 91.6 & 80.8 & 3.36 & 74.0 & \textbf{23.2} \\
    \midrule
    SANA-1.5 & 2B & 63.5 & 3.71 & 69.2 & 63.2 & 68.9 & 53.3 & 83.1 & 68.2 & 51.5 & 2.49 & 50.7 & \textbf{22.7} \\
    \rowcolor{cyan!10} \rule[-0.55ex]{0pt}{2.6ex}\emph{Imago}-2B & 2B & \textbf{72.1} & \textbf{3.93} & \textbf{75.1} & \textbf{73.5} & \textbf{75.8} & \textbf{63.7} & \textbf{91.4} & \textbf{77.6} & \textbf{61.9} & \textbf{3.03} & \textbf{61.2} & \textbf{22.7} \\
    \midrule
    FLUX.2-Klein-Base & 4B & 73.8 & 3.84 & 77.1 & 71.6 & 75.1 & 77.2 & 88.8 & 83.0 & 67.7 & 2.88 & 62.6 & 22.4 \\
    FLUX.2-Klein & 4B & 77.9 & 4.01 & 81.0 & 75.6 & 78.9 & 80.4 & 91.0 & 85.7 & 74.4 & 3.13 & 68.4 & \textbf{22.8} \\
    \rowcolor{cyan!10} \rule[-0.55ex]{0pt}{2.6ex}\emph{Imago}-4B & 4B & \textbf{82.7} & \textbf{4.09} & \textbf{84.7} & \textbf{80.9} & \textbf{82.4} & \textbf{88.7} & \textbf{93.0} & \textbf{90.9} & \textbf{80.0} & \textbf{3.50} & \textbf{75.0} & \textbf{22.8} \\
    \midrule
    Z-Image-Turbo & 6B & 76.8 & 3.87 & 81.3 & 73.8 & 77.5 & 85.2 & 89.5 & 87.3 & 70.2 & 3.00 & 65.2 & 22.9 \\
    Z-Image & 6B & 81.2 & 3.98 & 85.7 & 77.9 & 81.0 & 90.8 & 91.1 & 90.9 & 78.0 & 3.26 & 71.5 & 22.4 \\
    \rowcolor{cyan!10} \rule[-0.55ex]{0pt}{2.6ex}\emph{Imago}-6B & 6B & \textbf{85.3} & \textbf{4.14} & \textbf{88.8} & \textbf{83.0} & \textbf{84.8} & \textbf{94.5} & \textbf{93.6} & \textbf{94.1} & \textbf{82.4} & \textbf{3.61} & \textbf{77.3} & \textbf{23.0} \\
    \midrule
    ERNIE-Image & 8B & 84.2 & 4.11 & 86.3 & 80.4 & 82.9 & \textbf{92.1} & 92.8 & 92.5 & 84.2 & 3.58 & 77.9 & 23.0 \\
    \rowcolor{cyan!10} \rule[-0.55ex]{0pt}{2.6ex}\emph{Imago}-8B & 8B & \textbf{87.7} & \textbf{4.14} & \textbf{88.4} & \textbf{84.9} & \textbf{85.3} & \textbf{92.1} & \textbf{95.2} & \textbf{93.7} & \textbf{88.6} & \textbf{4.10} & \textbf{85.3} & \textbf{23.4} \\
    \bottomrule
  \end{tabular}
\end{table*}

\noindent \textbf{Evaluation setup.}
We compare \emph{Imago} in Tab.~\ref{tab:main_results} against 26 competitive T2I baselines spanning proprietary systems, unified multimodal models, and open-source diffusion and flow-matching models. All models are evaluated on the seven compositional benchmarks and the DrawBench PickScore suite from Sec.~\ref{sec:preliminaries} under default inference settings, with all baselines and inference configurations listed in Tab.~\ref{tab:eval_generation_settings} of Appendix~\ref{app:eval_details}.

\noindent \textbf{\emph{Imago} consistently outperforms base models across scales.}
In Tab.~\ref{tab:main_results}, \emph{Imago} improves over its base models across all four scales from 2B to 8B. It gains on every compositional benchmark at 2B, 4B, and 6B, and on six of seven benchmarks at 8B while matching ERNIE-Image on T2I-CoReBench. Across all scales, the largest improvements appear in the long-prompt regime, alongside strong medium-prompt gains at 2B and 4B. Within each family, \emph{Imago} also surpasses official post-trained and distilled variants: \emph{Imago}-4B exceeds FLUX.2-Klein-4B, and \emph{Imago}-6B outperforms Z-Image-Turbo on every benchmark. Whereas Z-Image-Turbo raises PickScore over Z-Image at the expense of lower compositional accuracy on every benchmark, \emph{Imago} preserves or improves PickScore across all four scales; \emph{Imago}-8B achieves the highest visual-appeal score in Tab.~\ref{tab:main_results}. We show qualitative comparisons in Fig.~\ref{fig:imago_gallery} and Appendix~\ref{app:qualitative}.

\noindent \textbf{\emph{Imago} outperforms much larger open-source models and approaches Nano-Banana~2.}
Beyond matched parameter scales, \emph{Imago} competes effectively with much larger open-source and proprietary systems in Tab.~\ref{tab:main_results}. At smaller scales, \emph{Imago}-2B surpasses SD-3.5-Large and FLUX.1-dev across all seven compositional benchmarks, while \emph{Imago}-4B exceeds FLUX.2-Klein-9B and Qwen-Image-2512 in mean score and matches Krea-2-Turbo. At larger scales, both \emph{Imago}-6B and \emph{Imago}-8B surpass every open-source baseline in compositional mean, setting new open-source state-of-the-art scores at $85.3$ and $87.7$, respectively. Specifically, \emph{Imago}-6B outperforms FLUX.2-dev, MiniMax-H3-Image, and Nano-Banana in mean score while leading all open-source baselines on TIIF-Bench and T2I-CoReBench. Scaling the recipe to 8B brings \emph{Imago}-8B within $0.4$ points of proprietary Nano-Banana~2 overall; it further surpasses Nano-Banana~2 on SpatialGenEval, LPD-Bench, LongBench-T2I, the long-prompt average, and DrawBench PickScore. These results indicate that existing open-source T2I models already encode strong visual capabilities, and a systematic online RL recipe can unlock compositional gains previously achieved only by scaling model size.

%% file: sections/conclusion.tex
\section{Discussion and Conclusion}
\label{sec:conclusion}

Fixing the policy objective to DiffusionNFT under our two-axis evaluation suite (Sec.~\ref{sec:preliminaries}), we isolated the remaining three axes and arrived at three principles. First, offline preference tuning is unnecessary and can induce reward hacking; zero-shot ProbScore on a compact frozen MLLM reliably guides training, with little gain from scaling the reward backbone once alignment saturates (Sec.~\ref{sec:reward}). Second, the prompt corpus defines the RL environment: scene-graph-controlled corpora with a two-stage short-to-long curriculum unlock long-prompt composition without eroding short-prompt accuracy (Sec.~\ref{sec:dataset}). Third, prefix-sharing tree sampling and zero-extra-NFE DAVE modulation, stabilized by NormReg, jointly cut rollout cost and broaden exploration while improving fidelity (Sec.~\ref{sec:alg}).

Applying this recipe yields \emph{Imago}-2B through \emph{Imago}-8B, setting open-source state-of-the-art results at 6B and 8B while approaching Nano-Banana~2 without sacrificing visual appeal (Sec.~\ref{sec:method}). Yet compositional benchmarks and PickScore capture only part of real-world quality; creativity, aesthetics, and usability keep evaluation and alignment co-evolving. Although DAVE widens exploration, within-group diversity still declines over training, leaving sustained diversity preservation open. Finally, extending this recipe to unified multimodal models and video generation remains a compelling next step.

We release our code, prompt corpora, evaluation suite, and weights as an open recipe for T2I RL post-training. Rather than viewing T2I RL solely through the policy objective, our findings favor designing reward, environment, and sampler jointly to unlock the visual structure pretrained models already hold.

%% file: appendix/overview.tex
This appendix is organized into nine sections supporting the main paper:

\begin{itemize}[leftmargin=*,itemsep=2pt,topsep=2pt]
\item \textbf{Appendix~\ref{app:related_work_full}} expands Sec.~\ref{sec:related_work} with a full survey of T2I models, compositional and visual-appeal evaluation, and online RL post-training across rewards, prompt corpora, objectives, and rollout sampling.
\item \textbf{Appendix~\ref{app:eval_details}} details inference configurations for all 26 baseline T2I models, compositional benchmark statistics and judge protocols, the subcategory grouping used in Sec.~\ref{sec:dataset_analysis}, and the preference-evaluator PCA protocol.
\item \textbf{Appendix~\ref{app:dataset_construction}} details the deduplication and filtering pipeline for \emph{Imago}-Short together with the strategy-controlled expansion and auditing templates for the long-prompt corpora.
\item \textbf{Appendix~\ref{app:alg_theory}} proves marginal distribution invariance in Proposition~\ref{prop:tree_marginal}, derives the shared-state gradient identity, and establishes the reward-gradient variance comparison in Proposition~\ref{prop:tree_cancel}.
\item \textbf{Appendix~\ref{app:training_details}} presents the discrete second-order SDE-DPM-Solver++(2M) rollout update, DiffusionNFT objective, velocity-norm monitoring, shared defaults, and configurations for reward and corpus studies.
\item \textbf{Appendix~\ref{app:tree_analysis}} details the tree-sampling training configurations, reward-gradient variance protocol, NormReg ablation, per-step latency breakdown, and per-benchmark efficiency curves supporting Sec.~\ref{sec:alg_efficient}.
\item \textbf{Appendix~\ref{app:dave_analysis}} details the DAVE rollout pipeline across DiT architectures, base-model schedule selection, standalone DAVE configurations, NormReg ablation, and comparisons against DivIn supporting Sec.~\ref{sec:alg_diverse}.
\item \textbf{Appendix~\ref{app:unified_imago}} presents the unified update step combining tree sampling, DAVE, and NormReg together with the training configurations for the combined ablations in Sec.~\ref{sec:alg_combined} and the \emph{Imago} models in Sec.~\ref{sec:method}.
\item \textbf{Appendix~\ref{app:qualitative}} visualizes preference-reward hacking alongside compositional fidelity and visual-appeal comparisons of \emph{Imago}-2B, \emph{Imago}-4B, \emph{Imago}-6B, and \emph{Imago}-8B against their base models.
\end{itemize}

%% file: appendix/full_related_work.tex
\section{Related Work}
\label{app:related_work_full}

\subsection{Text-to-Image Generation}

T2I generation has developed along two main paradigms: dedicated T2I models and unified multimodal models. Early dedicated systems framed synthesis as discrete token generation, either autoregressively~\citep{ramesh2021zeroshottexttoimagegeneration,yu2022scalingautoregressivemodels,ding2021cogview,gafni2022makeascene,tian2024var} or via masked token prediction~\citep{chang2023musetexttoimagegeneration}. Iterative denoising subsequently became the dominant framework, progressing from DDPM and DDIM~\citep{ho2020ddpm,song2021ddim} to score-based SDEs and continuous-time formulations~\citep{song2021scorebased,dhariwal2021adm,karras2022edm}, with CFG enabling controllable text conditioning~\citep{ho2022classifierfreediffusionguidance}. Performing denoising in compressed latent spaces~\citep{rombach2022highresolutionimagesynthesislatent,gu2021vqdiffusion}, replacing convolutional U-Nets with scalable Diffusion Transformers (DiTs)~\citep{peebles2023scalablediffusionmodelstransformers,chen2023pixartalphafasttraining,chen2024pixartsigma}, and adopting straight-path flow matching, rectified flows, and stochastic interpolants~\citep{lipman2022flow,liu2022flow,albergo2023interpolants} established the core training formulation of modern T2I models.

In parallel with generative objectives, text conditioning advanced from early vision-language encoders~\citep{nichol2021glidephotorealisticimagegeneration,ramesh2022hierarchicaltextconditionalimage,drawbench} and expert-denoiser ensembles~\citep{balaji2022ediffi,xue2023raphael} toward synthetic dense recaptioning~\citep{betker2023dalle3} and pretrained language or multimodal language models~\citep{liu2024playgroundv3,tang2025exploringdeepfusion,qwenimage}. Contemporary dedicated T2I models include open-source diffusion and flow-matching families such as Stable Diffusion~\citep{sdxl,sd3}, FLUX~\citep{flux1,flux2,blackforestlabs2025fluxkontextflowmatching,flux3klein}, SANA~\citep{sana,xie2025sana15}, Z-Image~\citep{z-image}, Qwen-Image~\citep{qwenimage,qwenimage21}, Lumina-Image-2~\citep{lumina-image}, HunyuanImage~\citep{cao2025hunyuanimage3}, LongCat-Image~\citep{longcatimage}, ERNIE-Image~\citep{ernieimage}, Krea-2-Turbo~\citep{krea2}, and MiniMax-H3-Image~\citep{minimaxh3image}, alongside representation-autoencoder designs~\citep{tong2026rae} and proprietary systems such as Imagen 3, Seedream 3.0, and Nano-Banana~\citep{imagen3,gao2025seedream3,nanobanana}. Unified multimodal models instead combine visual understanding and image generation within a single architecture~\citep{zhao2025unifiedsurvey}, either by extending next-token prediction to interleaved image--text sequences~\citep{chameleon2024,wang2024emu3}, combining diffusion and autoregressive objectives in a shared Transformer~\citep{zhou2024transfusion,xiao2024omnigen}, or decoupling visual representations for understanding and generation~\citep{wu2024janus,ma2024janusflow,chen2025januspro,xie2024showo,xie2025showo2,chen2025blip3o,bagel,deepgen,glm_image,tian2026internvlu,llada2026uni,zhu2026wallaroo,zhang2026nextflow,tong2026beyond,li2026omnidiffusion,yi2026flowinone,li2026mmcore,tuna2026tuna2}.

Despite progress in generative objectives, text conditioning, and model scale, both dedicated and unified T2I models still make systematic omission, attribute-binding, and spatial errors as prompts grow longer and more constrained. Rather than modifying architectures or scaling pretraining, we study online RL post-training to improve compositional capability across short, medium, and long prompts while preserving visual appeal.

\subsection{Evaluation and Benchmarking}

Evaluating T2I generation requires measuring both \textit{compositional capability}, which reflects semantic faithfulness to the prompt, and \textit{visual appeal}, which reflects overall perceptual quality.

Early metrics such as FID~\citep{heusel2017fid} and CLIPScore~\citep{clipscore}, together with holistic suites such as DrawBench~\citep{drawbench}, PartiPrompts~\citep{yu2022scalingautoregressivemodels}, HEIM~\citep{lee2023holisticevaluationtexttoimagemodels}, and HRS-Bench~\citep{bakr2023hrsbench}, capture aggregate performance but miss fine-grained semantic errors~\citep{ross2024metric,evalmuse40k,metrics_compositional_t2i}. Targeted compositional benchmarks address this directly. Early suites such as GenEval~\citep{geneval}, T2I-CompBench~\citep{huang2023t2icompbench,huang2025t2icompbenchenhancedcomprehensivebenchmark}, DPG-Bench~\citep{dpgbench}, GenAI-Bench~\citep{li2024genaibenchevaluatingimprovingcompositional}, and ConceptMix~\citep{wu2024conceptmix} focus on object presence, counting, attribute binding, and basic relations in short prompts, complemented by specialized suites for color~\citep{gencolorbench}, failure-mode diagnosis~\citep{saneval}, and world knowledge~\citep{niu2025wiseworldknowledgeinformedsemantic,kvbench}. However, widely used short-prompt suites such as GenEval and DPG-Bench have begun to saturate on modern T2I models~\citep{geneval2,tang2025exploringdeepfusion}, motivating newer benchmarks with denser constraints and longer descriptions, including TIIF-Bench~\citep{tiifbench}, SpatialGenEval~\citep{spatialgeneval}, T2I-CoReBench~\citep{t2icorebench}, LPD-Bench~\citep{lpdbench}, Arena-T2I-Hard~\citep{arenat2ihard}, LongBench-T2I~\citep{longbench-t2i}, LongT2IBench~\citep{longt2ibench}, and UniGenBench++~\citep{unigenbenchpp}. In parallel, automated alignment evaluation has shifted from question-decomposition VQA pipelines~\citep{hu2023tifa,singh2023dascore,cho2023dsg,cho2023vpeval} and image-to-text likelihood scoring~\citep{vqascore} toward general-purpose LLM and MLLM judges~\citep{lu2023llmscore,ku2024viescore,chen2024mllmasajudge}.

Visual appeal is commonly measured using learned human-preference models trained on pairwise comparisons, expert ratings, or multidimensional criteria, including PickScore~\citep{pickscore}, HPS~\citep{wu2023humanpreferencescore,wu2023humanpreferencescorev2,hpsv3}, ImageReward~\citep{imagereward}, MPS~\citep{zhang2024mps}, VisionReward~\citep{xu2024visionreward}, Q-Align~\citep{wu2024qalign}, and UnifiedReward~\citep{unifiedreward}. Although these models provide practical proxies for perceptual quality, crowd-sourced preference rankings often favor aesthetics over prompt faithfulness~\citep{arenat2ihard}, and learned evaluators are vulnerable to Goodhart overoptimization under RL~\citep{amodei2016concreteproblemsaisafety,gao2022scalinglawsrewardmodel,skalse2022rewardhacking,karwowski2024goodhart,hong2026understandingrewardhacking}. When an evaluation metric correlates strongly with the training reward, it favors aligned policies and masks reward hacking.

These limitations motivate a two-axis evaluation protocol: we evaluate compositional capability across seven non-saturated benchmarks spanning short, medium, and long prompts under a unified MLLM judge~\citep{kimik25}, and separately assess visual appeal using the most independent preference model, PickScore on DrawBench prompts.

\subsection{RL for Text-to-Image Generation}

An online RL recipe for T2I generation comprises four core components: the reward supplying the optimization signal, the training corpus defining the prompt distribution, the policy-update objective, and rollout sampling.

\noindent \textbf{Reward modeling.}
Reward signals for T2I RL fall into three broad paradigms. Learned human-preference models remain the most widely used~\citep{imagereward,pickscore,wu2023humanpreferencescore,wu2023humanpreferencescorev2,hpsv3,zhang2024mps,xu2024visionreward,unifiedreward}, with extensions incorporating fine-grained human annotations, explicit reasoning, rubrics, multi-objective trade-offs, or scaled MLLM backbones~\citep{liang2024richhumanfeedbacktexttoimage,rationalrewards,feng2025rubricrl,wu2025rewarddance,zhou2025multimodalllmscustomizedreward,lee2024parrotparetooptimalmultireward,paretoslider,otca,chen2026mapreduceloraadvancingpareto}. A second line derives zero-shot rewards directly from pretrained MLLMs without preference fine-tuning, building on VQA alignment metrics~\citep{hu2023tifa,cho2023dsg,vqascore} via decompositional verifiable checks~\citep{huang2026alphagrpo}, prompt-reconstruction likelihoods~\citep{promptecho,spectrareward}, or probability-weighted scoring over discrete rating tokens~\citep{liu2023geval,wu2024qalign,wang2025judgmentdist}. A third line explores intrinsic self-consistency or self-confidence signals~\citep{bahng2025cycleconsistencyasreward,solace2026}. In online RL, optimizing learned preference models often triggers reward hacking and aesthetic overoptimization~\citep{amodei2016concreteproblemsaisafety,gao2022scalinglawsrewardmodel,skalse2022rewardhacking,kim2024confidence,wang2025prefgrpopairwisepreferencereward,gar_do,hong2026understandingrewardhacking}, and whether scaling reward model size monotonically improves RL outcomes remains contested~\citep{wu2025rewarddance,spectrareward}. Rather than training a new reward model, we systematically audit these paradigms and find that zero-shot probability-weighted scoring tracks compositional capability reliably without preference overoptimization, while larger reward backbones do not guarantee stronger RL gains.

\noindent \textbf{Training corpus and curriculum.}
T2I pretraining and offline alignment rely on large image--text and preference datasets~\citep{schuhmann2022laion5b,wang2022diffusiondb,sun2023journeydb,finet2i,pickscore,wu2023humanpreferencescorev2,liang2024richhumanfeedbacktexttoimage}. In online RL, however, the prompt corpus defines the exploration environment from which the policy samples outputs and receives feedback~\citep{casper2023openproblemsfundamentallimitations,kirk2024understandingeffectsrlhfllm}. Most existing T2I RL pipelines draw prompts from heterogeneous or templated pools without isolating corpus composition~\citep{black2024trainingdiffusionmodelsreinforcement,fan2023dpokreinforcementlearningfinetuning,liu2025flowgrpotrainingflowmatching,xue2025dancegrpounleashinggrpovisual,li2026mixgrpounlockingflowbasedgrpo,li2025branchgrpostableefficientgrpo}. Recent studies show that prompt selection directly shapes generalization: PromptRL~\citep{wang2026promptrl} documents prompt overfitting in flow-based RL, while synthetic scene-graph representations~\citep{johnson2015image,Krishna2016VisualGC}, dense recaptioning~\citep{betker2023dalle3,chen2023sharegpt4v,li2024densefusion,dpgbench}, and synthetic compositional curricula~\citep{wang2025syntheticcurriculum} highlight the role of structured prompt design. In parallel, staged difficulty curricula have been explored for diffusion preference learning and flow-based RL~\citep{croitoru2025curriculumdpo,bu2026adagrpo}, and RL plasticity studies show that early training dynamics and stale optimizer states can impede adaptation after a distribution shift~\citep{nikishin2022primacy,lyle2023plasticity,ellis2024adamrel}. Treating the prompt corpus as a primary design variable, we construct controlled short- and long-prompt corpora from scene graphs and pair them with a two-stage short-to-long curriculum.

\noindent \textbf{Algorithm: objective and sampling.}
Early alignment methods for diffusion models spanned online score-function policy gradients~\citep{black2024trainingdiffusionmodelsreinforcement,fan2023dpokreinforcementlearningfinetuning}, direct reward backpropagation~\citep{imagereward,clark2023directlyfinetuningdiffusion}, and offline preference optimization~\citep{wallace2023diffusionmodelalignmentusing,yang2023usinghumanfeedbackdiffusion,yang2024densereward,li2024aligningdiffusionhumanutility,gu2024diffusionrpoaligningdiffusion,yuan2024selfplayfinetuningdiffusion,liang2024aestheticposttrainingdiffusion}. Modern online RL for flow-matching and hybrid T2I models divides into two objective families. Coupled likelihood-ratio methods extend PPO and GRPO~\citep{schulman2017ppo,shao2024deepseekmath} to denoising trajectories~\citep{liu2025flowgrpotrainingflowmatching,xue2025dancegrpounleashinggrpovisual,li2026mixgrpounlockingflowbasedgrpo,he2025tempflowgrpo,maskgrpo,vgrpo,aegpo,stabilizedgrpo,crd,soar,ni2026vipo}. Because they evaluate step-wise transition probability ratios on discretized reverse SDE kernels, optimization is tied directly to first-order SDE transition densities and trajectory log-probabilities. Decoupled forward-process methods, led by DiffusionNFT~\citep{zheng2026diffusionnftonlinediffusionreinforcement} alongside concurrent likelihood-free flow-matching updates~\citep{xue2025awm,mcallister2025fpo}, instead optimize a reward-weighted forward flow-matching loss directly over clean generated images without reverse transition likelihoods. We fix the policy objective to DiffusionNFT in this work for two reasons. First, decoupling the objective from the reverse transition kernel turns rollout sampling into an independent design axis. Second, DiffusionNFT outperforms coupled baselines such as Flow-GRPO in convergence and sample efficiency without CFG during updates.

Because generating multiple trajectories per prompt dominates online RL compute, recent work accelerates rollout sampling either by shrinking the stochastic window via denoising reduction, mixed ODE--SDE schedules, or coefficient-preserving discretization~\citep{liu2025flowgrpotrainingflowmatching,li2026mixgrpounlockingflowbasedgrpo,wang2025cps}, or by sharing early prefixes through tree-structured branching inside coupled GRPO objectives~\citep{li2025branchgrpostableefficientgrpo,ding2025treegrpo,fu2025dynamictreerpo}. Online RL also narrows rollout diversity, motivating diversity-aware RL objectives~\citep{liu2025flowgrpotrainingflowmatching,gar_do,liu2025diversegrpo} alongside inference-time diversification methods based on initial-noise optimization~\citep{harrington2026noise,li2026divin}, cross-sample repulsive guidance~\citep{corso2024particle,morshed2025diverseflow}, text-condition perturbation~\citep{sadat2024cads}, or per-sample feature modulation~\citep{kwon2026dave}. To stabilize policy updates during online training, coupled diffusion RL methods typically rely on full-vector KL regularization against a reference model~\citep{fan2023dpokreinforcementlearningfinetuning,liu2025flowgrpotrainingflowmatching,li2026mixgrpounlockingflowbasedgrpo}, while NormGuard~\citep{pan2026normguard} constrains velocity-magnitude growth via a one-sided hinge penalty. Building on the decoupled DiffusionNFT objective, we study rollout sampling directly by combining prefix-sharing tree sampling, per-sample feature modulation via DAVE, and velocity norm regularization to improve efficiency and diversity while maintaining training stability.

%% file: appendix/eval_details.tex
\section{Evaluation Protocols and Benchmark Details}
\label{app:eval_details}

This section documents the inference configurations, compositional benchmark and judge protocols, subcategory taxonomy, and evaluator correlation analysis used for the quantitative results in this work.

\subsection{Models and Inference Configurations}

\noindent \textbf{Default inference settings.}
All 26 baseline models are evaluated under their official default generation configurations listed in Tab.~\ref{tab:eval_generation_settings}, generating one image per prompt at a fixed seed. Each \emph{Imago} model inherits the exact inference configuration of its corresponding base model.

\noindent \textbf{Guidance schemes.}
Where applicable, models follow their official guidance and normalization schedules:
\begin{itemize}[leftmargin=*,itemsep=2pt,topsep=2pt]
    \item \textbf{Unguided and guidance-distilled models:} FLUX.1-schnell, Z-Image-Turbo, Krea-2-Turbo, FLUX.2-Klein-4B/9B, Qwen-Image-2.1, FLUX.3-Image-Klein, and MiniMax-H3-Image all perform a single forward pass without CFG, using either an unguided scale or a guidance-distilled architecture. For FLUX.3-Image-Klein, the optional prompt upsampler is disabled so all models receive identical raw prompts.
    \item \textbf{Custom guidance normalization:} Bagel applies separate text and image guidance scales over the timestep window $[0.4, 1.0]$ with global guidance renormalization. Lumina-Image-2 uses CFG normalization with a truncation ratio of $0.25$, while LongCat-Image and Qwen-Image-2512 apply norm-rescaled CFG.
\end{itemize}

\noindent \textbf{Proprietary model failure handling.}
Nano-Banana and Nano-Banana~2 are queried under their official API defaults. On Nano-Banana~2, 19 prompts that initially returned no image were retried with ``Generate an image of the following:'' prepended. Across the evaluation suite, 15 prompts blocked by the content policy on Nano-Banana~2 and 2 prompts returning no image on Nano-Banana are excluded when computing their scores.

\begin{table*}[t]
    \centering
    \small
    \caption{\textbf{Default inference configurations for baseline models.} ``None'' marks guidance-distilled pipelines without CFG, ``--'' marks proprietary API defaults, italics denote proprietary systems, and Bagel lists text\,/\,image CFG scales.}
    \label{tab:eval_generation_settings}
    \vspace{-3pt}
    \renewcommand{\arraystretch}{1.10}
    \setlength{\tabcolsep}{6.5pt}
    \resizebox{0.98\linewidth}{!}{%
    \begin{tabular}{l c c c | l c c c}
        \toprule
        Model                & Resolution         & Steps & CFG       & Model              & Resolution         & Steps & CFG  \\
        \midrule
        SDXL                 & $1024{\times}1024$ & 30    & 5.0       & DeepGen            & $512{\times}512$   & 50    & 4.0  \\
        SD-3.5-Medium        & $1024{\times}1024$ & 40    & 4.5       & GLM-Image          & $1024{\times}1024$ & 50    & 1.5  \\
        SD-3.5-Large         & $1024{\times}1024$ & 28    & 3.5       & LongCat-Image      & $1024{\times}1024$ & 50    & 4.0  \\
        FLUX.1-schnell       & $1024{\times}1024$ & 4     & 0.0       & Lumina-Image-2     & $1024{\times}1024$ & 50    & 4.0  \\
        FLUX.1-dev           & $1024{\times}1024$ & 50    & 3.5       & Qwen-Image-2512    & $1024{\times}1024$ & 50    & 4.0  \\
        FLUX.2-dev           & $1024{\times}1024$ & 50    & 4.0       & Qwen-Image-2.1     & $1024{\times}1024$ & 40    & 1.0  \\
        FLUX.2-Klein-4B      & $1024{\times}1024$ & 4     & 1.0       & SANA-1.5-1.6B      & $1024{\times}1024$ & 20    & 4.5  \\
        FLUX.2-Klein-9B      & $1024{\times}1024$ & 4     & 1.0       & ERNIE-Image        & $1024{\times}1024$ & 50    & 4.0  \\
        FLUX.2-Klein-Base-4B & $1024{\times}1024$ & 50    & 4.0       & Krea-2-Turbo       & $1024{\times}1024$ & 8     & 0.0  \\
        FLUX.2-Klein-Base-9B & $1024{\times}1024$ & 50    & 4.0       & FLUX.3-Image-Klein & $1024{\times}1024$ & 16    & None \\
        Z-Image              & $1024{\times}1024$ & 50    & 4.0       & MiniMax-H3-Image   & $1024{\times}1024$ & 6     & None \\
        Z-Image-Turbo        & $1024{\times}1024$ & 9     & 0.0       & \textit{Nano-Banana}        & API       & --    & --   \\
        Bagel                & $1024{\times}1024$ & 50    & 4.0 / 1.5 & \textit{Nano-Banana~2}      & API       & --    & --   \\
        \bottomrule
    \end{tabular}%
    }
\end{table*}

\subsection{Compositional Benchmarks and Judge Protocols}

\noindent \textbf{Unified MLLM judge.}
All seven compositional benchmarks from Sec.~\ref{sec:eval_composition} are evaluated with Kimi-K2.6~\citep{kimik25} served via vLLM~\citep{kwon2023efficientmemorymanagement} with thinking mode disabled. Tab.~\ref{tab:eval_benchmark_summary} summarizes prompt counts, word-length statistics, native scoring scales, and $[0, 1]$ normalization formulas for each suite.

\begin{table*}[t]
    \centering
    \small
    \caption{\textbf{Summary of the seven compositional benchmarks.} Word lengths count English words across all evaluated prompts, combining the short and long descriptions in TIIF-Bench and restricting T2I-CoReBench to its composition split. T2I-CompBench is scaled by the five-point category maximum ($s / 5$) to match LongBench-T2I.}
    \label{tab:eval_benchmark_summary}
    \vspace{-3pt}
    \renewcommand{\arraystretch}{1.12}
    \setlength{\tabcolsep}{9pt}
    \resizebox{0.96\linewidth}{!}{%
    \begin{tabular}{l | r r c | c c}
        \toprule
        Benchmark & Prompts & Mean Words & Median (Range) & Native Scale & Normalization \\
        \specialrule{\lightrulewidth}{\aboverulesep}{0pt}
        \rowcolor{gray!10} \multicolumn{6}{l}{\rule[-0.6ex]{0pt}{2.8ex}\textit{Short-Prompt Regime ($<100$ words)}} \\
        T2I-CompBench~\citep{huang2025t2icompbenchenhancedcomprehensivebenchmark} & 2,400 &   8.7 &   8.0 (2--31)     & 1--4.625 & $s / 5$   \\
        TIIF-Bench~\citep{tiifbench}                                            & 5,076 &  50.3 &  33.5 (5--398)    & 0--100  & $s / 100$ \\
        SpatialGenEval~\citep{spatialgeneval}                                   & 1,230 &  65.6 &  65.0 (46--97)    & 0--100  & $s / 100$ \\
        \specialrule{\lightrulewidth}{\aboverulesep}{0pt}
        \rowcolor{gray!10} \multicolumn{6}{l}{\rule[-0.6ex]{0pt}{2.8ex}\textit{Medium-Prompt Regime ($100\text{--}300$ words)}} \\
        T2I-CoReBench (Comp.)~\citep{t2icorebench}                              &   360 & 149.7 & 151.5 (73--244)   & 0--100  & $s / 100$ \\
        LPD-Bench~\citep{lpdbench}                                              & 1,000 & 268.8 & 268.0 (183--338)  & 0--100  & $s / 100$ \\
        \specialrule{\lightrulewidth}{\aboverulesep}{0pt}
        \rowcolor{gray!10} \multicolumn{6}{l}{\rule[-0.6ex]{0pt}{2.8ex}\textit{Long-Prompt Regime ($>300$ words)}} \\
        Arena-T2I-Hard~\citep{arenat2ihard}                                     &   310 & 368.2 & 264.5 (7--2,542)  & 0--100  & $s / 100$ \\
        LongBench-T2I~\citep{longbench-t2i}                                     &   500 & 538.5 & 528.0 (324--1,049)& 1--5    & $s / 5$   \\
        \bottomrule
    \end{tabular}%
    }
    \vspace{-6pt}
\end{table*}

\noindent \textbf{Benchmark-specific scoring protocols.}
All seven benchmarks follow their official prompt templates, answer parsing, and scoring rules. Across the suite, we replace heterogeneous upstream judges with Kimi-K2.6 and exclude non-compositional splits or aesthetic sub-metrics where present:
\begin{itemize}[leftmargin=*,itemsep=2pt,topsep=2pt]
    \item \textbf{T2I-CompBench:} Follows the official rubric, rating attribute noun phrases on $1\text{--}4$ and the other five categories (\texttt{spatial}, \texttt{3d\_spatial}, \texttt{non\_spatial}, \texttt{numeracy}, and \texttt{complex}) on $1\text{--}5$. We report the unweighted mean across all categories without rescaling the three $1\text{--}4$ attribute categories, giving a theoretical maximum of $4.625$.
    \item \textbf{TIIF-Bench:} Follows the official yes/no checklist protocol across both short and long descriptions, averaging per-question binary accuracy across dimensions and categories.
    \item \textbf{SpatialGenEval:} Follows the official two-stage protocol: five independent judge passes answer 10 multiple-choice questions per image, requiring at least four matching votes per question before averaging per-question accuracy.
    \item \textbf{T2I-CoReBench:} Follows the official yes/no verification template and per-subtask averaging, restricted to the compositional subtasks covering multiple instances, multiple attributes, multiple relations, and text rendering: \texttt{C-MI}, \texttt{C-MA}, \texttt{C-MR}, and \texttt{C-TR}. The reasoning split is excluded to separate compositional fidelity from world knowledge.
    \item \textbf{LPD-Bench:} Queries each yes/no question and computes the first-token probability of ``Yes'' from the judge's log-probabilities. Unlike the official protocol, which also evaluates an aesthetic predictor and a \texttt{stylistic} category, we average \texttt{semantic} and \texttt{spatial} equally to isolate prompt adherence.
    \item \textbf{Arena-T2I-Hard:} Follows the official dependency-aware checklist, evaluating each faithfulness question independently, marking dependent items incorrect whenever a parent fails, and averaging satisfied items per prompt while omitting the separate aesthetics checklist.
    \item \textbf{LongBench-T2I:} Follows the official per-dimension rubric, scoring each applicable visual dimension on a $1\text{--}5$ integer scale and averaging across dimensions and prompts.
\end{itemize}

\subsection{Subcategory Grouping}
\label{app:benchmark_taxonomy}

To examine how each prompt design in Sec.~\ref{sec:dataset_analysis} transfers across skills, we assign the subcategories of all seven benchmarks to four groups, namely entity, attribute, relation, and other, following the scene-graph definitions of Sec.~\ref{sec:dataset_construction} and manual prompt inspection, as listed in Tab.~\ref{tab:benchmark_taxonomy}. Subcategories targeting holistic modifiers are omitted: TIIF-Bench \texttt{Style}, LPD-Bench \texttt{stylistic}, and LongBench-T2I \texttt{Background and Environment}, \texttt{Lighting and Shadow}, and \texttt{Special Effects}. For TIIF-Bench, the \texttt{Reasoning} subcategory is divided into its four constituent dimensions: \texttt{numeracy}, \texttt{comparison}, \texttt{negation}, and \texttt{differentiation}.

\begin{table*}[t]
    \centering
    \caption{\textbf{Benchmark subcategory grouping for Fig.~\ref{fig:prompt_type}.} Rows follow the prompt-length order of Tab.~\ref{tab:eval_benchmark_summary}, column highlights match Fig.~\ref{fig:prompt_type_example}, and ``--'' denotes no assigned subcategory.}
    \label{tab:benchmark_taxonomy}
    \vspace{-3pt}
    \footnotesize
    \setlength{\tabcolsep}{4pt}
    \renewcommand{\arraystretch}{1.18}
    \begin{tabular}{l | >{\raggedright\arraybackslash}p{2.20cm} >{\raggedright\arraybackslash}p{3.05cm} >{\raggedright\arraybackslash}p{3.80cm} >{\raggedright\arraybackslash}p{3.55cm}}
        \toprule
        Benchmark
        & \pghl{E3F2FD}{\textbf{Entity}}
        & \pghl{E8F5E9}{\textbf{Attribute}}
        & \pghl{FFF3E0}{\textbf{Relation}}
        & \pghl{ECEFF1}{\textbf{Other}} \\
        \midrule
        T2I-CompBench
        & --
        & \texttt{color}, \texttt{shape}, \texttt{texture}, \texttt{numeracy}
        & \texttt{spatial}, \texttt{3d\_spatial}, \texttt{non\_spatial}
        & \texttt{complex} \\
        TIIF-Bench
        & \texttt{Text}
        & \texttt{Attribute}, \texttt{numeracy}
        & \texttt{Relation}, \texttt{comparison}
        & \texttt{negation}, \texttt{differentiation}, \texttt{Attribute\_Relation}, \texttt{Attribute\_Reasoning}, \texttt{Relation\_Reasoning}, \texttt{Real\_World} \\
        SpatialGenEval
        & \texttt{Object}
        & \texttt{Attribute}
        & \texttt{Position}, \texttt{Orientation}, \texttt{Layout}, \texttt{Comparison}, \texttt{Proximity}, \texttt{Occlusion}, \texttt{Motion}, \texttt{Causal}
        & -- \\
        \midrule
        T2I-CoReBench
        & \texttt{C-MI}, \texttt{C-TR}
        & \texttt{C-MA}
        & \texttt{C-MR}
        & -- \\
        LPD-Bench
        & \texttt{semantic}
        & --
        & \texttt{spatial}
        & -- \\
        \midrule
        Arena-T2I-Hard
        & --
        & --
        & --
        & overall checklist \\
        LongBench-T2I
        & \texttt{Object}, \texttt{Text and Symbol}
        & \texttt{Color and Tone}, \texttt{Texture and Material}, \texttt{Pose and Expression}
        & \texttt{Composition and Framing}
        & -- \\
        \bottomrule
    \end{tabular}
\end{table*}

\subsection{Preference-Evaluator Correlation}
\label{app:eval_pca}

For the evaluator independence analysis in Sec.~\ref{sec:eval_appeal}, PickScore~\citep{pickscore}, ImageReward~\citep{imagereward}, HPSv3~\citep{hpsv3}, and UnifiedReward~\citep{unifiedreward} each score all prompt--image pairs generated by the 26 baseline models across the seven compositional benchmarks. Let $s_{b,m,e}$ denote the mean score assigned by evaluator $e \in \{1,\dots,4\}$ to model $m \in \{1,\dots,26\}$ on benchmark $b \in \{1,\dots,7\}$. Within each benchmark, we standardize the 26 models to zero mean and unit variance:
\begin{equation}
    z_{b,m,e} = \frac{s_{b,m,e} - \mu_{b,e}}{\sigma_{b,e}}, \qquad
    \mu_{b,e} = \frac{1}{26}\sum_{m=1}^{26} s_{b,m,e}, \quad
    \sigma_{b,e} = \sqrt{\frac{1}{26}\sum_{m=1}^{26} \bigl(s_{b,m,e} - \mu_{b,e}\bigr)^2}.
\end{equation}
Stacking all $N = 26 \times 7 = 182$ standardized model--benchmark entries yields $\mathbf{Z} \in \mathbb{R}^{182 \times 4}$. For each pair of evaluators, we compute the Pearson correlation $r_{e,e'}$ over the $N$ pooled entries of columns $e$ and $e'$, and summarize each evaluator's mean correlation with the other three as $\bar{r}_e = (1/3)\sum_{e' \neq e} r_{e,e'}$. Because each column of $\mathbf{Z}$ already has zero mean, two-component PCA projects each row $\mathbf{z}_i \in \mathbb{R}^4$ onto the top two eigenvectors $\mathbf{W}_2 = [\mathbf{w}_1, \mathbf{w}_2] \in \mathbb{R}^{4 \times 2}$ of the sample covariance matrix $(1/(N - 1))\,\mathbf{Z}^\top \mathbf{Z}$:
\begin{equation}
    \mathbf{u}_i = \mathbf{z}_i \mathbf{W}_2 \in \mathbb{R}^2.
\end{equation}
To visualize where each evaluator concentrates its high scores in the $\mathrm{PC1}$--$\mathrm{PC2}$ plane, we draw the $50\%$ probability-mass contour of a weighted 2D Gaussian kernel density estimate over $\{\mathbf{u}_i\}_{i=1}^N$ with nonnegative weights $w_{i,e} = \max(z_{i,e}, 0)$ and bandwidth factor $0.45$.

%% file: appendix/dataset_construction.tex
\section{Prompt Corpus Construction}
\label{app:dataset_construction}

\begin{table*}[t]
\centering
\caption{\textbf{Strategy-specific clauses for the three single-axis expansion templates.} Each row replaces items~2 and~3 of the Balanced expansion template; color highlights match Fig.~\ref{fig:prompt_type_example}.}
\label{tab:strategy_guidelines}
\vspace{-3pt}
\small
\renewcommand{\arraystretch}{1.16}
\setlength{\tabcolsep}{7pt}
\begin{tabular}{l | >{\raggedright\arraybackslash}p{0.78\linewidth}}
\toprule
Strategy & Strategy Guidelines \\
\midrule
\pghl{E3F2FD}{\textbf{Entity-centric}} &
\textit{2. Entity focus.} Base nouns and rendered text elements must significantly outnumber attributes and relations to generate a densely populated scene. \newline
\textit{3. Structured composition.} Organize entities through clear compositional hierarchies rather than flat lists. \\
\midrule
\pghl{E8F5E9}{\textbf{Attribute-centric}} &
\textit{2. Attribute focus.} Verifiable physical properties must significantly outnumber distinct entities and relations. Maintain a low entity count and qualify each item across multiple visual dimensions. \newline
\textit{3. Detailed specification.} Specify the visual, material, and surface identity of each entity to yield a highly detailed yet sparsely populated scene. \\
\midrule
\pghl{FFF3E0}{\textbf{Relation-centric}} &
\textit{2. Relation focus.} Spatial prepositions, physical contact, and structural arrangements must significantly outnumber entities and attributes. \newline
\textit{3. Structural configuration.} Detail how objects physically interact and occupy space, emphasizing support relationships, multi-layered spatial embeddings, and geometric layouts. \\
\bottomrule
\end{tabular}
\end{table*}

This section details the two-phase construction of \emph{Imago}-Short and the four long-prompt corpora introduced in Sec.~\ref{sec:dataset_construction}. Every prompt is filtered or audited to remain visually verifiable, preventing syntactic noise or subjective modifiers from corrupting RL feedback.

\subsection{Curation of \emph{Imago}-Short}

\noindent \textbf{Candidate pool.}
We begin from Fine-T2I~\citep{finet2i}, which contains approximately $3$M T2I prompts averaging about $30$ words. Because the raw collection includes truncated text, encoding errors, and non-descriptive entries, we refine it through two successive filtering stages.

\noindent \textbf{Similarity-based deduplication.}
To remove near-duplicate prompts while preserving scene diversity, we embed every prompt with Qwen3-Embedding-8B~\citep{zhang2025qwen3embeddingadvancingtext} and $\ell_2$-normalize the resulting vectors. We construct a cosine-similarity graph $\mathcal{G}_\tau = (V, E_\tau)$ connecting pairs $(u, v)$ whenever $\langle e_u, e_v \rangle \ge \tau$, and select a greedy independent set under a random traversal order so that all retained prompts have pairwise cosine similarity strictly below $\tau$. We calibrate $\tau$ via binary search over the pairwise similarity distribution of a $500$K-prompt sample and apply the calibrated threshold to the full $3$M candidate pool, retaining approximately $200$K diverse candidates.

\noindent \textbf{Semantic validity filtering.}
Because embedding similarity cannot detect malformed text, we screen every deduplicated candidate with Qwen3.5-27B~\citep{qwen35} as a binary verifier, discarding truncated sentences, corrupted text, and prompts without a clear visual subject. Short structured tag lists that specify concrete visual subjects are kept as seeds and rewritten into fluent objective descriptions during Phase~2. This yields the $151{,}232$ prompts of \emph{Imago}-Short.

\subsection{Strategy-Controlled Expansion}

\noindent \textbf{Multi-strategy expansion.}
Starting from all $151{,}232$ seeds in \emph{Imago}-Short, we prompt Qwen3.5-27B~\citep{qwen35} to generate four parallel expansions averaging roughly $200$ words each, corresponding to the Balanced, Entity-centric, Attribute-centric, and Relation-centric designs. All four templates share the same length target and objective visual constraints, differing only in how they weight entities, attributes, and relations. The Balanced template appears below, and Tab.~\ref{tab:strategy_guidelines} lists the corresponding clauses for the three single-axis designs.

\begin{tcolorbox}[
  colback=gray!8,
  colframe=gray!50,
  arc=1pt,
  boxrule=0.4pt,
  left=6pt, right=6pt, top=4pt, bottom=4pt,
  title={\bfseries Balanced expansion template},
  fonttitle=\footnotesize,
  fontupper=\footnotesize,
]
You are an expert prompt engineer and visual semanticist. Take a brief base text-to-image prompt and significantly increase its visual complexity by expanding the scene description. Use only three semantic categories: \textit{entities}, the core base nouns including rendered text; \textit{attributes}, verifiable visually observable properties; and \textit{relations}, objective physical, spatial, or structural interactions.
\par\smallskip
\textbf{Strict guidelines.}
\par\smallskip
1. \textit{Target length.} A cohesive paragraph of approximately $200$ words.
\par\smallskip
2. \textit{Balanced complexity.} Distribute additions evenly; maintain a roughly equal ratio of distinct entities, attributes, and relations. Do not let any single category dominate the scene.
\par\smallskip
3. \textit{Harmonious integration.} Forbid mechanical comma-separated lists. Every entity must be objectively qualified and physically anchored to the environment or to other entities via precise spatial prepositions.
\par\smallskip
4. \textit{Grounded reality.} Avoid subjective adjectives and meta or style instructions; keep the text focused on objective, diegetic content.
\par\smallskip
Output strictly as JSON: \texttt{\{"enhanced\_prompt": <expanded text>\}}.
\par\smallskip
INPUT PROMPT: \texttt{\{base prompt\}}
\end{tcolorbox}

\noindent \textbf{Automated auditing and regeneration.}
Because unconstrained expansion can drift from the target design or introduce holistic style modifiers, we verify every expanded prompt with Qwen3.5-27B using the auditor template below. Candidates that fail verification are regenerated iteratively until they pass or reach a fixed retry limit.

\vspace{10pt}
\begin{tcolorbox}[
  colback=gray!8,
  colframe=gray!50,
  arc=1pt,
  boxrule=0.4pt,
  left=6pt, right=6pt, top=4pt, bottom=4pt,
  title={\bfseries Qwen3.5-27B auditor verification template},
  fonttitle=\footnotesize,
  fontupper=\footnotesize,
]
You are a strict visual-semantic auditor evaluating an expanded text-to-image prompt against its assigned compositional strategy (\texttt{\{strategy\}}: \textit{Balanced}, \textit{Entity-centric}, \textit{Attribute-centric}, or \textit{Relation-centric}). Inspect the candidate prompt and verify all three criteria:
\par\smallskip
1. \textit{Diegetic grounding.} Reject if the prompt contains non-diegetic style, camera, rendering, or subjective quality buzzwords (e.g., ``masterpiece'', ``8k'', ``photorealistic'', ``cinematic lighting'').
\par\smallskip
2. \textit{Cohesive prose.} Reject if the prompt degenerates into mechanical comma-separated tag lists or fragmented keyword enumerations instead of fluent, spatially anchored prose.
\par\smallskip
3. \textit{Target primitive balance.} Verify that the relative density of \textit{entities}, \textit{attributes}, and \textit{relations} strictly matches \texttt{\{strategy\}} (even balance for Balanced; clear dominance of the target primitive for single-axis strategies) while preserving the core subject of the seed prompt.
\par\smallskip
Output strictly as JSON: \texttt{\{"pass": <true\_or\_false>, "violations": [<failed criteria>]\}}.
\par\smallskip
SEED PROMPT: \texttt{\{base prompt\}} \quad CANDIDATE PROMPT: \texttt{\{expanded prompt\}}
\end{tcolorbox}

%% file: appendix/alg_theory.tex
\section{Theoretical Analysis of Tree Sampling}
\label{app:alg_theory}

This section develops the proofs behind tree sampling in Sec.~\ref{sec:alg_efficient}: marginal distribution invariance across noise scales (Appendix~\ref{app:alg_prelim}), the shared-state gradient identity underlying $g_{\text{old}}$ cancellation (Appendix~\ref{app:alg_grad}), and the idealized reward-gradient variance comparison (Appendix~\ref{app:alg_proof}).

\subsection{Marginal Distribution Invariance (Proof of Proposition~\ref{prop:tree_marginal})}
\label{app:alg_prelim}
\label{app:alg_proof_marginal}

\noindent \textbf{Rectified flow and reverse-time SDE.}
Under rectified flow matching~\citep{lipman2022flow,liu2022flow}, the linear forward interpolation $x_t = (1 - t)x_0 + t\epsilon$ with $t \in [0, 1]$ and $\epsilon \sim \mathcal{N}(0, I)$ has conditional kernel $p_{\text{fwd}}(x_t \mid x_0) = \mathcal{N}\bigl((1 - t)x_0,\, t^2 I\bigr)$, which matches the linear forward SDE~\citep{song2021scorebased}
\begin{equation}
    \mathrm{d}x_t = f(t)x_t\,\mathrm{d}t + g(t)\,\mathrm{d}w_t,
    \qquad
    f(t) = -\frac{1}{1 - t},
    \qquad
    g^2(t) = \frac{2t}{1 - t}.
    \label{eq:app_fwd_sde}
\end{equation}
Given a velocity network $v_\theta(x_t, c, t)$ with score $\nabla_x \log p_t(x_t \mid c) = -(x_t + (1 - t)v_\theta(x_t, c, t)) / t$, introducing noise scale $\kappa \ge 0$ converts the probability-flow ODE into the reverse-time SDE~\citep{anderson1982reverse,song2021scorebased,lu2022dpm,liu2025flowgrpotrainingflowmatching}
\begin{equation}
    \mathrm{d}x_t = \left[f(t)x_t - \frac{1 + \kappa^2}{2}\,g^2(t)\,\nabla_x \log p_t(x_t \mid c)\right]\mathrm{d}t + \kappa\,g(t)\,\mathrm{d}\bar{w}_t.
    \label{eq:app_rev_sde}
\end{equation}
When $v_\theta$ is exact, every $\kappa \ge 0$ preserves single-time marginals $p_t(x_t \mid c)$ via the Fokker--Planck equation, while $\kappa = 1.0$ uniquely recovers Anderson's time-reversal~\citep{anderson1982reverse} of Eq.~\eqref{eq:app_fwd_sde}. The discrete SDE-DPM-Solver++(2M) rollout update is derived for general $\kappa \ge 0$ in Appendix~\ref{app:training_objective}.

\noindent \textbf{Proof of Proposition~\ref{prop:tree_marginal}.}
Let $1 = t_0 > t_1 > \dots > t_{T_{\text{sample}}} = 0$ be the rollout schedule under policy $\theta^{\text{old}}$ with any noise scale $\kappa \ge 0$. Denote the complete solver state after step $j$ by $u_j$: $u_j = x_{t_j}$ for a first-order solver, or $u_0 = x_{t_0}$ and $u_j = \bigl(x_{t_j},\, \hat{x}_0^{\text{old}}(x_{t_{j-1}}, c, t_{j-1})\bigr)$ for $j \ge 1$ under second-order multi-step SDE-DPM-Solver++(2M), so $u_0, \dots, u_{T_{\text{sample}}}$ forms a Markov chain with transitions $p_{\theta^{\text{old}}}(u_j \mid u_{j-1}, c)$. Fix any branch step $m \in \{1, \dots, T_{\text{sample}}\}$ and candidate index $k \in \{1, \dots, G\}$. Under tree sampling, trajectory $k$ starts from $p(u_0)$, inherits the replicated complete solver state $u_{m-1}$ at $t_b = t_{m-1}$, and applies the same transition kernel $p_{\theta^{\text{old}}}(\cdot \mid \cdot, c)$ with fresh independent noise at step $m$ and every subsequent step. Its full trajectory therefore has joint distribution
\begin{equation}
    p(u_0)\prod_{j=1}^{T_{\text{sample}}} p_{\theta^{\text{old}}}(u_j \mid u_{j-1}, c),
    \label{eq:app_tree_path}
\end{equation}
identical to an independent rollout. Because $m$ is chosen independently of all rollout noise, averaging over $m$ preserves this trajectory distribution and hence the endpoint marginal $p_{\text{tree}}(x_0^k \mid c) = p_{\theta^{\text{old}}}(x_0^k \mid c)$ for every $k$ and any $\kappa \ge 0$. Moreover, conditioned on $m$ and $u_{m-1}$, the $G$ suffixes evolve under the same kernel with independent transition noise, so $\{x_0^k\}_{k=1}^G$ are conditionally i.i.d.

\subsection{Shared-State Gradient Identity}
\label{app:alg_grad}

We next derive the exact algebraic gradient simplification that arises when all $G$ candidates are evaluated at the shared branch state $(x_{t_b}, t_b)$. This identity holds for any discrete rollout schedule and requires neither continuous time nor an exact velocity field.

\begingroup\tcbset{breakable}

\begin{proposition}[Shared-state gradient simplification and $g_{\text{old}}$ cancellation]
\label{lem:app_group_target}
Let $\ell_k(\theta) = r_k\|v_{\theta,k}^+ - v_k\|_2^2 + (1 - r_k)\|v_{\theta,k}^- - v_k\|_2^2$ be candidate $k$'s unweighted DiffusionNFT loss in Eq.~\eqref{eq:alg_dnft_loss}, with $v_{\theta,k}^\pm = v_k^{\text{old}} \pm \beta(v_{\theta,k} - v_k^{\text{old}})$, $2r_k - 1 = A_k / Z$, and Jacobian $J_k = \nabla_\theta v_{\theta,k}$. At general training states,
\begin{equation}
    \nabla_\theta \ell_k(\theta)
    = 2\beta^2 J_k^\top\bigl(v_{\theta,k} - v_k^{\text{old}}\bigr)
      - \frac{2\beta}{Z}\,A_k J_k^\top\bigl(v_k - v_k^{\text{old}}\bigr).
    \label{eq:app_nft_grad_single}
\end{equation}
When all $G$ candidates share the branch state $(x_{t_b}, t_b)$ with $v_k = (x_{t_b} - x_0^k)/t_b$ from Eq.~\eqref{eq:alg_tree_target} and $\sum_{k=1}^G A_k = 0$, the rollout-policy term $g_{\text{old}}(\theta) = (2\beta / (GZ))\sum_{k=1}^G A_k J_k^\top v_k^{\text{old}}$ vanishes identically and
\begin{equation}
    \nabla_\theta\,\frac{1}{G}\sum_{k=1}^G \ell_k(\theta)
    = 2\beta^2 J^\top\bigl(v_\theta - v^{\text{old}}\bigr)
      + \frac{2\beta}{GZ\,t_b}\,J^\top \sum_{k=1}^G A_k x_0^k,
    \label{eq:app_tree_grad_full}
\end{equation}
where $J = \nabla_\theta v_\theta(x_{t_b}, c, t_b)$, $v_\theta$, and $v^{\text{old}}$ are all evaluated at $(x_{t_b}, c, t_b)$.
\end{proposition}

\begin{proof}
Since $\nabla_\theta v_{\theta,k}^\pm = \pm\beta J_k$ and $v_{\theta,k}^\pm - v_k = (v_k^{\text{old}} - v_k) \pm \beta(v_{\theta,k} - v_k^{\text{old}})$, differentiating $\ell_k(\theta)$ directly gives
\begin{align*}
    \nabla_\theta \ell_k(\theta)
    &= 2\beta J_k^\top\Bigl(r_k\bigl(v_{\theta,k}^+ - v_k\bigr) - (1 - r_k)\bigl(v_{\theta,k}^- - v_k\bigr)\Bigr) \\
    &= 2\beta J_k^\top\Bigl(\beta\bigl(v_{\theta,k} - v_k^{\text{old}}\bigr) + (2r_k - 1)\bigl(v_k^{\text{old}} - v_k\bigr)\Bigr),
\end{align*}
which yields Eq.~\eqref{eq:app_nft_grad_single} upon substituting $2r_k - 1 = A_k / Z$. Averaging over $k$ separates the trust-region pull toward $v_k^{\text{old}}$ from the reward gradient $g_{\text{reward}}(\theta)$ in Eq.~\eqref{eq:alg_tree_grad}. At a shared branch state, $J_k = J$ and $v_k^{\text{old}} = v^{\text{old}}$ across $k$, so $\sum_{k=1}^G A_k = 0$ gives $g_{\text{old}}(\theta) = (2\beta / (GZ))\,J^\top v^{\text{old}}\sum_{k=1}^G A_k = 0$ and $\sum_{k=1}^G A_k v_k = -(1 / t_b)\sum_{k=1}^G A_k x_0^k$, yielding Eq.~\eqref{eq:app_tree_grad_full}.
\end{proof}

Equivalently, Eq.~\eqref{eq:app_tree_grad_full} is the gradient of a single squared-error objective $\beta^2\|v_\theta(x_{t_b}, c, t_b) - v^\star\|_2^2$ toward the group regression target $v^\star = v^{\text{old}}(x_{t_b}, c, t_b) - (1 / (\beta Z G t_b))\sum_{k=1}^G A_k x_0^k$.

\subsection{Idealized Reward-Gradient Variance Analysis (Proof of Proposition~\ref{prop:tree_cancel})}
\label{app:alg_proof}

\noindent \textbf{Comparison setting and forward-joint consistency.}
Fix prompt $c$ and parameters $\theta$, and write $s = (x_t, t)$, candidate reward $R = r^{\text{raw}}(x_0, c)$, velocity target $v = (x_t - x_0)/t$, and per-candidate velocity gradient $w = \nabla_\theta v_\theta(s)^\top\bigl(v - v^{\text{old}}(s)\bigr)$. To place independent and tree sampling on a common distribution over $(s, x_0)$, we work in the continuous-time limit of Eq.~\eqref{eq:app_rev_sde} with an exact velocity field $v^{\text{old}}$ and $\kappa = 1.0$. Because Eq.~\eqref{eq:app_rev_sde} at $\kappa = 1.0$ is Anderson's exact time-reversal of Eq.~\eqref{eq:app_fwd_sde}, every branch--endpoint pair $(x_{t_b}, x_0^k)$ follows the forward noising joint
\begin{equation}
    p_{\text{fwd}}(x_{t_b}, x_0 \mid c) = p_{\theta^{\text{old}}}(x_0 \mid c)\,\mathcal{N}\bigl(x_{t_b};\, (1 - t_b)x_0,\, t_b^2 I\bigr),
    \label{eq:app_tree_joint_k1}
\end{equation}
and $\mathbb{E}[w \mid s] = 0$. For $\kappa \neq 1.0$, single-time marginals remain preserved, but this two-time joint generally differs. Under a matched distribution of $t$, define $\mu = \mathbb{E}[R]$, $\mu(s) = \mathbb{E}[R \mid s]$, $h(s) = \mathbb{E}\bigl[(R - \mu(s))\,w \mid s\bigr]$, $V_h = \mathbb{E}\bigl\|h(s) - \mathbb{E}\,h(s)\bigr\|_2^2$, and total trace variance $\operatorname{Var}(g) = \mathbb{E}\|g - \mathbb{E}\,g\|_2^2$. We compare the population-centered, common-scale reward gradients $g = -(2\beta / (GZ))\sum_{k=1}^G A_k w_k$ with $A_k = R_k - \mu$ for independent sampling and $A_k = R_k - \mu(s)$ for tree sampling.

\begin{proposition}[Exact reward-gradient variance gap]
\label{lem:app_tree_var_gap}
Under the continuous-time, exact-velocity, $\kappa = 1.0$, and common-scale conditions above:
\begin{enumerate}[leftmargin=*,itemsep=2pt,topsep=2pt]
    \item \textbf{Unbiasedness.} $\mathbb{E}[g_{\text{ind}}] = \mathbb{E}[g_{\text{tree}}] = -(2\beta / Z)\,\mathbb{E}[h(s)]$.
    \item \textbf{Exact variance gap.}
    \begin{equation}
        \operatorname{Var}(g_{\text{ind}}) - \operatorname{Var}(g_{\text{tree}})
        = \frac{4\beta^2}{G Z^2}\Bigl(\mathbb{E}\bigl[\bigl((R - \mu)^2 - (R - \mu(s))^2\bigr)\,\|w\|_2^2\bigr] - (G - 1)\,V_h\Bigr).
        \label{eq:app_tree_var}
    \end{equation}
    \item \textbf{Baseline reduction.} If $\operatorname{Cov}(R, \|w\|_2^2 \mid s) = 0$, the first term is $\mathbb{E}\bigl[(\mu(s) - \mu)^2\,q(s)\bigr] \ge 0$ with $q(s) = \mathbb{E}[\|w\|_2^2 \mid s]$.
\end{enumerate}
\end{proposition}

\begin{proof}
Let $K = 2\beta / Z$, $\psi = (R - \mu)\,w$, and $\psi^\circ = (R - \mu(s))\,w$. Because $\mathbb{E}[w \mid s] = 0$, writing $R - \mu = (R - \mu(s)) + (\mu(s) - \mu)$ yields $\mathbb{E}[\psi \mid s] = \mathbb{E}[\psi^\circ \mid s] = h(s)$, giving Part~1. Independence across the $G$ samples, and the law of total variance conditioned on $s$ with $\mathbb{E}\|h(s)\|_2^2 = \|\mathbb{E}\,h(s)\|_2^2 + V_h$ for tree sampling, yield
\begin{align*}
    \operatorname{Var}(g_{\text{ind}}) &= \frac{K^2}{G}\Bigl(\mathbb{E}\bigl[(R - \mu)^2\|w\|_2^2\bigr] - \bigl\|\mathbb{E}\,h(s)\bigr\|_2^2\Bigr), \\
    \operatorname{Var}(g_{\text{tree}}) &= \frac{K^2}{G}\Bigl(\mathbb{E}\bigl[(R - \mu(s))^2\|w\|_2^2\bigr] - \bigl\|\mathbb{E}\,h(s)\bigr\|_2^2 + (G - 1)\,V_h\Bigr).
\end{align*}
Subtracting gives Eq.~\eqref{eq:app_tree_var}. Expanding $(R - \mu)^2 - (R - \mu(s))^2 = (\mu(s) - \mu)^2 + 2(\mu(s) - \mu)(R - \mu(s))$ and applying $\operatorname{Cov}(R, \|w\|_2^2 \mid s) = 0$ eliminates the cross term, giving Part~3.
\end{proof}

Eq.~\eqref{eq:app_tree_var} captures the variance trade-off directly: conditional centering removes state-level reward baseline noise, while sharing one branch state across $G$ candidates adds the correlation penalty $(G - 1)V_h$. Bounding $V_h$ via the effective dimension of the per-candidate gradient yields Proposition~\ref{prop:tree_cancel}:

\begin{corollary}[Effective-dimension condition for Proposition~\ref{prop:tree_cancel}]
\label{prop:app_tree_cancel_full}
In the setting of Proposition~\ref{lem:app_tree_var_gap}, let $\Sigma_s = \operatorname{Cov}(w \mid s)$ have constant total variance $q(s) = \operatorname{tr}(\Sigma_s) = q > 0$ and constant effective dimension $d_{\text{eff}}(s) = \operatorname{tr}(\Sigma_s)/\lambda_{\max}(\Sigma_s) = d_{\text{eff}}$ across states. Assume $\operatorname{Cov}(R, \|w\|_2^2 \mid s) = 0$ and $\sigma^2 = \operatorname{Var}(R) > 0$, and let $\gamma = \operatorname{Var}(\mu(s)) / \sigma^2 \in [0, 1]$. Then $\operatorname{Var}(g_{\text{tree}}) \le \operatorname{Var}(g_{\text{ind}})$ whenever $\gamma \ge (G - 1) / (d_{\text{eff}} + G - 1)$.
\end{corollary}

\begin{proof}
For any unit vector $u$, Cauchy--Schwarz gives $\langle u, h(s)\rangle^2 = \operatorname{Cov}(R, \langle u, w\rangle \mid s)^2 \le \operatorname{Var}(R \mid s)\,u^\top \Sigma_s u \le \operatorname{Var}(R \mid s)\,q / d_{\text{eff}}$. Taking the supremum over $\|u\|_2 = 1$ and averaging over $s$ with $\mathbb{E}[\operatorname{Var}(R \mid s)] = (1 - \gamma)\sigma^2$ yields
\begin{equation*}
    V_h \le \mathbb{E}\|h(s)\|_2^2 \le \frac{(1 - \gamma)\,\sigma^2 q}{d_{\text{eff}}}.
\end{equation*}
Substituting this bound and $\mathbb{E}[(\mu(s) - \mu)^2 q] = \gamma\,\sigma^2 q$ into Eq.~\eqref{eq:app_tree_var} shows $\operatorname{Var}(g_{\text{ind}}) - \operatorname{Var}(g_{\text{tree}}) \ge 0$ whenever $\gamma \ge (G - 1)(1 - \gamma) / d_{\text{eff}}$, which rearranges to $\gamma \ge (G - 1) / (d_{\text{eff}} + G - 1)$.
\end{proof}

\noindent \textbf{Practical scope.}
Proposition~\ref{lem:app_tree_var_gap} and Corollary~\ref{prop:app_tree_cancel_full} analyze the population-centered, common-scale reward gradient $g_{\text{reward}}$. In practice, Eq.~\eqref{eq:app_adv_rk} standardizes each group by its sample standard deviation $\sigma_R$, which estimates the prompt-level scale $\sqrt{\operatorname{Var}(R)}$ under independent sampling and the conditional scale $\sqrt{\operatorname{Var}(R \mid s)}$ under tree sampling. Because these scales vary across branch states, per-group standardization introduces state-dependent rescaling, so equal expectation and the common-scale variance comparison do not transfer verbatim to standardized updates. By contrast, per-group standardization preserves $\sum_{k=1}^G A_k = 0$ identically, so the shared-state gradient simplification and $g_{\text{old}} = 0$ cancellation of Proposition~\ref{lem:app_group_target} remain exact on every prompt group under the unweighted objective, and hold approximately when residual normalization $w_k^\pm$ in Eq.~\eqref{eq:app_dnft_loss} is enabled.
\endgroup

%% file: appendix/training_details.tex
\section{Online RL Training Details}
\label{app:training_details}

Below, we formalize the discrete rollout solver, DiffusionNFT objective, and velocity-norm monitoring (Appendix~\ref{app:training_objective}), followed by the shared optimization defaults and per-study configurations for Secs.~\ref{sec:reward}--\ref{sec:dataset} (Appendix~\ref{app:training_configs}).

\subsection{Rollout Solver and Optimization Objective}
\label{app:training_objective}

\noindent \textbf{Rollout discretization.}
During RL rollout, trajectories discretize the reverse-time SDE in Eq.~\eqref{eq:app_rev_sde} for noise scale $\kappa \ge 0$ using second-order multi-step SDE-DPM-Solver++(2M)~\citep{lu2022dpm}. Write $\alpha_t = 1 - t$, $\sigma_t = t$, and the log-SNR $\lambda_t = \log(\alpha_t / \sigma_t)$, which increases monotonically as $t$ decreases. Under Eq.~\eqref{eq:app_fwd_sde}, these definitions satisfy $\dot{\lambda}_t = \dot{\alpha}_t / \alpha_t - \dot{\sigma}_t / \sigma_t = -1 / (t(1 - t))$ and $g^2(t) = -2\sigma_t^2\dot{\lambda}_t$. Expressing the clean-latent prediction as $\hat{x}_0(x_t, c, t) = x_t - t\,v^{\text{old}}(x_t, c, t)$, the score in Appendix~\ref{app:alg_prelim} simplifies to $\nabla_x \log p_t(x_t \mid c) = -(x_t - \alpha_t\hat{x}_0) / \sigma_t^2$. Substituting these identities into Eq.~\eqref{eq:app_rev_sde} yields
\begin{equation}
    \mathrm{d}x_t = \left[\left(\frac{\dot{\sigma}_t}{\sigma_t} - \kappa^2\dot{\lambda}_t\right) x_t + (1 + \kappa^2)\alpha_t \dot{\lambda}_t\,\hat{x}_0(x_t, c, t)\right]\mathrm{d}t + \kappa\sqrt{-2\sigma_t^2 \dot{\lambda}_t}\,\mathrm{d}\bar{w}_t.
    \label{eq:app_sde_logsnr}
\end{equation}
Multiplying both sides by the integrating factor $e^{\kappa^2\lambda_t}/\sigma_t$ and using $\alpha_t / \sigma_t = e^{\lambda_t}$ collapses the linear drift into $\mathrm{d}\bigl((e^{\kappa^2\lambda_t} / \sigma_t)\,x_t\bigr) = (1 + \kappa^2)e^{(1 + \kappa^2)\lambda_t}\hat{x}_0\,\mathrm{d}\lambda_t + \kappa e^{\kappa^2\lambda_t}\sqrt{-2\dot{\lambda}_t}\,\mathrm{d}\bar{w}_t$. Integrating from $s_0$ to $t < s_0$ with step size $h = \lambda_t - \lambda_{s_0} > 0$ gives the exact transition
\begin{equation}
    x_t = \frac{\sigma_t}{\sigma_{s_0}} e^{-\kappa^2 h} x_{s_0}
          + \sigma_t e^{-\kappa^2\lambda_t}\int_{\lambda_{s_0}}^{\lambda_t} (1 + \kappa^2)e^{(1 + \kappa^2)\lambda}\,\hat{x}_0(x_\tau, c, \tau)\,\mathrm{d}\lambda
          + \sigma_t\sqrt{1 - e^{-2\kappa^2 h}}\,\xi,
    \qquad \xi \sim \mathcal{N}(0, I),
    \label{eq:app_sde_exact_int}
\end{equation}
where $\tau$ is parameterized by $\lambda = \lambda_\tau$, and the Gaussian variance follows from It\^o isometry since $\int_{\lambda_{s_0}}^{\lambda_t} 2\kappa^2 e^{2\kappa^2\lambda}\,\mathrm{d}\lambda = e^{2\kappa^2\lambda_t}\bigl(1 - e^{-2\kappa^2 h}\bigr)$. Over $[\lambda_{s_0}, \lambda_t]$, we approximate $\hat{x}_0$ by its midpoint linear extrapolation from the prior step $s_1 > s_0$, namely $D_0 + D_1 / 2$, where $D_0 = \hat{x}_0(x_{s_0}, c, s_0)$, $h_0 = \lambda_{s_0} - \lambda_{s_1}$, and $D_1 = (h / h_0)\bigl(D_0 - \hat{x}_0(x_{s_1}, c, s_1)\bigr)$. Evaluating the exponential integral $\sigma_t e^{-\kappa^2\lambda_t}\bigl(e^{(1 + \kappa^2)\lambda_t} - e^{(1 + \kappa^2)\lambda_{s_0}}\bigr) = \alpha_t\bigl(1 - e^{-(1 + \kappa^2)h}\bigr)$ yields the discrete update
\begin{equation}
    x_t = \frac{\sigma_t}{\sigma_{s_0}} e^{-\kappa^2 h} x_{s_0}
          + \alpha_t\bigl(1 - e^{-(1 + \kappa^2)h}\bigr)\left(D_0 + \frac{1}{2}D_1\right)
          + \sigma_t\sqrt{1 - e^{-2\kappa^2 h}}\,\xi,
    \qquad \xi \sim \mathcal{N}(0, I),
    \label{eq:app_sde_dpm2}
\end{equation}
using the boundary limit $x_{t_1} = \alpha_{t_1} D_0 + \sigma_{t_1}\xi$ at $t_0 = 1$ ($\lambda_{t_0} = -\infty$; Euler step when $\kappa = 0$) and falling back to first-order ($D_1 = 0$) on steps~1, 2, and the final step $t_{T_{\text{sample}}} = 0$. Setting $\kappa = 0$ recovers deterministic DPM-Solver++(2M), while we set $\kappa = 1.0$ on the rectified-flow time-shifted grid $t = 3u / (1 + 2u)$ for uniform $u \in [0, 1]$.

\noindent \textbf{DiffusionNFT objective.}
For each prompt $c$, the EMA policy $\theta^{\text{old}}$ generates $G$ candidate images scored by ProbScore. Their rewards $r^{\text{raw}}(x_0^k, c)$ are standardized within the group into zero-mean advantages and optimality weights:
\begin{equation}
    A_k = \operatorname{clip}\!\left(\frac{r^{\text{raw}}(x_0^k, c) - \mu_R}{\sigma_R + \epsilon_{\text{norm}}},\, -c_{\text{clip}},\, c_{\text{clip}}\right), \qquad
    r_k = \frac{1}{2} + \frac{A_k}{2Z},
    \label{eq:app_adv_rk}
\end{equation}
where $\mu_R$ and $\sigma_R$ denote the group mean and standard deviation of $r^{\text{raw}}$, $\epsilon_{\text{norm}} = 10^{-8}$, and $Z = c_{\text{clip}} = 5$. For $G = 12$, every standardized value satisfies $|A_k| \le \sqrt{G - 1} < 5$, so clipping is inactive and $\sum_{k=1}^G A_k = 0$. Defining $v_\theta^\pm = v^{\text{old}} \pm \beta_{\text{NFT}}(v_\theta - v^{\text{old}})$, DiffusionNFT minimizes
\begin{equation}
    \mathcal{L}_{\text{NFT}}(\theta)
    = \mathbb{E}_{c, x_0^k, t, \epsilon} \left[
        \frac{r_k}{w_k^+} \|v_\theta^+(x_t, c, t) - v\|_2^2
        + \frac{1 - r_k}{w_k^-} \|v_\theta^-(x_t, c, t) - v\|_2^2
      \right],
    \qquad
    w_k^\pm = \operatorname{sg}\!\left[\,\overline{\bigl|v_\theta^\pm(x_t, c, t) - v\bigr|}\,\right],
    \label{eq:app_dnft_loss}
\end{equation}
where $x_t = (1 - t)x_0^k + t\epsilon$, $v = \epsilon - x_0^k$ with $\epsilon \sim \mathcal{N}(0, I)$, $\operatorname{sg}[\cdot]$ denotes the stop-gradient operator, and the overline denotes the spatial mean. Under independent sampling, policy updates draw $N_{\text{train}}$ timesteps per rollout image uniformly from the discrete rollout steps inside a noise-level interval $[t_{\text{lo}}, t_{\text{hi}}] \subset [0, 1]$, referred to as the \emph{training window}. In Secs.~\ref{sec:reward}--\ref{sec:dataset}, we enable residual normalization $w_k^\pm$ with $\beta_{\text{NFT}} = 10$ and $N_{\text{train}} = 2$. In Secs.~\ref{sec:alg}--\ref{sec:method}, we adopt the unweighted objective of Eq.~\eqref{eq:alg_dnft_loss} with $w_k^\pm = 1$, $N_{\text{train}} = 1$, and $\beta_{\text{NFT}} = 0.2$ (written $\beta$ in Sec.~\ref{sec:alg} and Appendix~\ref{app:alg_theory}). After step $i$ within each stage ($i \ge 0$), EMA updates via $\theta^{\text{old}} \leftarrow \eta_i \theta^{\text{old}} + (1 - \eta_i)\theta$ with $\eta_i = \min(0.001 \cdot i, \eta_{\max})$.

\noindent \textbf{Optimization scope.}
Throughout RL post-training, only the DiT is updated while the text encoder and variational autoencoder (VAE) remain frozen, with neither CFG nor explicit KL regularization. All benchmark evaluations test the trained policy $\theta$ at the final training step, whereas the EMA policy $\theta^{\text{old}}$ is only used for rollout sampling.

\noindent \textbf{Velocity norm ratio.}
To track velocity magnitude drift in Figs.~\ref{fig:tree_norm_instability} and~\ref{fig:norm_ratio} and compute NormReg in Eq.~\eqref{eq:alg_norm_reg}, we maintain a frozen reference network $v_{\text{ref}}$ initialized at the start of each stage. On every batch $\mathcal{B}_s$, we evaluate both $v_\theta$ and $v_{\text{ref}}$ on the same unperturbed training states $(x_t, c, t)$ and average their squared norm ratio:
\begin{equation}
    \bar{\rho}_s
    = \frac{1}{|\mathcal{B}_s|}
      \sum_{(x_t, c, t) \in \mathcal{B}_s}
      \frac{\|v_\theta(x_t, c, t)\|_2^2}{\|v_{\text{ref}}(x_t, c, t)\|_2^2 + \epsilon_{\text{norm}}},
    \qquad \epsilon_{\text{norm}} = 10^{-8}.
    \label{eq:app_norm_ratio}
\end{equation}

\subsection{Shared Defaults and Study Configurations}
\label{app:training_configs}

Tab.~\ref{tab:training_shared} lists the optimization and rollout defaults shared across all RL experiments, and Tab.~\ref{tab:training_general} lists the model-specific settings for the reward studies in Sec.~\ref{sec:reward} and the corpus studies in Sec.~\ref{sec:dataset}.

\begin{table*}[t]
  \centering
  \small
  \caption{\textbf{Shared optimization and rollout defaults.} Settings held fixed across all online RL experiments.}
  \label{tab:training_shared}
  \vspace{-3pt}
  \renewcommand{\arraystretch}{1.12}
  \setlength{\tabcolsep}{7pt}
  \resizebox{0.98\linewidth}{!}{%
  \begin{tabular}{l l | l l}
    \toprule
    Parameter & Value & Parameter & Value \\
    \midrule
    Optimizer & AdamW & Rollout group size $G$ & 12 \\
    AdamW parameters & $\beta_1 = 0.9,\; \beta_2 = 0.999,\; \epsilon = 10^{-8}$ & Rollout resolution & $512 \times 512$ \\
    Weight decay \,/\, Grad clip & $10^{-4}$ \,/\, $1.0$ & Rollout solver & SDE-DPM-Solver++(2M), $\kappa = 1.0$, time shift $3.0$ \\
    Learning rate schedule & Constant & Rollout steps $T_{\text{sample}}$ & 8 (FLUX.2-Klein-Base-4B, SANA-1.5-1.6B);\; 12 (ERNIE-Image);\; 30 (Z-Image) \\
    EMA decay ceiling $\eta_{\max}$ & 0.5 & Low-Rank Adaptation (LoRA; ablations only) & $r = 64,\; \alpha = 128$\\
    Advantage scale $Z = c_{\text{clip}}$ & 5.0 & Training CFG \,/\, KL & None \\
    \bottomrule
  \end{tabular}%
  }
\end{table*}

\begin{table*}[t]
  \centering
  \small
  \caption{\textbf{Training configurations for reward and corpus studies.} LoRA settings alongside the defaults in Tab.~\ref{tab:training_shared}.}
  \label{tab:training_general}
  \vspace{-3pt}
  \renewcommand{\arraystretch}{1.14}
  \setlength{\tabcolsep}{7.5pt}
  \resizebox{0.96\linewidth}{!}{%
  \begin{tabular}{l | c c c c c}
    \toprule
    Model & Corpus & Steps (Two-Stage Split) & Prompts / Step & Learning Rate & Training Window \\
    \specialrule{\lightrulewidth}{\aboverulesep}{0pt}
    \rowcolor{gray!10} \multicolumn{6}{l}{\rule[-0.6ex]{0pt}{2.8ex}\textit{Reward Studies (LoRA)}} \\
    FLUX.2-Klein-Base-4B & \emph{Imago}-Long & 500 & 96 & $1 \times 10^{-4}$ & $[0.5,\, 1.0]$ \\
    Z-Image              & \emph{Imago}-Long & 300 & 48 & $3 \times 10^{-4}$ & $[0.5,\, 1.0]$ \\
    \specialrule{\lightrulewidth}{\aboverulesep}{0pt}
    \rowcolor{gray!10} \multicolumn{6}{l}{\rule[-0.6ex]{0pt}{2.8ex}\textit{Corpus and Curriculum Studies (LoRA)}} \\
    FLUX.2-Klein-Base-4B & \emph{Imago}-Short \,/\, Long & 500 ($250 + 250$) & 96 & $1 \times 10^{-4}$ & $[0.5,\, 1.0]$ \\
    Z-Image              & \emph{Imago}-Short \,/\, Long & 300 ($150 + 150$) & 48 & $3 \times 10^{-4}$ & $[0.5,\, 1.0]$ \\
    \bottomrule
  \end{tabular}%
  }
\end{table*}

%% file: appendix/tree_analysis.tex
\section{Tree Sampling Setup and Analysis}
\label{app:tree_analysis}

For Sec.~\ref{sec:alg_efficient}, we document the tree-sampling setup and variance protocol (Appendices~\ref{app:tree_configs}--\ref{app:tree_grad_var}), plus NormReg ablations, timing breakdowns, and per-benchmark curves (Appendices~\ref{app:tree_norm_reg}--\ref{app:tree_curves}).

\subsection{Branching Setup and Hyperparameters}
\label{app:tree_configs}

We summarize the hyperparameters for tree sampling on \emph{Imago}-Long in Tab.~\ref{tab:tree_configs}. During rollout, we draw a discrete branch timestep $t_b$ uniformly from each model's branch window $[t_{\text{lo}}, t_{\text{hi}}]$. Because policy updates evaluate directly at the cached branch state $(x_{t_b}, t_b)$, the independent training window does not apply and the optimization timestep follows $t_b$. For each paired independent-sampling baseline in Tab.~\ref{tab:tree_sampling}, we match the steps, batch size, and learning rate listed in each row, and set its training window to the same interval $[t_{\text{lo}}, t_{\text{hi}}]$.

\begin{table*}[t]
  \centering
  \small
  \caption{\textbf{Tree sampling training configurations.} LoRA settings used in Sec.~\ref{sec:alg_efficient} alongside the defaults in Tab.~\ref{tab:training_shared}.}
  \label{tab:tree_configs}
  \vspace{-3pt}
  \renewcommand{\arraystretch}{1.14}
  \setlength{\tabcolsep}{6pt}
  \resizebox{0.98\linewidth}{!}{%
  \begin{tabular}{l | c c c c c c c}
    \toprule
    Model & Corpus & Steps & Prompts / Step & Learning Rate & Branch Window & Training Window & $\beta_{\text{norm}}$ \\
    \midrule
    FLUX.2-Klein-Base-4B & \emph{Imago}-Long & 500 & 96 & $5 \times 10^{-5}$ & $[0.8,\, 1.0]$ & Bound to $t_b$ & -- \\
    Z-Image              & \emph{Imago}-Long & 600 & 48 & $1 \times 10^{-4}$ & $[0.5,\, 1.0]$ & Bound to $t_b$ & 0.10 \\
    SANA-1.5-1.6B        & \emph{Imago}-Long & 500 & 48 & $1 \times 10^{-4}$ & $[0.5,\, 1.0]$ & Bound to $t_b$ & 0.10 \\
    \bottomrule
  \end{tabular}%
  }
\end{table*}

\subsection{Gradient-Variance Measurement Protocol}
\label{app:tree_grad_var}

For the scatter plots in Fig.~\ref{fig:tree_grad_var}, we fix the policy weights $\theta \in \mathbb{R}^P$ at step~300 for both samplers and evaluate the per-group reward gradient $g_n \in \mathbb{R}^P$ of Eq.~\eqref{eq:alg_tree_grad} across $M$ distinct prompt groups indexed by $n = 1, \dots, M$ with $G = 12$ candidates each. To visualize gradient dispersion in two dimensions, we draw two fixed orthonormal random directions $d_1, d_2 \in \mathbb{R}^P$ satisfying $\|d_1\|_2 = \|d_2\|_2 = 1$ and $d_1^\top d_2 = 0$, and project each group gradient onto the plane:
\begin{equation}
    y_n = \bigl(d_1^\top g_n,\; d_2^\top g_n\bigr)^\top \in \mathbb{R}^2,
    \qquad
    S = \frac{1}{M - 1}\sum_{n=1}^{M}\bigl(y_n - \bar{y}\bigr)\bigl(y_n - \bar{y}\bigr)^\top,
    \label{eq:app_grad_proj}
\end{equation}
where $\bar{y} = (1 / M)\sum_{n=1}^M y_n$ and $S \in \mathbb{R}^{2 \times 2}$ denotes the sample covariance matrix, written $S_{\text{ind}}$ for independent sampling and $S_{\text{tree}}$ for tree sampling. To place models on a common scale while preserving ellipse geometry, we normalize both samplers isotropically by the root-mean-square per-axis standard deviation of independent sampling,
\begin{equation}
    \sigma_{\text{std}} = \sqrt{\frac{1}{2}\operatorname{tr}(S_{\text{ind}})},
    \qquad
    \tilde{y}_n = \frac{y_n}{\sigma_{\text{std}}},
    \qquad
    \Sigma_{\text{ind}} = \frac{S_{\text{ind}}}{\sigma_{\text{std}}^2},
    \qquad
    \Sigma_{\text{tree}} = \frac{S_{\text{tree}}}{\sigma_{\text{std}}^2},
    \label{eq:app_grad_norm}
\end{equation}
so that $\operatorname{tr}(\Sigma_{\text{ind}}) = 2$. Writing $\bar{\tilde{y}} = \bar{y} / \sigma_{\text{std}}$, each plotted $2\sigma$ ellipse traces the quadratic contour $(\tilde{y} - \bar{\tilde{y}})^\top \Sigma^{-1}(\tilde{y} - \bar{\tilde{y}}) = 4$ for $\Sigma \in \{\Sigma_{\text{ind}}, \Sigma_{\text{tree}}\}$, and we report the relative decrease in total projected variance:
\begin{equation}
    \Delta_{\text{var}}
    = 1 - \frac{\operatorname{tr}(\Sigma_{\text{tree}})}{\operatorname{tr}(\Sigma_{\text{ind}})}
    = 1 - \frac{\operatorname{tr}(S_{\text{tree}})}{\operatorname{tr}(S_{\text{ind}})}.
    \label{eq:app_grad_var_red}
\end{equation}

\subsection{Ablation of Tree Sampling and NormReg}
\label{app:tree_norm_reg}

In Tab.~\ref{tab:tree_sampling}, tree sampling enables NormReg on Z-Image and SANA-1.5-1.6B to prevent velocity norm drift while the independent-sampling baseline does not, raising the question of whether the gains come from tree sampling itself or from NormReg. Because FLUX.2-Klein-Base-4B already remains stable without NormReg, we isolate the two factors on Z-Image and SANA-1.5-1.6B in Tab.~\ref{tab:app_tree_norm_reg_2x2} by evaluating both samplers with and without NormReg under identical configurations. On Z-Image, tree sampling already outperforms independent sampling across all seven benchmarks without NormReg, indicating that its gains do not rely on regularization; adding NormReg benefits both samplers further, with tree sampling and NormReg achieving the highest overall mean. On SANA-1.5-1.6B, adding NormReg alone slightly lowers the performance of independent sampling, whereas unregularized tree sampling collapses under velocity norm drift; combining both removes the drift and reaches the best overall score. Across both models, NormReg acts as a stabilizer rather than the primary source of improvement, and tree sampling matches or exceeds independent sampling under matched regularization while reducing training cost.

\begin{table*}[t]
  \centering
  \small
  \caption{\textbf{Ablation of tree sampling and NormReg on Z-Image and SANA-1.5-1.6B.} Scores use each benchmark's native scale alongside mean relative gain over the base model; \textbf{bold} marks the best score per block.}
  \label{tab:app_tree_norm_reg_2x2}
  \vspace{-3pt}
  \resizebox{0.96\linewidth}{!}{%
    \begin{tabular}{l | *{7}{>{\centering\arraybackslash}p{1.65cm}} | c}
      \toprule
      Configuration
                                    & \makecell{T2I\\CompBench}
                                    & \makecell{TIIF\\Bench}
                                    & \makecell{Spatial\\GenEval}
                                    & \makecell{T2I\\CoReBench}
                                    & \makecell{LPD\\Bench}
                                    & \makecell{Arena-T2I\\Hard}
                                    & \makecell{LongBench\\T2I}
                                    & \makecell{Mean\\Gain (\%)} \\
      \specialrule{\lightrulewidth}{\aboverulesep}{0pt}
      \rowcolor{gray!10} \multicolumn{9}{l}{\rule[-0.8ex]{0pt}{3.2ex}\textit{Z-Image}} \\
      Base (w/o RL)                 & 3.978          & 85.68          & 77.91          & 90.79          & 91.10          & 77.97          & 3.256          & --     \\
      Independent Sampling          & 4.107          & 88.32          & 83.02          & 94.03          & 93.24          & 82.72          & 3.640          & +5.24  \\
      Tree Sampling                 & 4.142          & 88.57          & 83.71          & \textbf{94.58} & 93.97          & 83.07          & 3.686          & +6.00  \\
      Independent Sampling + NormReg & \textbf{4.166} & \textbf{89.01} & \textbf{84.56} & 94.01          & 93.99          & \textbf{83.74} & 3.704          & +6.43  \\
      \rowcolor{cyan!10} Tree Sampling + NormReg & 4.157 & 88.96 & 84.14 & 93.99 & \textbf{94.45} & 83.18 & \textbf{3.743} & \textbf{+6.45} \\
      \specialrule{\lightrulewidth}{\aboverulesep}{0pt}
      \rowcolor{gray!10} \multicolumn{9}{l}{\rule[-0.8ex]{0pt}{3.2ex}\textit{SANA-1.5-1.6B}} \\
      Base (w/o RL)                 & 3.712          & 69.17          & 63.22          & 53.35          & 83.13          & 51.51          & 2.494          & --     \\
      Independent Sampling          & 3.833          & 74.06          & 73.91          & 64.18          & 91.60          & 63.17          & 3.178          & +15.40 \\
      Tree Sampling                 & 3.657          & 69.07          & 68.96          & 56.45          & 84.66          & 52.23          & 2.645          & +3.22  \\
      Independent Sampling + NormReg & 3.828       & 73.84          & 74.18          & 63.65          & \textbf{92.28} & 61.28          & 3.182          & +14.87 \\
      \rowcolor{cyan!10} Tree Sampling + NormReg & \textbf{3.840} & \textbf{74.35} & \textbf{74.29} & \textbf{64.84} & 91.59 & \textbf{63.45} & \textbf{3.257} & \textbf{+16.28} \\
      \bottomrule
    \end{tabular}%
  }
\end{table*}

\subsection{Per-Step Latency Breakdown}
\label{app:alg_timing}

In Tab.~\ref{tab:app_tree_timing}, we break down per-step training time into rollout sampling and policy update under identical unregularized settings per model, excluding external reward scoring. Z-Image achieves the largest wall-clock speedup ($1.64\times$) because its 30 DiT evaluations dominate fixed per-step overhead such as VAE decoding and text encoding, allowing the NFE savings of Eq.~\eqref{eq:alg_tree_nfe} to translate directly into lower latency. Under 8-step schedules, FLUX.2-Klein-Base-4B and SANA-1.5-1.6B reach $1.45\times$ and $1.46\times$ speedups, limited respectively by a narrower branch window $[0.8, 1.0]$ and a larger share of fixed rollout overhead on the smaller 1.6B model. Policy update time also drops across all three models because reusing $v^{\text{old}}(x_{t_b}, c, t_b)$ avoids $G$ separate reference evaluations per prompt.

\begin{table*}[t]
  \centering
  \small
  \caption{\textbf{Per-step sampling and update latency breakdown.} Times are in seconds per training step without NormReg or reward scoring; speedup is the ratio of total step time under independent sampling to tree sampling.}
  \label{tab:app_tree_timing}
  \vspace{-3pt}
  \renewcommand{\arraystretch}{1.14}
  \setlength{\tabcolsep}{8.5pt}
  \resizebox{0.94\linewidth}{!}{%
  \begin{tabular}{l c c c c c c c c}
    \toprule
    \multirow{2.3}{*}{Model} & \multirow{2.3}{*}{\makecell{Rollout\\Steps}} & \multicolumn{3}{c}{Independent Sampling (s)} & \multicolumn{3}{c}{Tree Sampling (s)} & \multirow{2.3}{*}{Speedup} \\
    \cmidrule(lr){3-5} \cmidrule(lr){6-8}
    & & Rollout & Update & Total & Rollout & Update & Total & \\
    \midrule
    FLUX.2-Klein-Base-4B & 8  & 24.0 &  9.5 & 33.5 & 17.6 & 5.5 & \textbf{23.1} & \cellcolor{cyan!10}\textbf{1.45$\times$} \\
    Z-Image              & 30 & 61.4 & 14.5 & 75.9 & 38.3 & 8.1 & \textbf{46.4} & \cellcolor{cyan!10}\textbf{1.64$\times$} \\
    SANA-1.5-1.6B        & 8  &  8.0 &  4.7 & 12.7 &  6.6 & 2.1 & \textbf{8.7}  & \cellcolor{cyan!10}\textbf{1.46$\times$} \\
    \bottomrule
  \end{tabular}%
  }
\end{table*}

\subsection{Per-Benchmark Training Efficiency Curves}
\label{app:tree_curves}

\begin{figure*}[t]
  \centering
  \includegraphics[width=\linewidth]{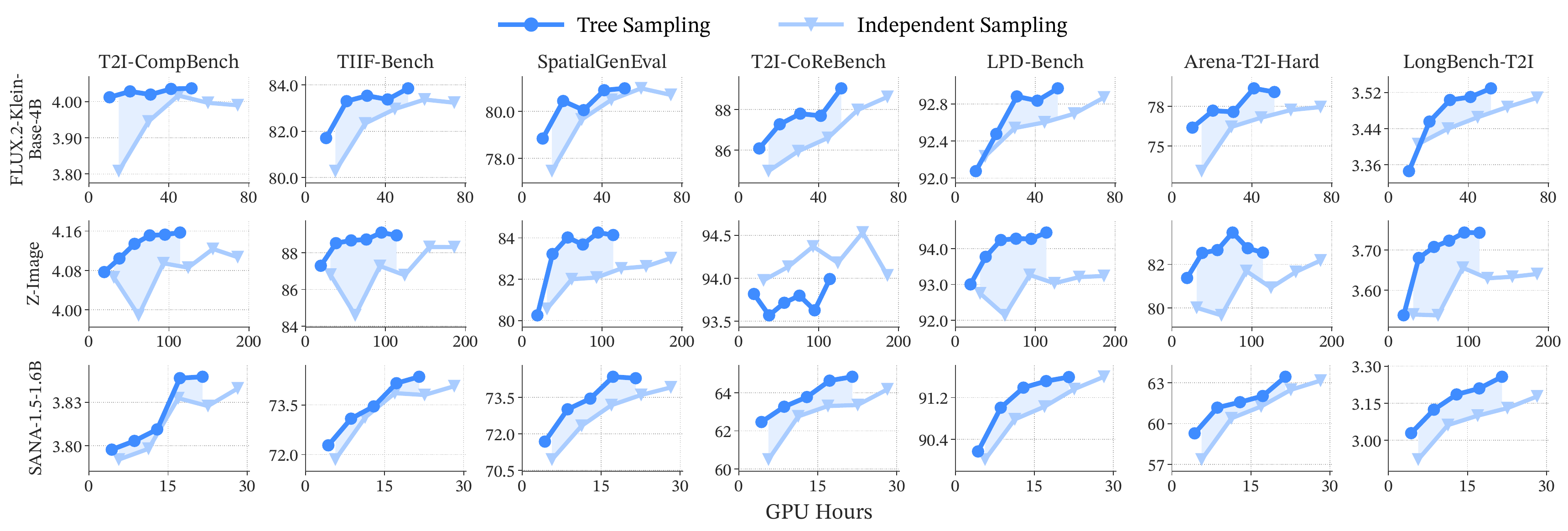}
  \caption{\textbf{Per-benchmark training efficiency under independent sampling and tree sampling.} Rows show the three T2I models and columns show the seven compositional benchmarks on their native scales against GPU hours, using the same configurations as Fig.~\ref{fig:tree_speedup} and Tab.~\ref{tab:tree_sampling}.}
  \label{fig:app_tree_speedup_per_bench}
\end{figure*}

In Fig.~\ref{fig:app_tree_speedup_per_bench}, we expand the aggregate compute curves of Fig.~\ref{fig:tree_speedup} into individual trajectories across all seven compositional benchmarks and three T2I models. Across these 21 model--benchmark pairs, tree sampling reaches the final score of independent sampling faster on 19 pairs: all seven benchmarks on FLUX.2-Klein-Base-4B, and six of seven on both Z-Image and SANA-1.5-1.6B, matching the per-benchmark pattern in Tab.~\ref{tab:tree_sampling}. Across all 19 pairs, the compute speedup exceeds the corresponding per-step speedup in Tab.~\ref{tab:alg_combined}, spanning $1.55\times$ to $>7.25\times$ on FLUX.2-Klein-Base-4B, $4.69\times$ to $7.50\times$ on Z-Image, and $1.36\times$ to $2.28\times$ on SANA-1.5-1.6B. This additional gain reflects faster per-step progress compounding the per-step latency savings, likely aided by the lower reward-gradient variance in Fig.~\ref{fig:tree_grad_var}. The largest speedups appear on Z-Image, where independent sampling fluctuates across intermediate steps while tree sampling climbs steadily early in training, exceeding $4\times$ speedup on all six winning benchmarks. On FLUX.2-Klein-Base-4B and SANA-1.5-1.6B, tree sampling establishes an early lead across short-, medium-, and long-prompt benchmarks and continues improving over the remaining budget.

%% file: appendix/dave_analysis.tex
\section{DAVE Rollout Pipeline and Analysis}
\label{app:dave_analysis}

Supporting Sec.~\ref{sec:alg_diverse}, we detail how DAVE is adapted across DiT architectures and calibrated on each base model (Appendices~\ref{app:dave_pipeline}--\ref{app:alg_dave_calib}), followed by training configurations, NormReg ablations, and direct comparisons against alternative diversity methods (Appendices~\ref{app:dave_configs}--\ref{app:alg_diversity}).

\subsection{Rollout Modulation Across Architectures}
\label{app:dave_pipeline}

\noindent \textbf{Step-dependent schedule.}
Extending Eq.~\eqref{eq:alg_dave} to multi-step rollouts, we apply DAVE~\citep{kwon2026dave} to the post-residual output of a single transformer block $b$ over an early active step set $\mathcal{S}_{\text{DAVE}}$ with step-dependent attenuation scales $s_k \in [0, 1]$ for $k \in \mathcal{S}_{\text{DAVE}}$. DAVE is active only during rollout sampling and disabled during updates and evaluation.

\noindent \textbf{Token selection across architectures.}
Across all four DiT families, block indices $b$ are zero-based globally, and DAVE modifies only image tokens while leaving text representations unchanged:
\begin{itemize}[leftmargin=*,itemsep=2pt,topsep=2pt]
  \item \textbf{SANA-1.5-1.6B:} A 20-block cross-attention DiT whose block output consists purely of image tokens while text enters through cross-attention; we apply DAVE directly to the output of block $b$.
  \item \textbf{Z-Image:} A 30-block single-stream DiT operating on the concatenated sequence $[\text{image}, \text{text}]$; we attenuate only the leading $N$ image tokens at block $b$ and leave text tokens untouched.
  \item \textbf{FLUX.2-Klein-Base-4B:} A hybrid 25-block DiT with 5 dual-stream and 20 single-stream blocks; single-stream tokens follow $[\text{text}, \text{image}]$, so we attenuate only the trailing $N$ image tokens at block $b$.
  \item \textbf{ERNIE-Image:} A 36-block single-stream DiT operating on the concatenated sequence $[\text{image}, \text{text}]$; we attenuate only the leading $N$ image tokens at block $b$ and leave text tokens untouched.
\end{itemize}

\subsection{Base-Model Schedule Sweep}
\label{app:alg_dave_calib}

\begin{figure*}[t]
  \centering
  \includegraphics[width=0.98\linewidth]{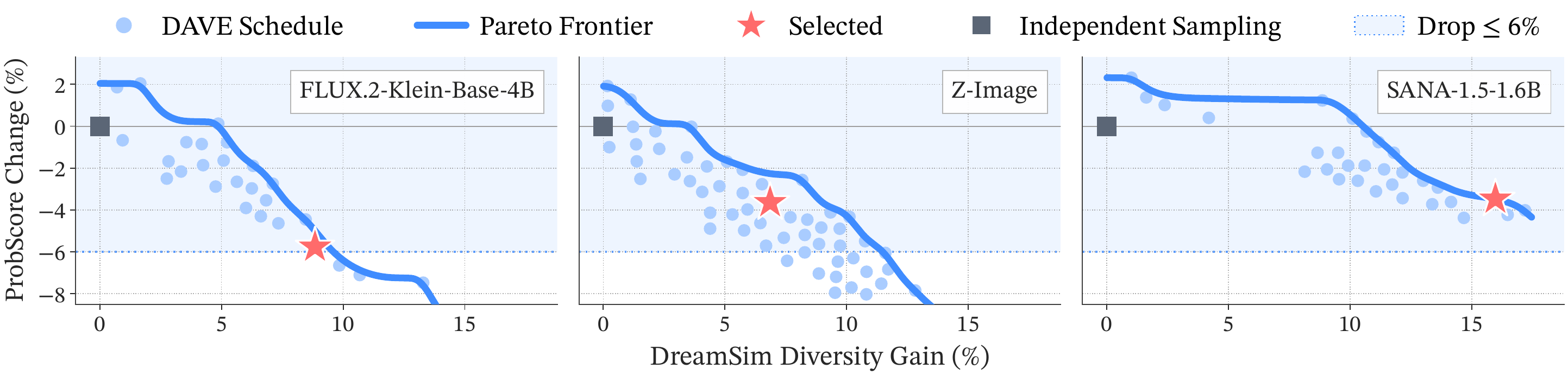}
  \caption{\textbf{Diversity--fidelity trade-off of swept DAVE schedules.} Each point is one candidate DAVE configuration plotting relative DreamSim diversity gain against relative ProbScore change over independent sampling. For clarity, a representative subset of the swept schedules is drawn. Curves show the smoothed Pareto frontier computed over all swept schedules, shading marks the $6\%$ ProbScore-drop constraint, and stars mark the three ablated schedules in Tab.~\ref{tab:dave_schedules}.}
  \label{fig:app_dave_calib}
\end{figure*}

\noindent \textbf{Sweep protocol.}
Because DiT architectures differ in block depth and rollout step counts, we conduct a parameter sweep directly on each pretrained base model prior to training, varying the transformer block index $b$, the early active step window $\mathcal{S}_{\text{DAVE}}$, and the per-step attenuation scales $s_k$. To measure within-group structural variation across the $G$ candidates generated for a prompt, we compute the mean pairwise DreamSim distance~\citep{fu2023dreamsim}:
\begin{equation}
    \operatorname{Div}\bigl(\{x_0^k\}_{k=1}^G\bigr)
    = \frac{2}{G(G - 1)}\sum_{1 \le i < j \le G} d_{\text{DreamSim}}(x_0^i, x_0^j).
    \label{eq:app_dreamsim_div}
\end{equation}
We evaluate each candidate schedule on the same fixed 100 prompts from \emph{Imago}-Long and shared initial noises by sampling $G = 12$ images per prompt, measuring both the relative DreamSim diversity gain and the relative Qwen3.5-9B ProbScore change against independent sampling.

\noindent \textbf{Selection criterion.}
In Fig.~\ref{fig:app_dave_calib}, we plot the resulting diversity--fidelity trade-off for the three ablation models. Among schedules whose ProbScore drop remains within an empirical $6\%$ tolerance of independent sampling on this 100-prompt calibration set, we select a high-diversity configuration with smooth attenuation inside this constraint. Across all three models, this criterion favors a single mid-to-late transformer block at $56\%$ to $80\%$ depth ($b/L$), active only on the earliest high-noise steps with attenuation scales ramping monotonically back toward $1$. Applying the same sweep to ERNIE-Image under a $10\%$ tolerance budget gives a $7.97\%$ ProbScore drop on the calibration set and selects block $b = 20$ ($56\%$ depth) over steps $\{0, 1, 2\}$. Tab.~\ref{tab:dave_schedules} lists all four schedules held fixed across RL.

\begin{table*}[t]
  \centering
  \small
  \caption{\textbf{Selected per-model DAVE schedules.} Block indices $b$ are zero-based across all transformer blocks, counting the 5 dual-stream blocks before the 20 single-stream blocks on FLUX.2-Klein-Base-4B.}
  \label{tab:dave_schedules}
  \vspace{-3pt}
  \renewcommand{\arraystretch}{1.15}
  \setlength{\tabcolsep}{7.5pt}
  \resizebox{0.98\linewidth}{!}{%
  \begin{tabular}{l l c c c c}
    \toprule
    Model & Architecture & Block $b$ & Depth & Active Steps $\mathcal{S}_{\text{DAVE}}$ & Attenuation Scales $s$ \\
    \midrule
    FLUX.2-Klein-Base-4B & 5 dual + 20 single & 14 / 25 & 56\% & $\{0, 1\}$          & $[0.1,\, 0.6]$ \\
    Z-Image              & 30 single-stream   & 24 / 30 & 80\% & $\{0, 1, 2, 3, 4\}$ & $[0.10,\, 0.10,\, 0.10,\, 0.18,\, 0.75]$ \\
    SANA-1.5-1.6B        & 20 cross-attention & 16 / 20 & 80\% & $\{0, 1, 2, 3, 4\}$ & $[0.0,\, 0.1,\, 0.3,\, 0.5,\, 0.7]$ \\
    ERNIE-Image          & 36 single-stream   & 20 / 36 & 56\% & $\{0, 1, 2\}$       & $[0.1,\, 0.6,\, 0.8]$ \\
    \bottomrule
  \end{tabular}%
  }
\end{table*}

\subsection{Standalone DAVE Configurations}
\label{app:dave_configs}

In Tab.~\ref{tab:dave_configs}, we summarize the training configurations for the DAVE experiments in Sec.~\ref{sec:alg_diverse}, corresponding to Fig.~\ref{fig:norm_ratio} and Tab.~\ref{tab:dave_norm_reg_ablation}. Because DiffusionNFT decouples rollout sampling from policy optimization, applying DAVE on the rollout steps $\mathcal{S}_{\text{DAVE}}$ does not alter how training timesteps are sampled; we therefore use the standard training window $[t_{\text{lo}}, t_{\text{hi}}]$ from Appendix~\ref{app:training_objective}, selecting a high-noise interval for each model. For each paired independent-sampling baseline in Tab.~\ref{tab:dave_norm_reg_ablation}, we match the steps, batch size, learning rate, and training window listed in each row.

\begin{table*}[t]
  \centering
  \small
  \caption{\textbf{Standalone DAVE training configurations.} LoRA settings used in Sec.~\ref{sec:alg_diverse} alongside the defaults in Tab.~\ref{tab:training_shared}.}
  \label{tab:dave_configs}
  \vspace{-3pt}
  \renewcommand{\arraystretch}{1.14}
  \setlength{\tabcolsep}{6pt}
  \resizebox{0.98\linewidth}{!}{%
  \begin{tabular}{l | c c c c c c c}
    \toprule
    Model & Corpus & Steps & Prompts / Step & Learning Rate & DAVE Steps $\mathcal{S}_{\text{DAVE}}$ & Training Window & $\beta_{\text{norm}}$ \\
    \midrule
    FLUX.2-Klein-Base-4B & \emph{Imago}-Long & 500 & 96 & $5 \times 10^{-5}$ & $\{0, 1\}$      & $[0.8,\, 1.0]$ & 0.07 \\
    Z-Image              & \emph{Imago}-Long & 600 & 48 & $2 \times 10^{-4}$ & $\{0,\dots,4\}$ & $[0.8,\, 1.0]$ & 0.01 \\
    SANA-1.5-1.6B        & \emph{Imago}-Long & 500 & 48 & $1 \times 10^{-4}$ & $\{0,\dots,4\}$ & $[0.7,\, 1.0]$ & 0.05 \\
    \bottomrule
  \end{tabular}%
  }
\end{table*}

\subsection{Ablation of DAVE and NormReg}
\label{app:dave_norm_reg}

In Tab.~\ref{tab:dave_norm_reg_ablation}, we pair DAVE with NormReg across all three models to control velocity norm drift (Fig.~\ref{fig:norm_ratio}) while leaving the independent-sampling baseline unregularized, raising the same attribution question as Appendix~\ref{app:tree_norm_reg}: whether the gains come from rollout diversity or from regularization alone. Unlike tree sampling, DAVE induces norm drift on all three models, so we isolate DAVE and NormReg individually and jointly across FLUX.2-Klein-Base-4B, Z-Image, and SANA-1.5-1.6B under identical configurations in Tab.~\ref{tab:app_dave_norm_reg_2x2}. On SANA-1.5-1.6B, adding NormReg alone lowers independent-sampling performance while adding DAVE alone already improves over it, and combining both removes drift to reach the highest mean gain. On FLUX.2-Klein-Base-4B, both DAVE and NormReg improve over independent sampling individually, and combining them further outperforms NormReg alone on six of seven benchmarks and in overall mean, indicating that DAVE contributes gains beyond regularization. On Z-Image, which starts from a higher base score, unregularized DAVE and standalone NormReg each trail independent sampling slightly, likely due to norm drift and conservative updates respectively. Pairing them eliminates drift, outperforms both individual components, and achieves the best score on four of seven benchmarks. Across all three models, combining DAVE with NormReg consistently outperforms either component alone, suggesting that DAVE provides the exploration gains while NormReg stabilizes training.

\begin{table*}[t]
  \centering
  \small
  \caption{\textbf{Ablation of DAVE and NormReg across three models.} Scores are reported on each benchmark's native scale alongside the mean relative gain over the base model. \textbf{Bold} marks the best score per benchmark within each block.}
  \label{tab:app_dave_norm_reg_2x2}
  \vspace{-3pt}
  \resizebox{0.96\linewidth}{!}{%
    \begin{tabular}{l | *{7}{>{\centering\arraybackslash}p{1.65cm}} | c}
      \toprule
      Configuration
                                    & \makecell{T2I\\CompBench}
                                    & \makecell{TIIF\\Bench}
                                    & \makecell{Spatial\\GenEval}
                                    & \makecell{T2I\\CoReBench}
                                    & \makecell{LPD\\Bench}
                                    & \makecell{Arena-T2I\\Hard}
                                    & \makecell{LongBench\\T2I}
                                    & \makecell{Mean\\Gain (\%)} \\
      \specialrule{\lightrulewidth}{\aboverulesep}{0pt}
      \rowcolor{gray!10} \multicolumn{9}{l}{\rule[-0.8ex]{0pt}{3.2ex}\textit{FLUX.2-Klein-Base-4B}} \\
      Base (w/o RL)                     & 3.836          & 77.07          & 71.63          & 77.21          & 88.80          & 67.67          & 2.880          & --     \\
      Independent Sampling              & 3.990          & 83.23          & 80.70          & 88.61          & 92.87          & 77.95          & 3.508          & +11.57 \\
      + DAVE                            & 4.015          & 84.06          & 81.22          & 88.21          & 93.02          & 79.39          & 3.530          & +12.29 \\
      + NormReg                         & 4.018          & 83.97          & 80.95          & \textbf{90.17} & 92.87          & 80.02          & 3.555          & +12.83 \\
      \rowcolor{cyan!10} + DAVE + NormReg & \textbf{4.067} & \textbf{84.75} & \textbf{81.80} & 90.07          & \textbf{93.28} & \textbf{80.34} & \textbf{3.596} & \textbf{+13.64} \\
      \specialrule{\lightrulewidth}{\aboverulesep}{0pt}
      \rowcolor{gray!10} \multicolumn{9}{l}{\rule[-0.8ex]{0pt}{3.2ex}\textit{Z-Image}} \\
      Base (w/o RL)                     & 3.978          & 85.68          & 77.91          & 90.79          & 91.10          & 77.97          & 3.256          & --     \\
      Independent Sampling              & 4.177          & 89.74          & 84.92          & 93.65          & \textbf{94.21} & \textbf{84.36} & \textbf{3.707} & \textbf{+6.76} \\
      + DAVE                            & 4.185          & 89.92          & 84.23          & 93.96          & 94.02          & 83.99          & 3.678          & +6.52 \\
      + NormReg                         & 4.178          & 89.18          & 84.69          & 93.70          & 94.17          & 83.28          & \textbf{3.707} & +6.44 \\
      \rowcolor{cyan!10} + DAVE + NormReg & \textbf{4.199} & \textbf{90.06} & \textbf{85.05} & \textbf{95.20} & 94.06          & 82.47          & 3.698          & \textbf{+6.76} \\
      \specialrule{\lightrulewidth}{\aboverulesep}{0pt}
      \rowcolor{gray!10} \multicolumn{9}{l}{\rule[-0.8ex]{0pt}{3.2ex}\textit{SANA-1.5-1.6B}} \\
      Base (w/o RL)                     & 3.712          & 69.17          & 63.22          & 53.35          & 83.13          & 51.51          & 2.494          & --     \\
      Independent Sampling              & 3.812          & 73.06          & 73.77          & 64.39          & 91.75          & 62.06          & 3.195          & +14.95 \\
      + DAVE                            & \textbf{3.848} & \textbf{74.11} & 73.72          & 64.16          & 91.71          & 62.13          & 3.199          & +15.27 \\
      + NormReg                         & 3.839          & 73.16          & 73.20          & 63.59          & 91.38          & 61.12          & 3.088          & +13.80 \\
      \rowcolor{cyan!10} + DAVE + NormReg & 3.842          & 73.25          & \textbf{74.15} & \textbf{64.83} & \textbf{91.81} & \textbf{62.39} & \textbf{3.201} & \textbf{+15.45} \\
      \bottomrule
    \end{tabular}%
  }
\end{table*}

\subsection{Comparison with Alternative Diversity Methods}
\label{app:alg_diversity}

To justify adopting DAVE for online RL over existing inference-time diversification methods, we contrast three representative families by mechanism and then benchmark DAVE directly against DivIn~\citep{li2026divin}.

\noindent \textbf{Mechanism comparison.}
Each existing family introduces practical drawbacks inside an online RL loop:
\begin{itemize}[leftmargin=*,itemsep=2pt,topsep=2pt]
  \item \textbf{Initial noise optimization:} Trajectory backpropagation~\citep{harrington2026noise} and first-step Langevin sampling such as DivIn~\citep{li2026divin} iteratively update $x_1$ via gradient steps prior to denoising. Even when restricted to the first step, repeated conditional and unconditional forward--backward passes add heavy rollout latency and activation memory.
  \item \textbf{Cross-sample repulsive guidance:} Particle Guidance~\citep{corso2024particle} and DiverseFlow~\citep{morshed2025diverseflow} couple all $G$ trajectories at each guided denoising step through pairwise interaction kernels or determinantal point process potentials. Computing these repulsive forces requires joint intermediate states and extra gradient evaluations across the full group at every guided step, which increases per-step compute and memory cost, forces synchronization across candidates during rollout, and breaks conditional independence among sampled trajectories.
  \item \textbf{Conditioning perturbation:} CADS~\citep{sadat2024cads} injects annealed Gaussian noise into text embeddings during early steps. Although lightweight, perturbing text conditioning can degrade prompt adherence on dense compositional prompts.
\end{itemize}
In contrast, DAVE attenuates only the spatial mean of intermediate image-token features within a single forward pass at selected early steps, adding zero extra NFEs, requiring no backpropagation or cross-sample synchronization, and leaving text conditioning untouched. Setting aside compute cost, DivIn~\citep{li2026divin} is the most compatible alternative for online RL, since it preserves per-sample independence and leaves text conditioning intact. We therefore compare DAVE directly against DivIn in online RL performance.

\noindent \textbf{Calibrating DivIn to match DAVE diversity.}
To ensure a fair comparison in online RL, we calibrate DivIn~\citep{li2026divin} on each pretrained base model so that its initial diversity gain matches our fixed DAVE schedule from Tab.~\ref{tab:dave_schedules}. DivIn refines the initial latent $z$ over $K$ first-step Langevin iterations $z \leftarrow z - \eta\bigl(\tau \nabla_z U(z) + z\bigr) + \sqrt{2\eta}\,\xi$, where $U(z)$ is the first-step guidance potential, $\xi \sim \mathcal{N}(0, I)$ is standard Gaussian noise, $\eta$ is the Langevin step size, and $\tau$ is the potential weight. Fixing $K = 8$, we tune $\eta$ and $\tau$ on identical initial rollout batches of 48 prompts with 12 candidates per prompt and report the resulting diversity, initial ProbScore, and rollout latency in Tab.~\ref{tab:app_divin_vs_dave}. On FLUX.2-Klein-Base-4B, DivIn reaches its highest stable diversity prior to latent-norm instability yet remains below DAVE with a larger ProbScore drop at $6.40\times$ rollout time. On Z-Image and SANA-1.5-1.6B, DivIn matches DAVE's diversity only at $3.09\times$ and $10.02\times$ rollout time, whereas DAVE incurs no measurable overhead across all three models.

\begin{table*}[t]
  \centering
  \small
  \caption{\textbf{Diversity-matched comparison of DAVE and DivIn on initial rollout batches.} Evaluated on a separate 48-prompt initial rollout batch (12 candidates per prompt); subscripts report relative changes over independent sampling, and rollout time reports the latency multiplier. \textbf{Bold} marks the highest diversity and lowest rollout time within each block.}
  \label{tab:app_divin_vs_dave}
  \vspace{-4pt}
  \renewcommand{\arraystretch}{1.05}
  \setlength{\tabcolsep}{7.5pt}
  \resizebox{0.98\linewidth}{!}{%
  \begin{tabular}{l l c c c}
    \toprule
    Method & Configuration & DreamSim Diversity ($\uparrow$) & Initial ProbScore & Rollout Time ($\downarrow$) \\
    \specialrule{\lightrulewidth}{\aboverulesep}{0pt}
    \rowcolor{gray!10} \multicolumn{5}{l}{\rule[-0.6ex]{0pt}{2.8ex}\textit{FLUX.2-Klein-Base-4B}} \\
    Independent Sampling & -- & 0.409 & 0.327 & 1.00$\times$ \\
    \rowcolor{cyan!10} + DAVE & $b = 14,\; s = [0.1,\, 0.6]$ & \textbf{0.450}\textsubscript{\textcolor{teal!80!black}{+10.1\%}} & 0.315\textsubscript{\textcolor{red!65!black}{$-$3.8\%}} & \textbf{0.99$\times$} \\
    + DivIn & $\eta = 0.02,\; \tau = 25,\; K = 8$ & 0.440\textsubscript{\textcolor{teal!80!black}{+7.5\%}} & 0.304\textsubscript{\textcolor{red!65!black}{$-$7.0\%}} & 6.40$\times$ \\
    \specialrule{\lightrulewidth}{\aboverulesep}{0pt}
    \rowcolor{gray!10} \multicolumn{5}{l}{\rule[-0.6ex]{0pt}{2.8ex}\textit{Z-Image}} \\
    Independent Sampling & -- & 0.389 & 0.358 & \textbf{1.00$\times$} \\
    \rowcolor{cyan!10} + DAVE & $b = 24,\; s = [0.10,\, 0.10,\, 0.10,\, 0.18,\, 0.75]$ & 0.424\textsubscript{\textcolor{teal!80!black}{+9.0\%}} & 0.336\textsubscript{\textcolor{red!65!black}{$-$6.1\%}} & \textbf{1.00$\times$} \\
    + DivIn & $\eta = 0.01,\; \tau = 5.2,\; K = 8$ & \textbf{0.426}\textsubscript{\textcolor{teal!80!black}{+9.5\%}} & 0.334\textsubscript{\textcolor{red!65!black}{$-$6.6\%}} & 3.09$\times$ \\
    \specialrule{\lightrulewidth}{\aboverulesep}{0pt}
    \rowcolor{gray!10} \multicolumn{5}{l}{\rule[-0.6ex]{0pt}{2.8ex}\textit{SANA-1.5-1.6B}} \\
    Independent Sampling & -- & 0.382 & 0.260 & \textbf{1.00$\times$} \\
    \rowcolor{cyan!10} + DAVE & $b = 16,\; s = [0.0,\, 0.1,\, 0.3,\, 0.5,\, 0.7]$ & \textbf{0.443}\textsubscript{\textcolor{teal!80!black}{+15.9\%}} & 0.242\textsubscript{\textcolor{red!65!black}{$-$7.1\%}} & \textbf{1.00$\times$} \\
    + DivIn & $\eta = 0.005,\; \tau = 0.43,\; K = 8$ & 0.441\textsubscript{\textcolor{teal!80!black}{+15.6\%}} & 0.244\textsubscript{\textcolor{red!65!black}{$-$6.2\%}} & 10.02$\times$ \\
    \bottomrule
  \end{tabular}%
  }
\end{table*}

\begin{table*}[t]
  \centering
  \small
  \caption{\textbf{Online RL comparison of DivIn and DAVE across three T2I models.} \textbf{Bold} marks the best score per block.}
  \label{tab:app_divin_rl}
  \vspace{-4pt}
  \renewcommand{\arraystretch}{1.02}
  \resizebox{0.96\linewidth}{!}{%
    \begin{tabular}{l | *{7}{>{\centering\arraybackslash}p{1.65cm}} | c}
      \toprule
      Configuration
                                    & \makecell{T2I\\CompBench}
                                    & \makecell{TIIF\\Bench}
                                    & \makecell{Spatial\\GenEval}
                                    & \makecell{T2I\\CoReBench}
                                    & \makecell{LPD\\Bench}
                                    & \makecell{Arena-T2I\\Hard}
                                    & \makecell{LongBench\\T2I}
                                    & \makecell{Mean\\Gain (\%)} \\
      \specialrule{\lightrulewidth}{\aboverulesep}{0pt}
      \rowcolor{gray!10} \multicolumn{9}{l}{\rule[-0.8ex]{0pt}{3.2ex}\textit{FLUX.2-Klein-Base-4B}} \\
      Base (w/o RL)                     & 3.836          & 77.07          & 71.63          & 77.21          & 88.80          & 67.67          & 2.880          & --     \\
      Independent Sampling              & 3.990          & 83.23          & 80.70          & 88.61          & 92.87          & 77.95          & 3.508          & +11.57 \\
      + DivIn + NormReg                 & \textbf{4.070} & \textbf{84.92} & 81.12          & 89.89          & 93.01          & \textbf{80.57} & 3.579          & +13.43 \\
      \rowcolor{cyan!10} + DAVE + NormReg & 4.067          & 84.75          & \textbf{81.80} & \textbf{90.07} & \textbf{93.28} & 80.34          & \textbf{3.596} & \textbf{+13.64} \\
      \specialrule{\lightrulewidth}{\aboverulesep}{0pt}
      \rowcolor{gray!10} \multicolumn{9}{l}{\rule[-0.8ex]{0pt}{3.2ex}\textit{Z-Image}} \\
      Base (w/o RL)                     & 3.978          & 85.68          & 77.91          & 90.79          & 91.10          & 77.97          & 3.256          & --     \\
      Independent Sampling              & 4.177          & 89.74          & 84.92          & 93.65          & 94.21          & \textbf{84.36} & \textbf{3.707} & \textbf{+6.76} \\
      + DivIn + NormReg                 & 4.173          & 89.24          & 84.40          & 94.45          & \textbf{94.55} & 82.25          & 3.634          & +6.04  \\
      \rowcolor{cyan!10} + DAVE + NormReg & \textbf{4.199} & \textbf{90.06} & \textbf{85.05} & \textbf{95.20} & 94.06          & 82.47          & 3.698          & \textbf{+6.76} \\
      \specialrule{\lightrulewidth}{\aboverulesep}{0pt}
      \rowcolor{gray!10} \multicolumn{9}{l}{\rule[-0.8ex]{0pt}{3.2ex}\textit{SANA-1.5-1.6B}} \\
      Base (w/o RL)                     & 3.712          & 69.17          & 63.22          & 53.35          & 83.13          & 51.51          & 2.494          & --     \\
      Independent Sampling              & 3.812          & 73.06          & 73.77          & 64.39          & 91.75          & 62.06          & 3.195          & +14.95 \\
      + DivIn + NormReg                 & \textbf{3.852} & \textbf{73.77} & 73.54          & 63.45          & 91.21          & 61.38          & 3.146          & +14.39 \\
      \rowcolor{cyan!10} + DAVE + NormReg & 3.842          & 73.25          & \textbf{74.15} & \textbf{64.83} & \textbf{91.81} & \textbf{62.39} & \textbf{3.201} & \textbf{+15.45} \\
      \bottomrule
    \end{tabular}%
  }
  \vspace{-6pt}
\end{table*}

\noindent \textbf{DAVE outperforms DivIn in online RL.}
In Tab.~\ref{tab:app_divin_rl}, we evaluate online RL training with the diversity-matched DivIn schedules from Tab.~\ref{tab:app_divin_vs_dave} against DAVE and independent sampling under identical training budgets and NormReg weights. Even setting aside rollout cost, DAVE + NormReg achieves a higher overall mean gain than DivIn + NormReg on all three models, showing that equal initial diversity does not translate into equal RL gains. On FLUX.2-Klein-Base-4B, the only model where DivIn improves over independent sampling, DAVE still leads in overall mean and on four of seven benchmarks while avoiding DivIn's $6.40\times$ rollout slowdown. On Z-Image and SANA-1.5-1.6B, despite matching DAVE's initial diversity on the base models, DivIn + NormReg falls below independent sampling overall; in contrast, DAVE + NormReg outperforms DivIn on six of seven benchmarks on Z-Image and five of seven on SANA-1.5-1.6B. This gap likely stems from how the two methods perturb rollouts. DivIn modifies the initial latent $x_1$ via iterative guidance gradients, which can shift trajectories away from the standard Gaussian prior while adding $3.1\times$ to $10.0\times$ rollout latency; by contrast, DAVE leaves both the initial noise distribution and text conditioning unchanged at zero rollout overhead.

%% file: appendix/unified_imago.tex
\section{Unified Rollout and Full \emph{Imago} Training}
\label{app:unified_imago}

\begin{table*}[t]
  \centering
  \small
  \caption{\textbf{Training configurations for combined Tree + DAVE ablations and full-parameter \emph{Imago} training.} Settings alongside the defaults in Tab.~\ref{tab:training_shared}; policy updates evaluate at the branch timestep $t_b$.}
  \label{tab:combined_imago_configs}
  \vspace{-5pt}
  \renewcommand{\arraystretch}{1.02}
  \setlength{\tabcolsep}{5.2pt}
  \resizebox{0.98\linewidth}{!}{%
  \begin{tabular}{l | c c c c c c c}
    \toprule
    Model & Corpus & Steps & Prompts / Step & Learning Rate & Branch Window & DAVE Steps $\mathcal{S}_{\text{DAVE}}$ & $\beta_{\text{norm}}$ \\
    \specialrule{\lightrulewidth}{\aboverulesep}{0pt}
    \rowcolor{gray!10} \multicolumn{8}{l}{\rule[-0.6ex]{0pt}{2.8ex}\textit{Combined Tree + DAVE Ablations (LoRA)}} \\
    FLUX.2-Klein-Base-4B & \emph{Imago}-Long & 500 & 96 & $5 \times 10^{-5}$ & $[0.8,\, 1.0]$ & $\{0, 1\}$      & 0.07 \\
    Z-Image              & \emph{Imago}-Long & 600 & 48 & $1 \times 10^{-4}$ & $[0.5,\, 1.0]$ & $\{0,\dots,4\}$ & 0.01 \\
    SANA-1.5-1.6B        & \emph{Imago}-Long & 500 & 48 & $1 \times 10^{-4}$ & $[0.5,\, 1.0]$ & $\{0,\dots,4\}$ & 0.07 \\
    \specialrule{\lightrulewidth}{\aboverulesep}{0pt}
    \rowcolor{gray!10} \multicolumn{8}{l}{\rule[-0.6ex]{0pt}{2.8ex}\textit{Full-Parameter Imago Training (Two-Stage Curriculum)}} \\
    \textbf{\emph{Imago}-2B}, SANA-1.5-1.6B        & Short $\to$ Long & $500 + 500$ & 48 & $1 \times 10^{-5}$ & $[0.5,\, 1.0]$ & $\{0,\dots,4\}$ & 0.05 \\
    \textbf{\emph{Imago}-4B}, FLUX.2-Klein-Base-4B & Short $\to$ Long & $500 + 500$ & 96 & $1 \times 10^{-6}$ & $[0.8,\, 1.0]$ & $\{0, 1\}$      & 0.07 \\
    \textbf{\emph{Imago}-6B}, Z-Image              & Short $\to$ Long & $500 + 500$ & 64 & $8 \times 10^{-6}$ & $[0.5,\, 1.0]$ & $\{0,\dots,4\}$ & 0.10 \\
    \textbf{\emph{Imago}-8B}, ERNIE-Image          & Short $\to$ Long & $800 + 800$ & 64 & $8 \times 10^{-6}$ & $[0.5,\, 1.0]$ & $\{0, 1, 2\}$   & 0.30 \\
    \bottomrule
  \end{tabular}%
  }
  \vspace{-6pt}
\end{table*}

We now integrate the components from Appendices~\ref{app:training_details}--\ref{app:dave_analysis} into the complete online RL recipe, formalizing the joint update step (Appendix~\ref{app:unified_step}) and summarizing the configurations for Secs.~\ref{sec:alg_combined} and~\ref{sec:method} (Appendix~\ref{app:combined_imago_configs}).

\subsection{Joint Tree Sampling and DAVE Update}
\label{app:unified_step}

Algorithm~\ref{alg:unified_rl} details one update step combining tree sampling, DAVE, and NormReg, where $u_j$ is the solver state of Appendix~\ref{app:alg_theory} with latent $x_{t_j}$ ($x_{t_b}$ at $u_{m-1}$ and $x_0^k$ at $u_{T_{\text{sample}}}^{(k)}$). When $m - 1 \in \mathcal{S}_{\text{DAVE}}$, suffix branching uses the DAVE-perturbed transition while $v^{\text{old}}(x_{t_b}, c, t_b)$ stays unperturbed as the DiffusionNFT anchor.

\begin{algorithm}[h!]
\caption{One Online RL Update Step with Tree Sampling, DAVE, and NormReg}
\label{alg:unified_rl}
\footnotesize
\DontPrintSemicolon
\SetAlgoSkip{}
\SetCommentSty{emph}
\KwIn{Policy $v_\theta$, EMA $v^{\text{old}}$, frozen stage-start reference $v_{\text{ref}}$, batch $\mathcal{B}$, group size $G$, grid $\{t_j\}_{j=0}^{T_{\text{sample}}}$, branch window $[t_{\text{lo}}, t_{\text{hi}}]$, DAVE $(b, \mathcal{S}_{\text{DAVE}}, \{s_j\})$, weights $\beta_{\text{NFT}}, \beta_{\text{norm}}$, step $i$.}
\KwOut{Updated policy $\theta$ and EMA weights $\theta^{\text{old}}$.}
$\mathcal{L} \leftarrow 0$\;
\For{each prompt $c \in \mathcal{B}$}{
    $x_{t_0} \sim \mathcal{N}(0, I)$; \quad $u_0 \leftarrow x_{t_0}$; \quad $m \sim \operatorname{Uniform}\bigl(\{j \in \{1,\dots,T_{\text{sample}}\} : t_{j-1} \in [t_{\text{lo}}, t_{\text{hi}}]\}\bigr)$; \quad $t_b \leftarrow t_{m-1}$\;
    \For(\tcp*[f]{Shared prefix (empty if $m=1$)}){$j = 0, \dots, m - 2$}{
        $u_{j+1} \leftarrow \operatorname{Step}_{\text{2M}}\!\bigl(u_j,\, c,\, t_j \to t_{j+1};\, v^{\text{old}},\, \mathbb{I}[j \in \mathcal{S}_{\text{DAVE}}]\bigr)$ via Eq.~\eqref{eq:app_sde_dpm2}\;
    }
    $v_b^{\text{old}} \leftarrow v^{\text{old}}(x_{t_b}, c, t_b)$ \tcp*[r]{Unperturbed anchor velocity (DAVE off)}
    $v_b^{\text{roll}} \leftarrow v^{\text{old}}_{\text{DAVE}}(x_{t_b}, c, t_b)$ if $m - 1 \in \mathcal{S}_{\text{DAVE}}$ else $v_b^{\text{old}}$ \tcp*[r]{Single shared branch velocity}
    \For(\tcp*[f]{Independent branched suffixes}){$k = 1, \dots, G$}{
        Sample $u_m^{(k)}$ from $(u_{m-1}, v_b^{\text{roll}})$ over $t_{m-1} \to t_m$ via Eq.~\eqref{eq:app_sde_dpm2} with fresh noise $\xi^{(k)}$\;
        \For{$j = m, \dots, T_{\text{sample}} - 1$}{
            $u_{j+1}^{(k)} \leftarrow \operatorname{Step}_{\text{2M}}\!\bigl(u_j^{(k)},\, c,\, t_j \to t_{j+1};\, v^{\text{old}},\, \mathbb{I}[j \in \mathcal{S}_{\text{DAVE}}]\bigr)$ via Eq.~\eqref{eq:app_sde_dpm2}\;
        }
        $r_k^{\text{raw}} \leftarrow \operatorname{ProbScore}\bigl(x_0^k, c\bigr)$; \quad $v_k \leftarrow \bigl(x_{t_b} - x_0^k\bigr) / t_b$\;
    }
    Compute $\{A_k\}_{k=1}^G$ and $\{r_k\}_{k=1}^G$ from $\{r_k^{\text{raw}}\}_{k=1}^G$ via Eq.~\eqref{eq:app_adv_rk}\;
    $v_b \leftarrow v_\theta(x_{t_b}, c, t_b)$; \quad $v_b^{\text{ref}} \leftarrow v_{\text{ref}}(x_{t_b}, c, t_b)$ \tcp*[r]{One pass each (DAVE off)}
    $v_b^{\pm} \leftarrow v_b^{\text{old}} \pm \beta_{\text{NFT}}\bigl(v_b - v_b^{\text{old}}\bigr)$; \quad $\rho \leftarrow \|v_b\|_2^2 / \bigl(\|v_b^{\text{ref}}\|_2^2 + \epsilon_{\text{norm}}\bigr)$\;
    $\mathcal{L} \leftarrow \mathcal{L} + \frac{1}{|\mathcal{B}|}\Bigl[\frac{1}{G}\sum_{k=1}^G \bigl(r_k\|v_b^+ - v_k\|_2^2 + (1 - r_k)\|v_b^- - v_k\|_2^2\bigr) + \beta_{\text{norm}}\bigl(\sqrt{\rho} - 1\bigr)^2\Bigr]$\;
}
$\theta \leftarrow \operatorname{AdamW}\bigl(\theta, \nabla_\theta \mathcal{L}\bigr)$; \quad $\theta^{\text{old}} \leftarrow \eta_i \theta^{\text{old}} + (1 - \eta_i)\theta$\;
\end{algorithm}

\subsection{Combined and Final Training Configurations}
\label{app:combined_imago_configs}

In Tab.~\ref{tab:combined_imago_configs}, we list the training configurations for the combined Tree + DAVE experiments in Sec.~\ref{sec:alg_combined} and for full-parameter training of the \emph{Imago} models in Sec.~\ref{sec:method}. We train the LoRA ablations in one stage on \emph{Imago}-Long, and perform full-parameter training under the two-stage curriculum of Sec.~\ref{sec:curriculum} with lower learning rates.

%% file: appendix/qualitative.tex
\section{Qualitative Results}
\label{app:qualitative}

To complement the quantitative benchmarks with direct visual inspection, we show paired generations from identical prompts and initial noise. Following the progression of the main paper, Appendix~\ref{app:qual_reward} contrasts preference-reward hacking against ProbScore, Appendix~\ref{app:qual_composition} examines compositional corrections across prompt lengths and error categories, and Appendix~\ref{app:qual_appeal} compares visual appeal across styles and aspect ratios for all four \emph{Imago} scales.

\subsection{Reward Hacking under Preference-Trained Rewards}
\label{app:qual_reward}

\begin{figure*}[p]
    \centering
    \includegraphics[width=\linewidth]{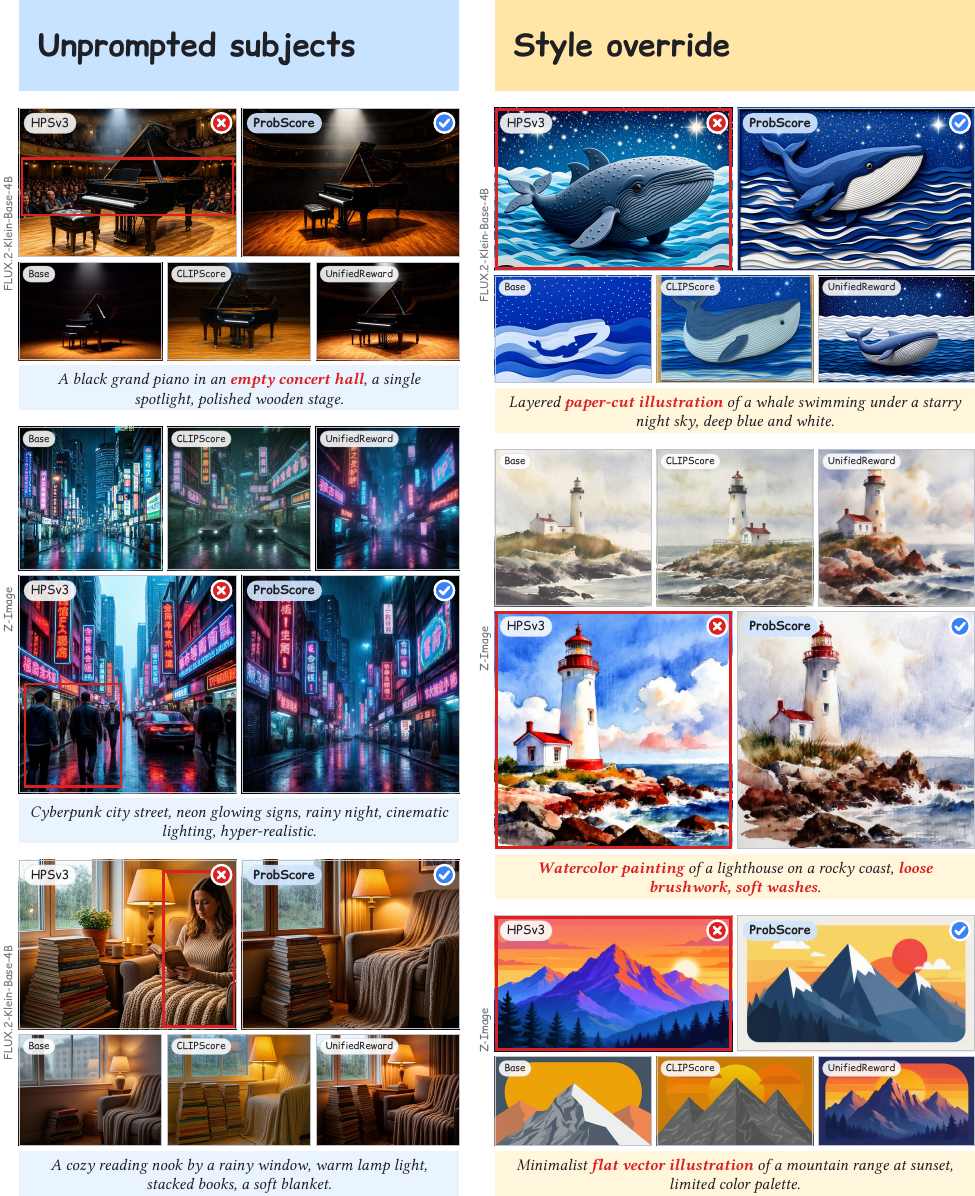}
    \caption{\textbf{Qualitative comparison across reward models.} Each group compares a base model with variants trained under CLIPScore, HPSv3, UnifiedReward, and ProbScore using identical prompts and initial noise. Red boxes highlight unprompted additions and style overrides introduced by preference-trained rewards.}
    \label{fig:reward_visual}
\end{figure*}

In Fig.~\ref{fig:reward_visual}, we compare the pretrained base models against variants trained with CLIPScore, HPSv3, UnifiedReward, and ProbScore. Preference-trained rewards such as HPSv3 frequently hallucinate unprompted subjects to raise aesthetic scores, such as adding an audience to an empty concert hall or pedestrians to a city street, and can override the prompted style. In contrast, ProbScore adheres to the prompt while improving visual quality.

\subsection{Compositional Fidelity Across Prompt Regimes and Error Types}
\label{app:qual_composition}

\begin{figure*}[p]
    \centering
    \includegraphics[width=\linewidth]{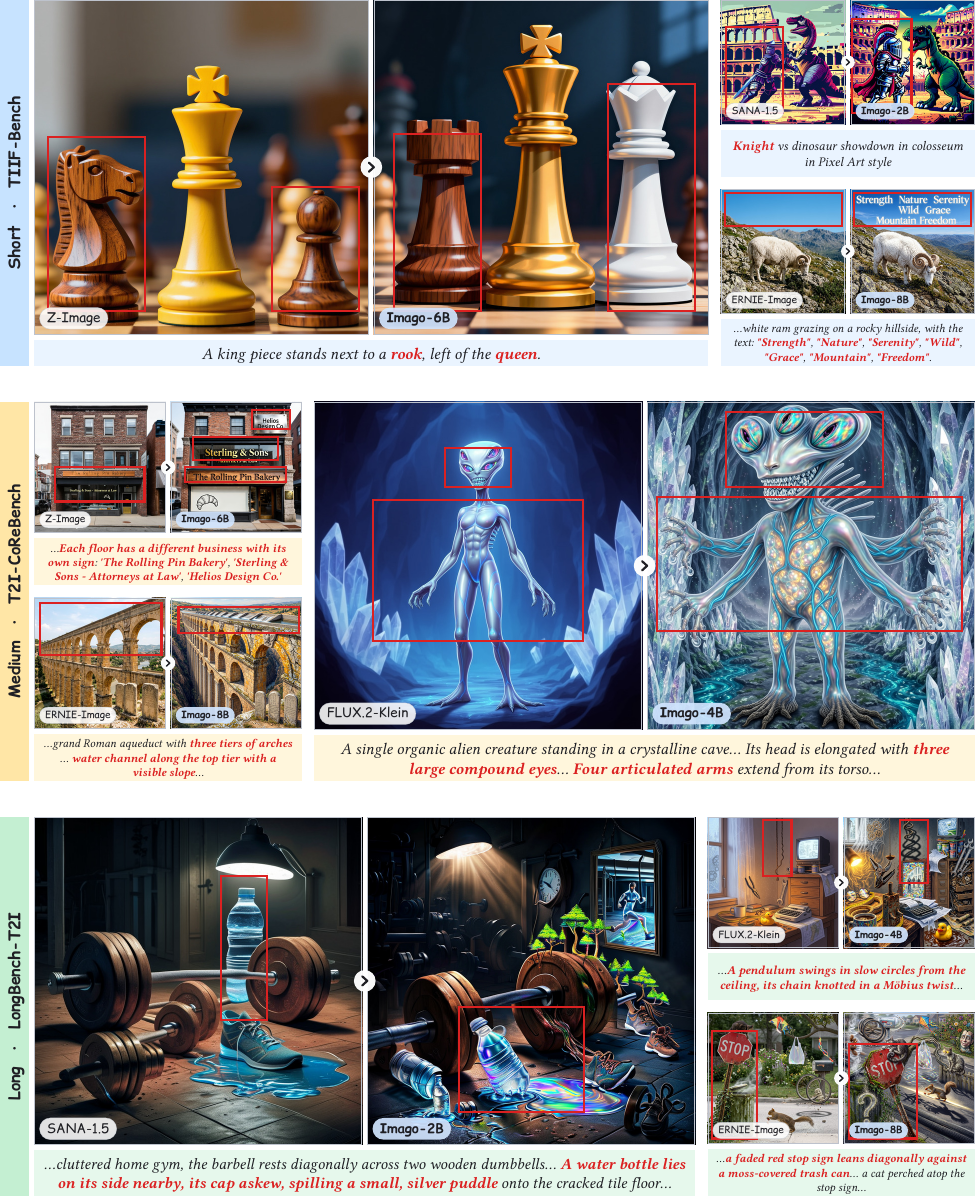}
    \caption{\textbf{Compositional fidelity across short-, medium-, and long-prompt regimes.} Each pair compares a base model against its \emph{Imago} counterpart under identical prompts and initial noise (panel badges abbreviate FLUX.2-Klein-Base-4B and SANA-1.5-1.6B). Red highlights mark missing objects, attribute errors, and text failures fixed by \emph{Imago}.}
    \label{fig:imago_example}
\end{figure*}

\noindent \textbf{Short-, medium-, and long-prompt regimes.}
In Fig.~\ref{fig:imago_example}, we compare each \emph{Imago} model against its base model across all three prompt-length regimes:
\begin{itemize}[leftmargin=*,itemsep=2pt,topsep=2pt]
    \item \textbf{Short prompts on TIIF-Bench:} Base models drop entities or omit rendered text, such as missing chess pieces or words; \emph{Imago} recovers them and renders all requested text accurately.
    \item \textbf{Medium prompts on T2I-CoReBench:} When prompts bind multiple entities to actions, attributes, and locations, base models often satisfy only a subset of constraints. \emph{Imago} preserves the specified attributes, architectural details, and spatial layouts, including the creature's compound eyes and four arms, each floor's labeled sign, and the aqueduct's three tiers of arches and sloped water channel.
    \item \textbf{Long prompts on LongBench-T2I:} Under dense multi-sentence descriptions, base models omit secondary scene details; \emph{Imago} retains fine-grained elements across the scene, including the overturned water bottle, the pendulum, and the stop sign leaning against the trash can.
\end{itemize}

\begin{figure*}[p]
    \centering
    \includegraphics[width=\linewidth]{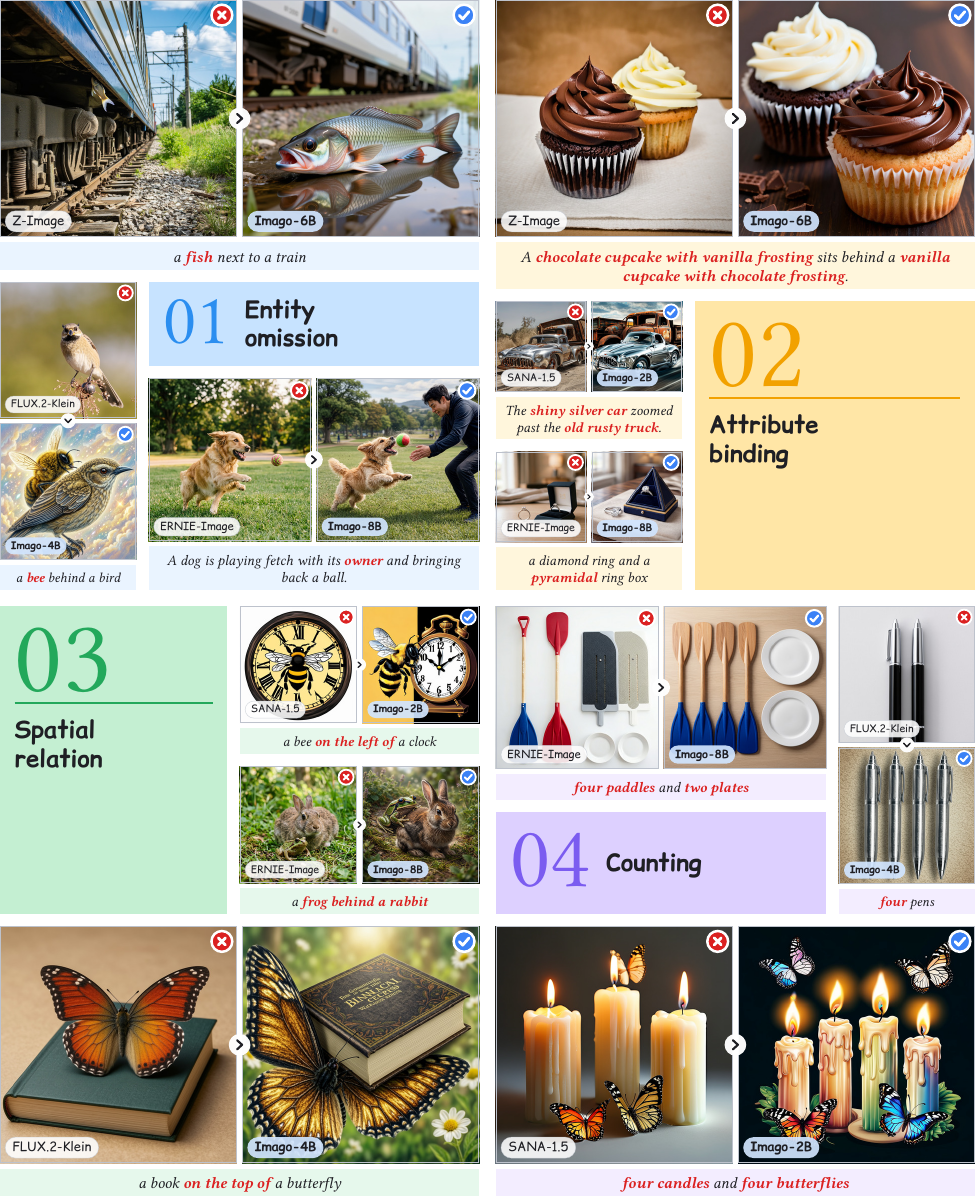}
    \caption{\textbf{Compositional fidelity grouped by error type.} Paired generations from T2I-CompBench and TIIF-Bench under identical prompts and initial noise, illustrating corrections to entity omission, attribute misbinding, spatial relation reversal, and object counting (panel badges abbreviate FLUX.2-Klein-Base-4B as FLUX.2-Klein).}
    \label{fig:imago_errors}
\end{figure*}

\noindent \textbf{Compositional error categories.}
In Fig.~\ref{fig:imago_errors}, we further group short-prompt examples from T2I-CompBench and TIIF-Bench by failure mode, showing that \emph{Imago} corrects entity omission, attribute misbinding, reversed spatial relations, and counting errors under identical initial noise.

\subsection{Visual Appeal Across Artistic Styles and Aspect Ratios}
\label{app:qual_appeal}

\begin{figure*}[p]
    \centering
    \includegraphics[width=\linewidth]{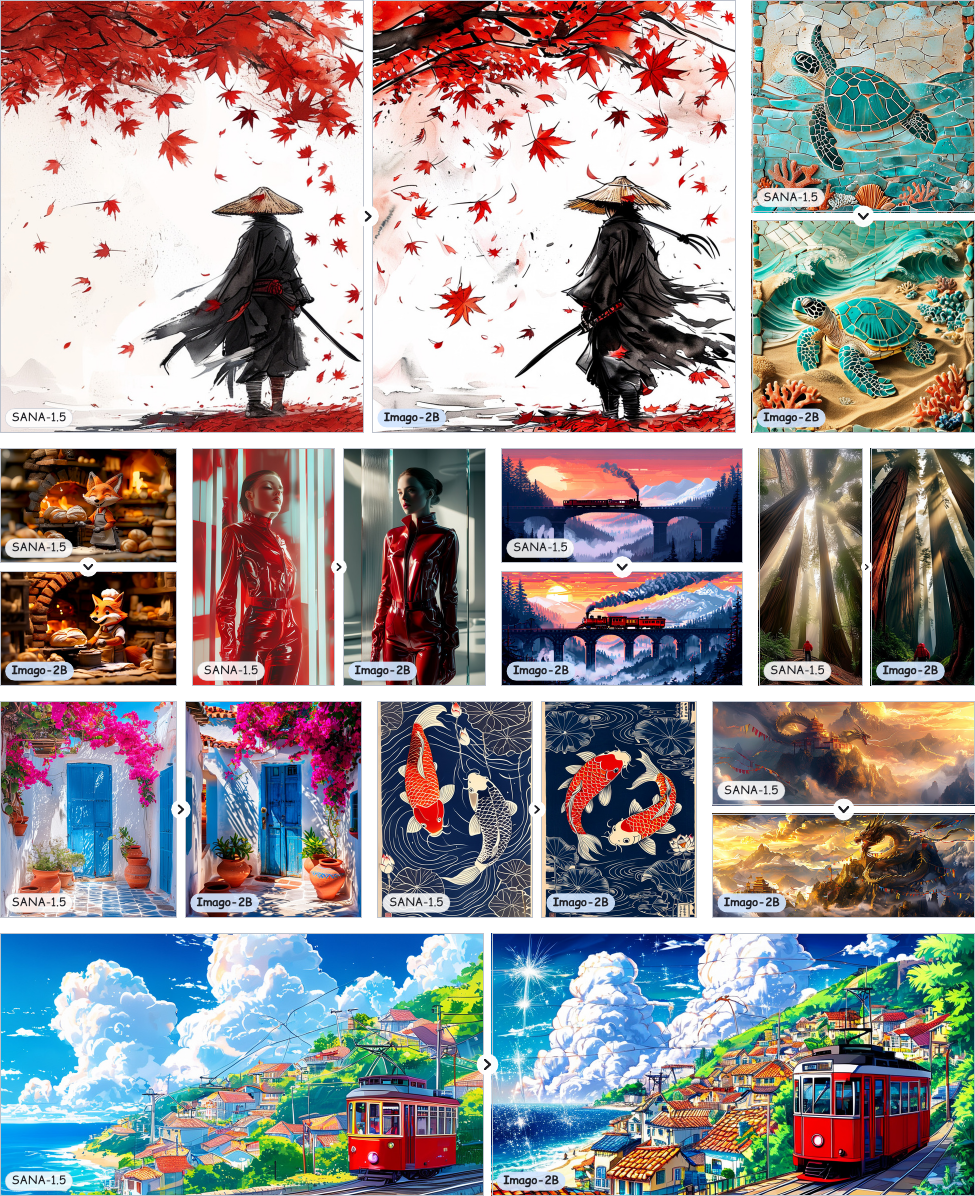}
    \caption{\textbf{Visual appeal comparison between \emph{Imago}-2B and SANA-1.5-1.6B.} Paired generations under identical prompts and initial noise across artistic styles and aspect ratios from $21{:}9$ to $9{:}21$.}
    \label{fig:imago_appeal_2b}
\end{figure*}

\begin{figure*}[p]
    \centering
    \includegraphics[width=\linewidth]{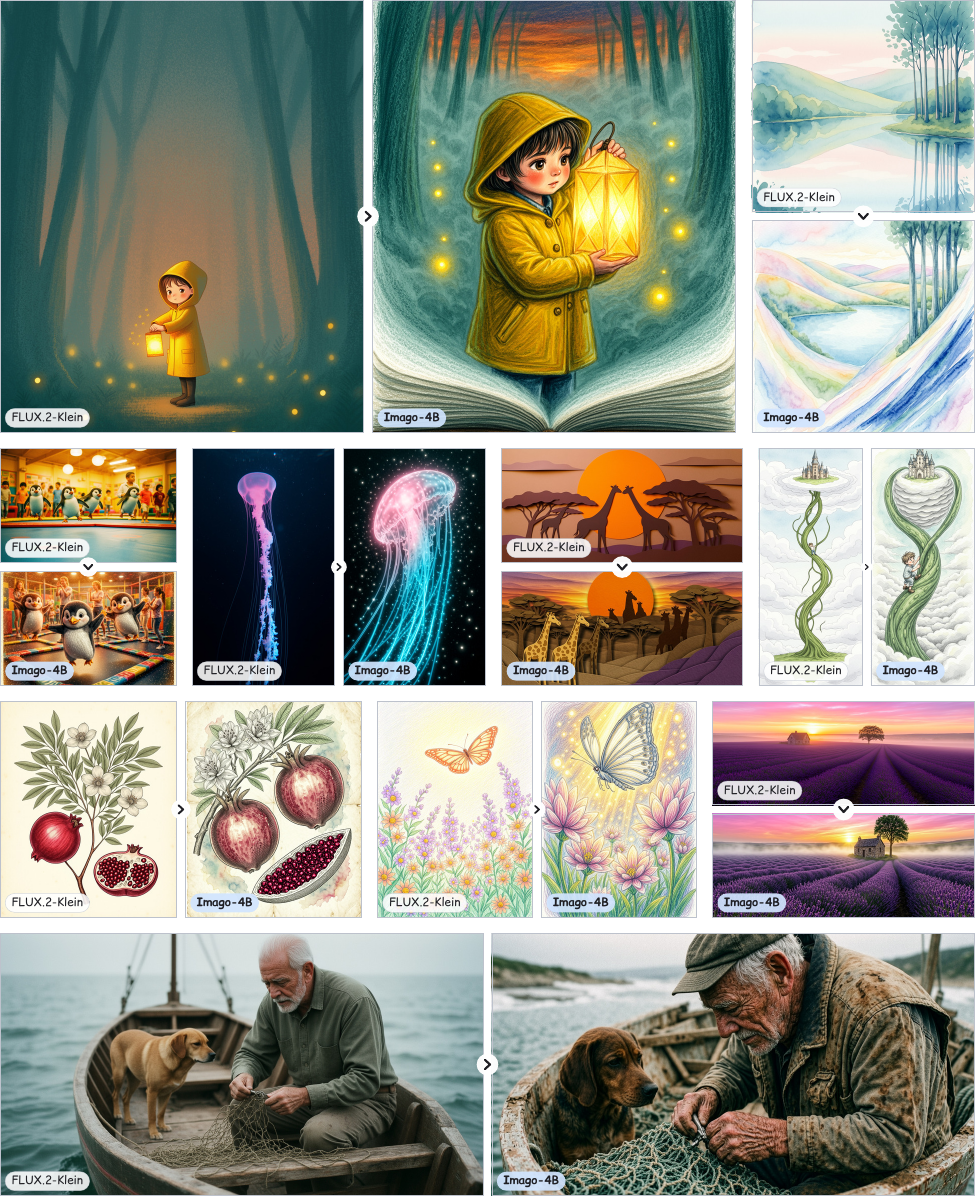}
    \caption{\textbf{Visual appeal comparison between \emph{Imago}-4B and FLUX.2-Klein-Base-4B.} Paired generations under identical prompts and noise across styles and aspect ratios from $21{:}9$ to $9{:}21$ (badges abbreviate FLUX.2-Klein-Base-4B).}
    \label{fig:imago_appeal_4b}
\end{figure*}

\begin{figure*}[p]
    \centering
    \includegraphics[width=\linewidth]{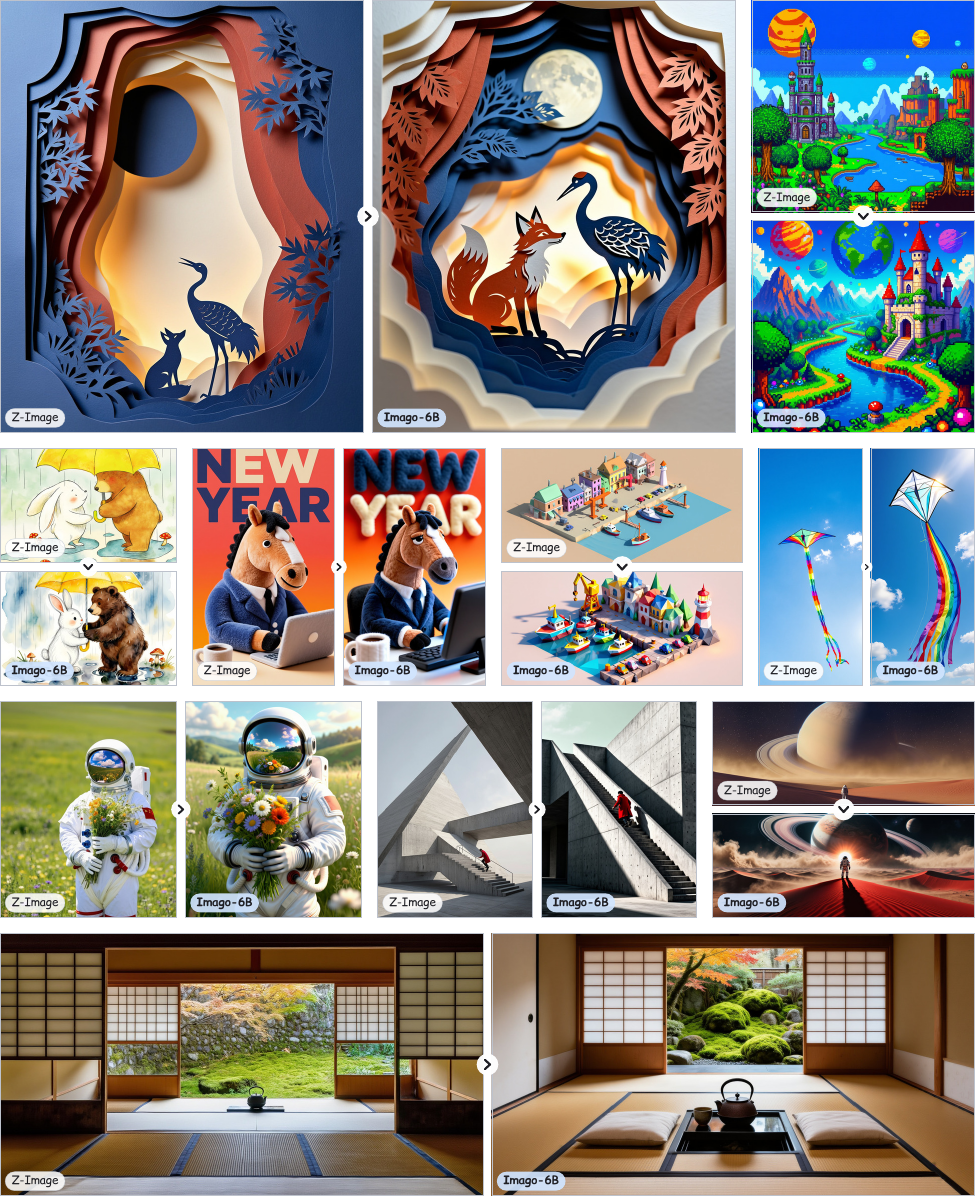}
    \caption{\textbf{Visual appeal comparison between \emph{Imago}-6B and Z-Image.} Paired generations under identical prompts and initial noise across artistic styles and aspect ratios from $21{:}9$ to $9{:}21$.}
    \label{fig:imago_appeal_6b}
\end{figure*}

\begin{figure*}[p]
    \centering
    \includegraphics[width=\linewidth]{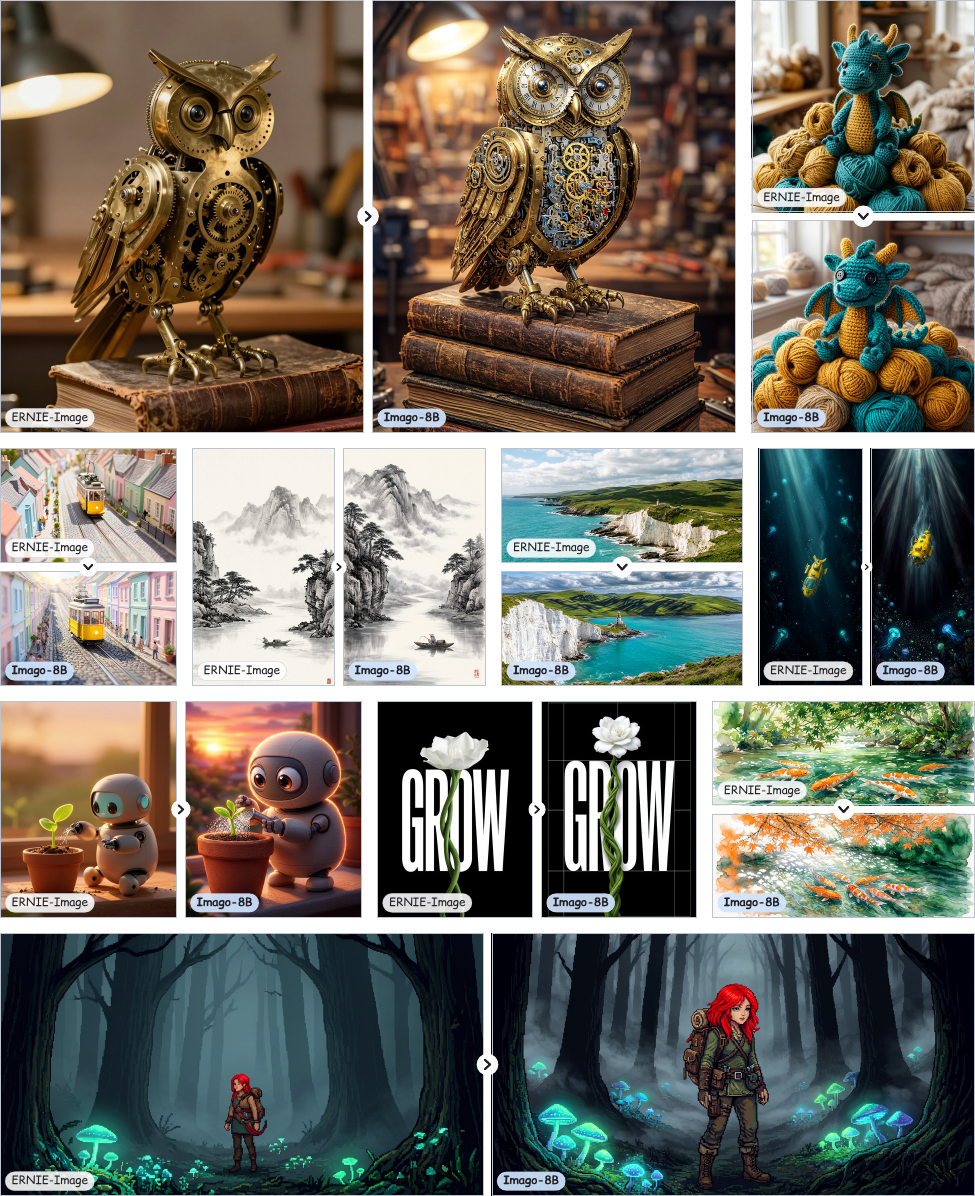}
    \caption{\textbf{Visual appeal comparison between \emph{Imago}-8B and ERNIE-Image.} Paired generations under identical prompts and initial noise across artistic styles and aspect ratios from $21{:}9$ to $9{:}21$.}
    \label{fig:imago_appeal_8b}
\end{figure*}

In Figs.~\ref{fig:imago_appeal_2b}--\ref{fig:imago_appeal_8b}, we compare \emph{Imago}-2B, \emph{Imago}-4B, \emph{Imago}-6B, and \emph{Imago}-8B against their respective base models across photography, illustration, painting, and 3D rendering, spanning aspect ratios from $21{:}9$ to $9{:}21$. Across all four scales, \emph{Imago} maintains prompt adherence while improving perceptual quality across styles and aspect ratios.

